\documentclass[11pt,a4paper]{article}
\usepackage[T1]{fontenc}
\usepackage[utf8]{inputenc}
\usepackage{lmodern,microtype}
\usepackage[inner=26mm,outer=26mm,top=25mm,bottom=25mm,headheight=15pt,headsep=7mm,footskip=12mm]{geometry}
\usepackage{amsmath,amssymb,mathtools,graphicx,booktabs,tabularx,multirow,makecell,array}
\usepackage[table]{xcolor}
\usepackage{caption,subcaption,enumitem,float,placeins,adjustbox}
\usepackage{fancyhdr,titlesec}
\usepackage[numbers,sort&compress]{natbib}
\usepackage{xurl,hyperref,bookmark}
\definecolor{ink}{HTML}{172B40}
\definecolor{accent}{HTML}{122361}
\definecolor{muted}{HTML}{495D71}
\hypersetup{colorlinks=true,linkcolor=accent,citecolor=accent,urlcolor=accent,
pdftitle={ShiftMind: Dual-System Reinforcement Learning for NMR Structure Elucidation},pdfauthor={DP Technology},pdfdisplaydoctitle=true}
\titleformat{\section}{\Large\bfseries\color{ink}}{\textcolor{accent}{\thesection}}{0.65em}{}
\titleformat{\subsection}{\large\bfseries\color{ink}}{\thesubsection}{0.6em}{}
\titleformat{\subsubsection}{\normalsize\bfseries\color{ink}}{\thesubsubsection}{0.6em}{}
\titleformat{\paragraph}[runin]{\bfseries\color{ink}}{}{0pt}{}
\titlespacing*{\section}{0pt}{2.6ex plus .8ex}{1.35ex}
\titlespacing*{\subsection}{0pt}{2.25ex plus .5ex}{1ex}
\titlespacing*{\paragraph}{0pt}{1.45ex}{.5em}
\setlist{nosep,leftmargin=*}
\renewcommand{\arraystretch}{1.14}

\newcommand{\pic}[2]{\includegraphics[width=#1\linewidth]{figures/#2}}
\newcommand{\tool}[1]{\texttt{#1}}
\newcommand{\reportwidth}{.95\linewidth}
\newenvironment{reportpanel}{%
  \par\noindent\hspace*{\fill}\begin{minipage}{\reportwidth}\centering
}{%
  \end{minipage}\hspace*{\fill}\par
}
\newcommand{\casecard}[3]{%
  \begin{minipage}[t]{.485\linewidth}\vspace{0pt}%
    \centering\pic{1}{#1}\par
    \captionsetup{font=footnotesize,justification=raggedright,singlelinecheck=false,skip=4pt}%
    \captionof{figure}{#2}\label{#3}%
  \end{minipage}%
}
\begin{document}
\thispagestyle{empty}
\enlargethispage{1.5\baselineskip}
\begingroup
\centering
{\color{ink}\hrule height 1.25pt}
\vspace{8pt}
{\fontsize{17}{20}\selectfont\bfseries\color{ink}%
{\fontsize{18}{20}\selectfont ShiftMind:} Dual-System Reinforcement Learning\\
for NMR Structure Elucidation\par}
\vspace{8pt}
{\color{ink}\hrule height .6pt}
\vspace{.78em}
{\large\bfseries DP Technology\textsuperscript{\hyperref[sec:authors]{*}}\par}
\vspace{.12em}
{\small\href{https://specxmaster.bohrium.com/}{\texttt{https://specxmaster.bohrium.com}}\par}
\endgroup
\vspace{1.3em}
\noindent\hfill\begin{minipage}{.91\linewidth}
{\sffamily\bfseries\color{accent}ABSTRACT}\par\smallskip
\noindent
A decade of research on molecular, protein and crystal structure prediction has yielded specialist models and, more recently, LLM agents, but how best to combine them in a unified training framework remains open. We introduce dual-system reinforcement learning (RL) and use it to train ShiftMind, an agent that infers molecular structures from nuclear magnetic resonance (NMR) spectra. A frozen specialist (System~1) proposes candidates, which a reasoning language model (System~2) verifies and revises using chemical knowledge acquired during pretraining. A dual reward credits correct identifications and gives a bonus for recovering the answer when every call to System~1 ranks another molecule first. From 400613 molecular records we construct 23808 bilingual question pairs, grouped by available evidence to define a curriculum for mixed RL. Alignment RL then teaches the agent to request missing evidence and explain its ranking. We also study world modeling and on-policy distillation. ShiftMind-176B combines a looped Transformer with recursive self-improvement at inference time. Built on Flash Next with 6B active backbone parameters per token, it leads both benchmarks with Top-1 accuracies of 91.41\% on Spectune-524 and 90.20\% on FairNMR-500 with formula (90.82\% overall). On Spectune-524, its Top-1 accuracy exceeds the specialist's top-20 coverage by 4.01 percentage points. These results suggest that agents can help chemists recover overlooked structures, raising the question of whether similar gains are possible beyond NMR.
\end{minipage}\hfill\null\par
\vfill
\begin{reportpanel}
\pic{.45}{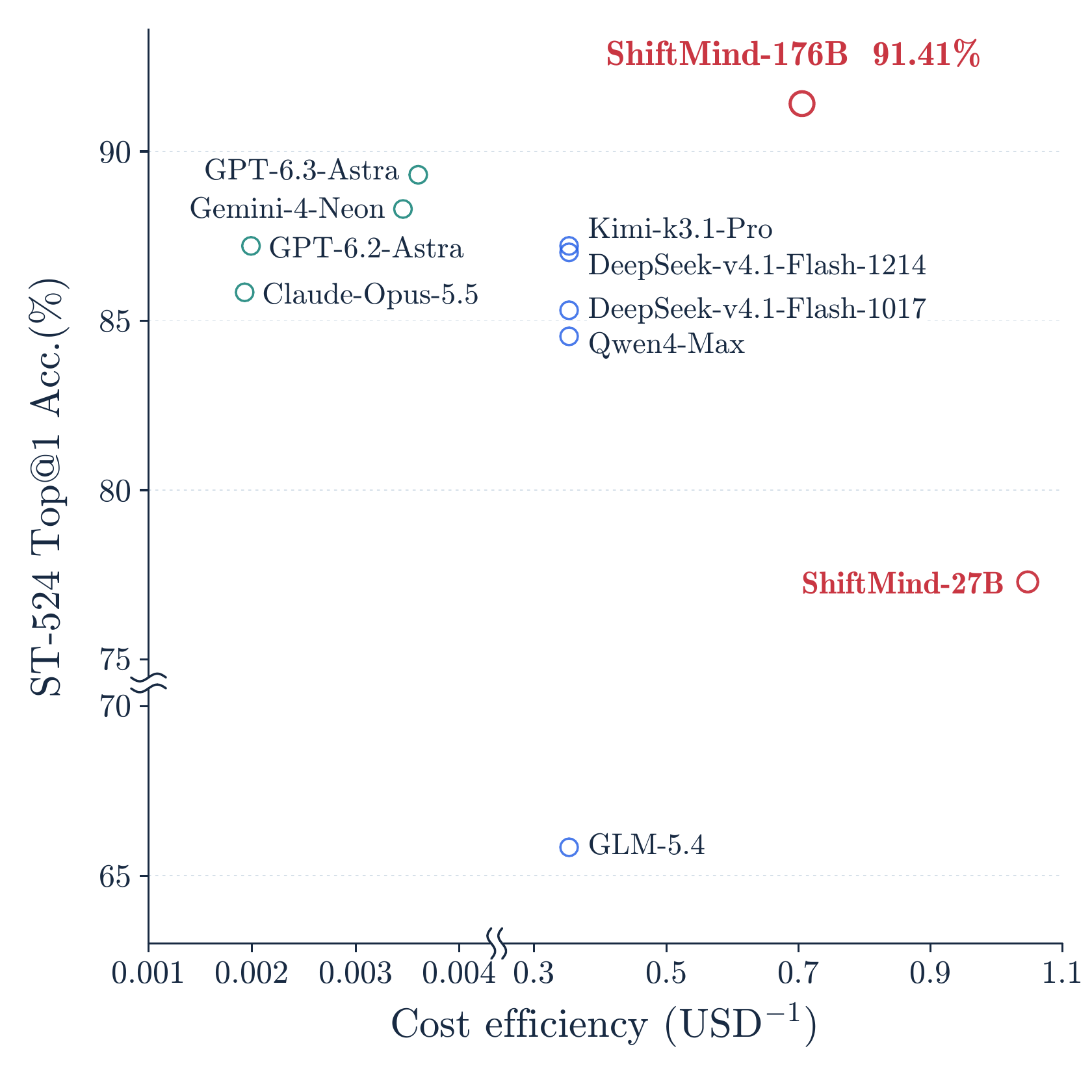}\hspace{.02\linewidth}\pic{.45}{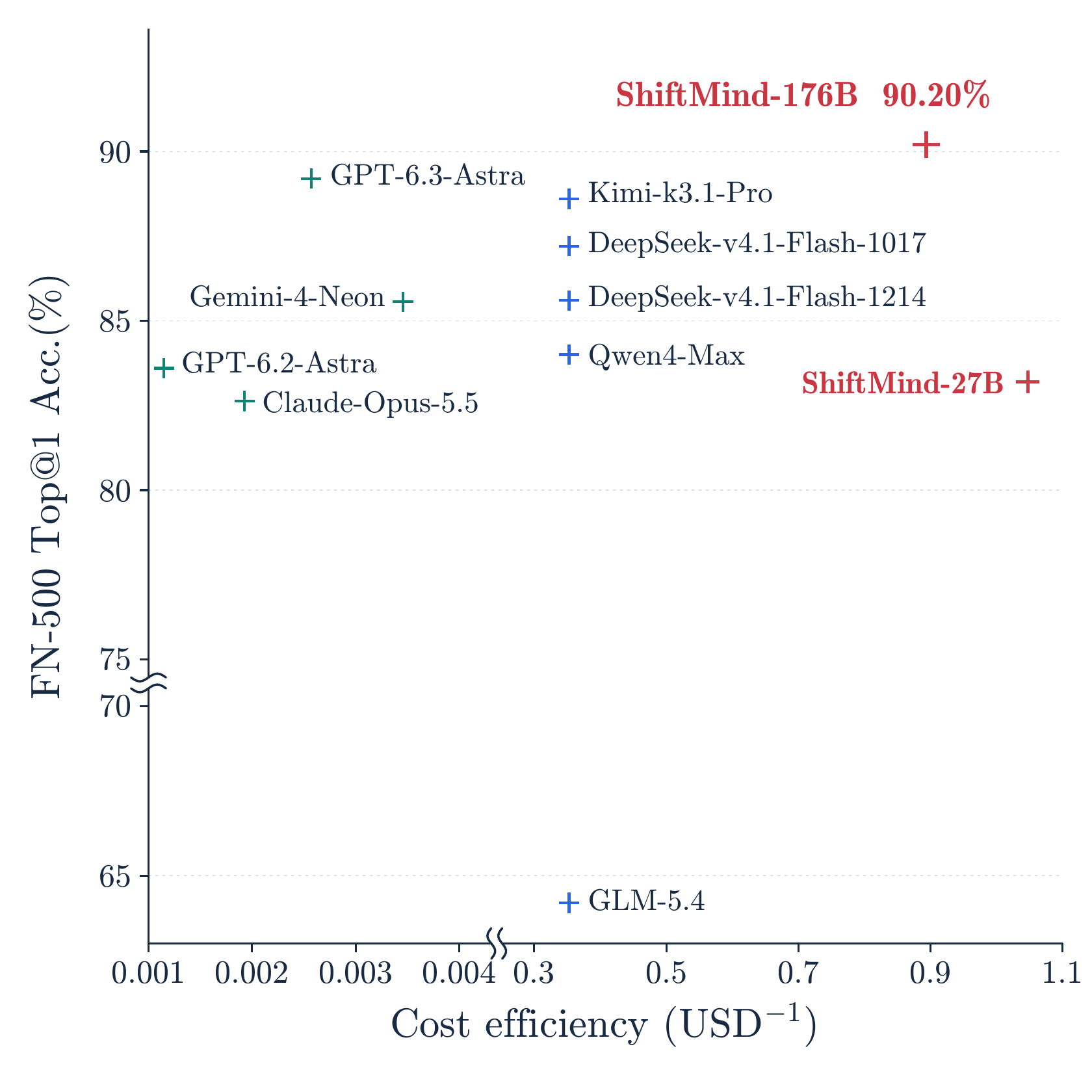}
\captionof{figure}{\textbf{Accuracy and cost efficiency on Spectune-524 (left) and FairNMR-500 with formula (right).}
ShiftMind-176B achieves state-of-the-art Top-1 accuracy on both benchmarks, ahead of GPT-6.3-Astra, Gemini-4-Neon and Claude-Opus-5.5. ShiftMind-27B completes the most evaluations per dollar with competitive Top-1 scores of 77.29\% on ST-524 and 83.20\% on FN-500. Efficiency is the reciprocal of estimated cost per evaluation, based on API charges or estimated GPU costs for each backbone. Both panels use broken axes.}
\label{fig:front}
\end{reportpanel}
\vfill
\noindent{\footnotesize\textsuperscript{*}\,\hyperref[sec:authors]{Full author list and contributions}}\par
\clearpage
\section{Introduction}\label{sec:intro}
How can a molecule with nine carbon atoms give rise to just seven carbon resonances? In one analysis, the structure generator favored a five-membered cyclic ketone. The reasoning model initially miscounted the atoms in a ring, but tracing the ring closure in the molecular string led it back to the six-membered ring in the third proposal. Two pairs of symmetry-equivalent carbons accounted for all seven signals, and the predicted shifts agreed with the measurements to within 0.2~ppm on average (Appendix~\ref{app:cases}). To improve on the specialist's ranking, the reasoning model first had to correct a mistake of its own.

We study the inverse problem of inferring the molecular graph $y$ of an unknown compound from the available evidence $x$, which includes NMR peak lists and any supporting information. Because several structures may fit the same data, we ask the agent to rank candidate structures, $x\mapsto(\hat y_1,\ldots,\hat y_k)$, and explain why it favors the first.

Chemists routinely move between the spectrum and the molecular graph as they narrow the field of possible structures. Whereas the integral of a proton signal constrains the number of hydrogens in a group, its splitting pattern can suggest which groups are connected. A molecular formula may exclude entire families of structures by limiting the number of rings and multiple bonds, yet leave two positional isomers indistinguishable. A single resonance can then decide between them, provided one can identify the structural feature that would shift it. When no such observation is available, the chemist must decide how much of the structure the evidence actually establishes.

\paragraph{Why NMR structure elucidation?}
As in many areas of science, incomplete observations can support competing hypotheses. A published peak list may report overlapping signals as a range, omit signals from exchangeable protons or give only the center of a multiplet. A specialist may favor the wrong structure, while an error in forward prediction can make the right one seem unlikely. For compounds of known structure, we can measure how often a language model corrects the specialist's mistakes and how often it overturns a correct answer.

\paragraph{What a specialist brings to the search.}
Recent work on one-dimensional NMR has combined structure generation with database search, forward prediction and fragment optimization \citep{hu2024,nmrsolver,nmrpeak}. By learning recurring relationships between spectra and structures across large collections of paired examples, a specialist can identify a promising family of molecules before a chemist has assigned individual peaks. On Spectune-524 (ST-524), our specialist ranks the reference structure first in 74.62\% of cases and among the first twenty in 87.40\%. The corresponding rates on FairNMR-500 with formula (FN-500) are 75.80\% and 91.40\% (Table~\ref{tab:main}). For the 78 questions on which the answer lies between ranks two and twenty, the challenge is to find evidence that favors it over the specialist's first choice.

\paragraph{What the reasoning model brings to the analysis.}
A pretrained language model brings knowledge of chemical bonding, molecular symmetry and reactions to the interpretation of a peak list. This knowledge can suggest several assignments for the same signal. In the case in Appendix~\ref{app:reaction-case}, the model initially attributed a three-proton singlet at 3.72~ppm to a methoxy group and discounted a candidate that lacked one. When the reaction record revealed an $N$-methyl group in a starting material, the model reconsidered the assignment, recovered the sixth candidate and used forward prediction to verify that its methyl protons could account for the signal.

\paragraph{From dual-system reasoning to reinforcement learning.}
We call this collaboration \emph{dual-system reasoning}, drawing on the distinction between rapid inference and deliberation in dual-process accounts of cognition \citep{evans2013}. System~1, a frozen domain specialist, proposes structures. System~2, a reasoning language model, verifies the candidates, revises its hypotheses and explains which observations support its final ranking and where ambiguity remains (Figure~\ref{fig:dual}). In ShiftMind, this process begins with the peak list reported by the chemist.

With both NMR tools, System~2 can compare a candidate's predicted shifts with the measurements. When they disagree, it must still decide whether to revise a peak assignment, change the structure or ask for more evidence. To improve on a specialist that ranks the correct molecule first in roughly three quarters of cases, System~2 must correct more errors than it introduces. The reference structure lets us score the final ranking without prescribing a sequence of tool calls. We use this feedback to train System~2 by reinforcement learning, with a bonus for a correct first choice when every list from System~1 puts the wrong molecule first. During alignment, System~2 also learns to request missing observations and explain its choice.

\paragraph{What training adds to tool access.}
On FN-500, where each question supplies proton and carbon spectra and a molecular formula, Flash Next identifies 8.00\% of structures without the NMR tools. Giving it access to the generator and a forward model that predicts chemical shifts raises Top-1 accuracy to 80.47\%. With the same two tools, ShiftMind-176B reaches 90.20\%, within 1.20 percentage points of the specialist's top-20 coverage (Table~\ref{tab:main}).

ST-524 also includes verification questions and evidence such as reaction records and known fragments. Here, accuracy rises from 82.19\% for the base model with tools to 91.41\% for ShiftMind-176B. The system solves 479 questions, 21 more than even a perfect reranker could solve from the specialist's fixed lists of twenty candidates. System~2 can return to the specialist with revised inputs or construct a candidate of its own. We examine both the lists it obtains and the structures it ultimately submits in Section~\ref{sec:behavior}.

\paragraph{How can a language model learn to go beyond the expert it relies on?}
In dual-system RL, the specialist's predictions serve both as hypotheses for the agent to evaluate and as a baseline for rewarding successful corrections. With the specialist held fixed, we can improve the reasoning policy through RL and refine the checks it performs at inference time. These results suggest that the same paradigm could extend to other areas of AI for science (AI4S), from protein design to materials discovery, where agents can use computational and experimental evidence to decide which expert proposals to retain, revise or replace.

\section{Dual-system scientific reasoning}\label{sec:system}
\subsection{A decision under partial evidence}
As outlined in Section~\ref{sec:intro}, the goal is to rank the true structure first ($\hat y_1=y$). In \emph{structure elucidation}, the agent starts from the evidence $x$ alone. In \emph{verification}, it also receives a proposal $y_0$ to accept ($\hat y_1=y_0$) or replace ($\hat y_1\ne y_0$). Predicting a spectrum tells the agent what to expect if a candidate is correct, whereas asking the chemist for an additional spectrum can yield new experimental evidence. We record the source of each observation in the interaction history so that a calculated shift remains identifiable as a single prediction even when the agent uses it in several subsequent checks.

\begin{figure}[htbp]
\begin{reportpanel}
\pic{.77}{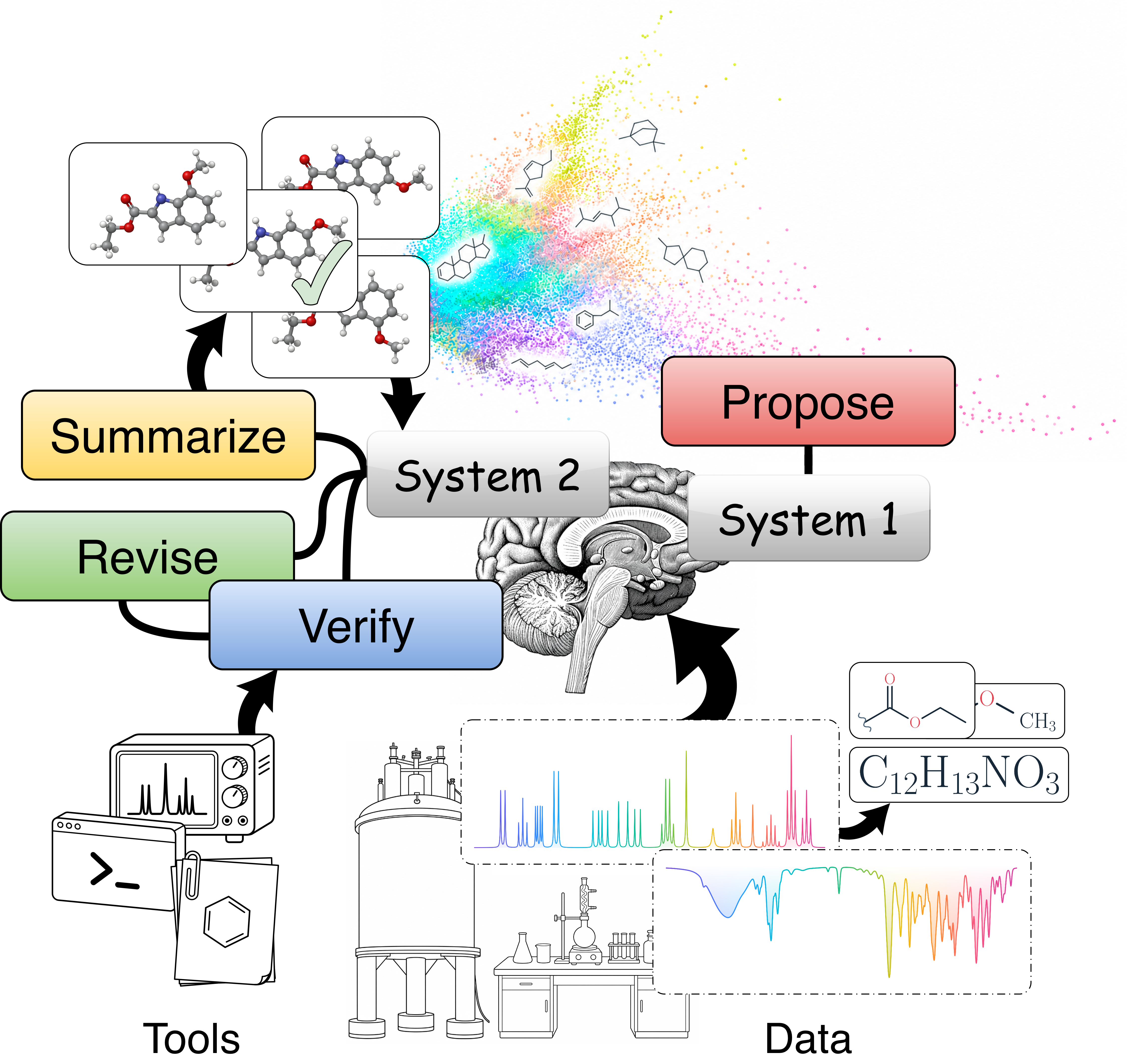}
\caption{\textbf{From spectra to a ranked interpretation.} System~1 proposes candidate molecules (\emph{Propose}, red). System~2 tests them against the measurements (\emph{Verify}, blue), reconsiders a peak assignment or a structure (\emph{Revise}, green) and explains its final ranking (\emph{Summarize}, yellow). The agent can repeat a check or call System~1 again as the evidence changes.}
\label{fig:dual}
\end{reportpanel}
\end{figure}

The four activities in Figure~\ref{fig:dual} describe decisions that can recur within one analysis. In the naphthol example in Appendix~\ref{app:cases}, the agent initially assigns six protons to aromatic or olefinic sites. Reassigning one signal to a hydroxyl proton brings three previously proposed isomers back into consideration. The agent then compares their predicted carbon shifts and explains why it prefers the third proposal. Figures~\ref{fig:phases} and~\ref{fig:examples} use the same four colors to trace these activities across the training population and within individual trajectories, with gray marking input and unclassified spans.

\subsection{System 1 supplies structural hypotheses}
The inverse tool, \tool{nmr\_generate}, gives the agent access to a specialist from the NMRPeak family \citep{nmrpeak}. In the published NMRPeak-G model, a chemically informed adaptive tokenizer encodes a one-dimensional spectrum as a sequence of peaks, allocating finer resolution to informative peak attributes while keeping the vocabulary manageable. Conditioned on the available spectra and, when supplied, a molecular formula, the model generates SMILES autoregressively and uses beam search to explore several plausible sequences. The NMRPeak study also examines how to filter invalid structures and rerank candidates by predicted spectral similarity. Drawing on its generation results, we pass a ranked list of candidates to the reasoning model.

Before calling the expert, the policy must decide how to represent the measurements. For a proton multiplet it can supply a centroid, integral, multiplicity, coupling constants and shift range, whereas a carbon peak requires a chemical shift in ppm. Recording the endpoints of a multiplet as two separate peaks can change how many environments the generator tries to explain, and a misplaced decimal point can remove a useful candidate from the list. If the proposed structures fail a simple check, the agent can revisit the original encoding because the history retains each request alongside the corresponding response.

Write $G(x_t,k_t)=(g_{t1},\ldots,g_{tm_t})$ for the list returned at turn $t$ given the evidence $x_t$ as encoded for that call. The policy requests up to $k_t$ proposals (15 by default), a limit that can differ from the decoder's internal beam width. We count the $m_t$ proposals actually returned when analyzing trajectories. Because the expert's parameters remain fixed throughout policy training, changes in observed coverage reflect the mix of questions, the evidence encoded in each request and the number of proposals sought.

\subsection{System 2 verifies candidates and revises hypotheses}
System~2 combines its pretrained knowledge of molecular structure with the observations accumulated over the course of an analysis. A discrepancy in the signal count, for instance, may call for a check of molecular symmetry before another round of generation. Depending on the result, the agent can promote a lower-ranked candidate, propose its own SMILES or modify the input and request a new list. When the evidence supports only a fragment, it can leave the rest of the structure open in its report.

\paragraph{Forward prediction.}
Given a candidate SMILES and a solvent, \tool{nmr\_forward\_predict} returns a predicted chemical shift for each $^{1}$H and $^{13}$C site. Training such a predictor is difficult because published spectra often list shifts without identifying which atom produced each signal. To make use of these data, \citet{jin2026shifts} learn from a small collection of spectra with atom-level assignments and a much larger collection of unassigned spectra, using a framework adapted from NMRNet \citep{xu2025toward}. The latter constrain the predicted shifts up to permutation, as illustrated by the following objective for equally long lists of predicted and measured shifts
\begin{equation}
 d(\widehat{\boldsymbol\delta},\boldsymbol\delta)=
 \min_{\pi\in S_m}\frac1m\sum_{i=1}^{m}
        \ell\bigl(\widehat\delta_i,\delta_{\pi(i)}\bigr).
 \label{eq:set}
\end{equation}
For scalar shifts and a cost such as absolute error, pairing the two sorted lists attains the minimum. This property lets the authors train on unassigned spectra at scale while incorporating solvent information into the predictor. At inference time, close agreement between the two sets of shifts can likewise support a candidate even if the assignment of individual peaks remains ambiguous.

\paragraph{Counting before matching.}
Suppose a candidate has nine carbon atoms, yet the experimental record lists only seven carbon shifts. Comparing the first seven predictions with the measurements would discard two atoms on the basis of their order alone. If a graph calculation reveals two disjoint pairs of equivalent carbons, the agent can group the nine predictions into seven chemical environments and compare one value per environment in Eq.~\eqref{eq:set}. Accidental overlap can also shorten a peak list, so the policy must choose a test and explain the signal count in light of graph symmetry, stereochemistry, solvent and experimental resolution.

\paragraph{Executable checks.}
With RDKit \citep{rdkit}, the policy can parse a proposed SMILES, determine its molecular formula, count atoms in a ring or enumerate isomers compatible with a fragment. To check whether two sites are equivalent, for instance, it can start by comparing canonical atom ranks before tie-breaking and then write a short calculation tailored to the remaining candidates. These checks establish precise facts about a molecular graph. A six-membered ring in that graph is a property the agent can verify directly, while the presence of the same ring in the sample remains a hypothesis for the report to justify.

\paragraph{Acquiring evidence.}
When the task permits follow-up, the agent can pass one or more condition names to \tool{ask\_user} and receive the corresponding records or a reply indicating which are unavailable. The most informative request depends on what separates the remaining candidates. A molecular formula can distinguish ring systems with different carbon counts, whereas locating fluorine relative to a hydroxyl group may require both fluorine couplings and predicted carbon shifts. Appendix~\ref{app:reaction-case} shows how learning the identity of a starting material leads the agent to reconsider a methyl assignment. The final report should make clear which facts the user supplied on request and what the agent inferred from them.

\paragraph{Adapting the interface to other inverse problems.}
The same division of labor could apply to other scientific tasks in which competing hypotheses predict different observables. In crystal structure determination, for example, a specialist could propose candidate lattices and atomic positions from a powder diffraction pattern. The agent could then simulate each candidate's pattern, use unexplained reflections to guide revisions and report which structures remain consistent with the data. The domain supplies the candidate representation, forward calculation and criteria for a match. The policy decides which discrepancy to investigate and when to seek another measurement.

\subsection{Interaction with a coding harness}
The harness assembles the model's context, makes tools available, executes actions and returns the resulting observations. Our main configuration, denoted \texttt{cc}, uses Claude Code \citep{ccdocs} for local shell operations, text search and code execution. During training the agent accesses the NMR services through configured interfaces, with Internet access and online search disabled. We also tested Codex CLI~\citep{codexcli}. At inference time, we use DeepSeek Harness (DSH)~\citep{deepseekharness} to review selected answers (Section~\ref{sec:variants-rsi}). Section~\ref{sec:behavior} compares \texttt{cc} with the prompt-driven baseline.

The baseline relies on a system prompt and the two NMR tools to organize multi-turn reasoning. In the coding environment the agent can also consult a library of short RDKit guides, substitute the current candidates into a relevant example and run the check. For instance, it can turn to the enumeration guide when it suspects an isomer is missing or to the symmetry guide when several structures fit the formula. Appendix~\ref{app:skills} reproduces the index and five examples. Interleaving language generation with external actions in this way \citep{react,chemcrow} has a practical advantage in spectroscopy, where a reader can often reproduce an intermediate result from the candidate string and a few lines of code.

\subsection{Measuring when a decision changes}
To measure how often the agent improves on the expert's first choice, fix a test set and a first proposal for each question. Let $E$ denote the event that this proposal matches the reference and $A$ the event that the agent ranks the reference first in its final answer. The change in Top-1 then decomposes exactly as
\begin{equation}
 \Pr(A)-\Pr(E)=
 \underbrace{\Pr(A\cap E^{c})}_{\text{corrections}}-
 \underbrace{\Pr(A^{c}\cap E)}_{\text{regressions}}.
 \label{eq:correction}
\end{equation}
A modest net gain can conceal frequent corrections and nearly as many regressions. With a fixed list we can further separate corrections that promote a lower-ranked candidate from those that introduce a structure absent from the list. Estimating these rates requires paired decisions for each question. We therefore use the marginal rates in the benchmark table to measure net differences and examine individual decisions separately in the logged training traces.

Interpreting the learning curves requires a slightly different comparison because the online reward uses a stricter criterion. A trajectory can receive several different first choices from the expert, for instance before and after obtaining a molecular formula. The agent earns extra credit for a correct decision only if it departs from every usable first choice. If the expert initially ranks the reference third and later places it first, selecting that structure still earns the ordinary correctness reward.

\FloatBarrier
\section{Datasets and benchmarks}
\label{sec:data}

In one question from the training collection, a simulated chemist supplies proton and carbon spectra. An agent that asks for the molecular formula learns that the compound is $\mathrm{C}_{14}\mathrm{H}_{18}\mathrm{O}_{3}$, which narrows the search to structures with six degrees of unsaturation. If it asks for an infrared spectrum, the chemist has none to share, so the agent must pursue another line of inquiry. Providing all available measurements in the opening prompt would remove both decisions.

To vary the evidence while keeping the reference structure fixed, we first build a database linking molecules to experimental records. We then sample a molecule and a set of conditions, decide which facts to disclose in the opening question and prepare the replies the agent can elicit during the episode. The same experimental record can thus support several tasks, each with a different set of available measurements.

\subsection{A database organized around the molecule}

We draw primarily on publicly accessible supporting information accompanying peer-reviewed papers in organic and general chemistry, where a structure drawing and a short characterization paragraph often supply most of the evidence for a training example. NMRexp describes how to extract these pairs at scale by linking each drawing to nearby spectral text and checking the resulting assignments \citep{nmrexp}. Our evaluation begins after signal processing and peak picking \citep{specxmaster}, with questions built from the peak lists in the structured experimental records.

We index molecules by their SMILES representations \citep{weininger1988} and group the NMR experiments for each molecule by nucleus. Each experiment retains the solvent, spectrometer frequency and peak list where reported, along with the integral, multiplicity and coupling constants available for each peak. When a source gives a shift interval for overlapping multiplets, we preserve the interval because reducing it to a single value would imply a precision the experiment never supplied. We also keep measurements made in different solvents separate by comparing both the peak list and the experimental metadata when removing duplicates.

A molecular record can also link to mass spectra, infrared measurements, known fragments and reactions that yield the molecule as a product. We compute the molecular formula from the graph and store it separately from the mass spectra, which describe the measured ions and, where available, their adducts, polarity and acquisition conditions. This lets us present a mass spectrum in a question without disclosing the neutral formula. Before task selection, the database snapshot contained 400613 molecular records, of which 261727 had a proton or carbon spectrum and 179251 had both.

A compact catalog records which conditions each molecule has, so we can find entries with, say, both NMR spectra and a reaction record before loading the full peak lists. As new measurements arrive, we append them to the corresponding molecule and discard duplicate experiments. This lets us extend the collection one experiment at a time and reuse existing records when we introduce a new combination of conditions.

\subsection{Building a bilingual, interactive task}

\paragraph{Selecting the evidence.}
Each task specifies which conditions are available over the course of an episode. We define 58 combinations drawn from six NMR nuclei, low- and high-resolution mass spectrometry, infrared spectroscopy, molecular formula, fragments and reaction information. For each combination, we query the database for molecules that satisfy every requested condition and sample without replacement using the same molecular equivalence rule as the scorer. A molecule can thus appear under several combinations but only once within each. A fixed seed determines the order in which we inspect the records and which intact, valid experiment we select for each requested spectral channel.

We reject examples with internal inconsistencies, such as a reversed shift interval, a formula that disagrees with the structure or a fluorine spectrum attributed to a molecule with no fluorine. A proton spectrum with no reported integrals triggers a warning, allowing us to retain incomplete evidence without imputing measurements. To keep the answer out of the supporting information shown to the agent, we exclude fragments equivalent to the full target. For reactions, we select inputs and experimental conditions while filtering out product identifiers and characterization text that could reveal the structure.

\paragraph{Choosing the question.}
A structure-elucidation question (\texttt{sol}) asks the agent to infer a molecular structure, while a verification question (\texttt{ver}) supplies a candidate that the agent can accept or replace. Depending on the availability of plausible alternatives, the sampler reserves up to 20\% of each shard for verification and divides those questions as evenly as possible between correct proposals and decoys. Since we score both tasks against the underlying molecule, an agent that rejects a candidate must still supply the correct structure.

\paragraph{Deciding what a follow-up can reveal.}
The initial message includes every selected NMR spectrum and independently discloses each of the other selected conditions with probability $p$. We prepare replies in advance so that the agent can request any remaining facts and receive an explicit indication when a condition falls outside the task. In the example that opened this section, the task specifies four conditions. The chemist supplies both spectra at the outset and can provide the formula and a fragment on request. An infrared spectrum falls outside the scope of this episode, irrespective of what other records for the molecule might contain.

Chinese and English templates render the same evidence, candidate and disclosure choices under a shared pair identifier. In the proactive setting, the agent calls \texttt{ask\_user} with one or more condition names to retrieve the corresponding replies. The simulated user can also be configured to volunteer previously undisclosed evidence after the first turn, so we distinguish information the agent solicits from information the environment provides automatically.

\paragraph{From condition combinations to a curriculum.}
We store the bilingual examples for each combination in a separate shard. Once the shards are built, we can change the training order without repeating database queries, checking spectra again or regenerating the dialogue. The Gaussian curriculum in Section~\ref{sec:curriculum} draws first from combinations rich in evidence and gradually shifts toward those with fewer conditions. It counts all the evidence available over the episode, so the opening example belongs to a four-condition shard even though the agent initially sees only two spectra. The disclosure probability $p$ governs whether the formula and fragment appear in the first message or await a follow-up.

\subsection{Sampling, splits and overlap checks}

With a cap of 1000 molecules per combination, 14941 distinct target structures yield 23808 bilingual question pairs across training and validation (Table~\ref{tab:data-releases}). The most restrictive combinations limit how closely the training order can follow the target curriculum. Of the 58 combinations, 22 reached the cap, 30 yielded smaller shards and six yielded no eligible examples. Among the 22593 training questions per language, 1431 ask for verification, including 709 with a correct proposal and 722 with a decoy. Verification thus accounts for 6.3\% of the training questions, well below the 20\% ceiling.

\begin{table}[tbp]
\begin{reportpanel}
\caption{Bilingual datasets sampled with seed 42. We apply the cap to each condition combination and count distinct targets across both splits using the scoring rule. The last three columns give question counts per language, with the final column restricted to training questions where at least one additional fact is available on request.}
\label{tab:data-releases}
\small
\begin{tabular*}{\linewidth}{@{\extracolsep{\fill}}rrlrrrr@{}}
\toprule
Cap & $p$ & Training order & Targets & Train & Validation & Extra evidence \\
\midrule
500  & 1.0 & Gaussian & 8800  & 12136 & 672  & 0 \\
500  & 0.5 & Gaussian & 8800  & 12136 & 672  & 6027 \\
1000 & 0.5 & Gaussian & 14941 & 22593 & 1215 & 11118 \\
1000 & 0.5 & Uniform  & 14941 & 22593 & 1215 & 11118 \\
\bottomrule
\end{tabular*}
\end{reportpanel}
\end{table}

The two releases capped at 500 share the same question identifiers in each split, so lowering $p$ from 1 to 0.5 gives the agent a chance to elicit additional evidence on 6027 training questions without changing the underlying tasks. At a cap of 1000 and $p=0.5$, the uniform and Gaussian schedules present the same training examples in different orders. In both versions, 9286 training questions withhold one condition at the outset, 1808 withhold two and 24 withhold three. How often the agent makes use of these opportunities depends on its policy and the interaction protocol.

For each release we sort distinct target keys by a seeded hash and reserve the first 5\%, rounded down, for validation, keeping all languages and condition combinations for a given target in the same split. We verified that training and validation targets are disjoint within each release and that compilation to Parquet preserves the initial questions, reference structures and pair identifiers in order for both languages. Because the cutoff depends on the population, five validation targets from the collection capped at 500 appear in the training split of the larger collection. Internal validation must therefore use the split that accompanies the training release.

Before sampling, we exclude the union of the two external benchmarks' answer sets. We recomputed the molecular keys from the benchmark files and found no matches among the targets or verification decoys in any of the four releases. This check addresses overlap in molecular identity at dataset construction time. Structural analogues may still span splits, and exposure during pretraining or expert training remains unmeasured.

\subsection{Two evaluation settings}

\paragraph{Spectune-524 (ST-524).}
The Chinese evaluation spans 44 combinations of evidence across 410 structure-elucidation and 114 verification questions. Of the 524 questions, 466 come from an expert-reviewed collection and 58 draw on 41 papers published between November 2 and 23, 2026. We can trace each of 372 questions to a single article, for a total of 328 distinct DOIs. We omit the DOI from the record when evidence spans sources or attribution is incomplete, and exclude it from the model input in every case.

\begin{figure}[H]
\begin{reportpanel}
\pic{.515}{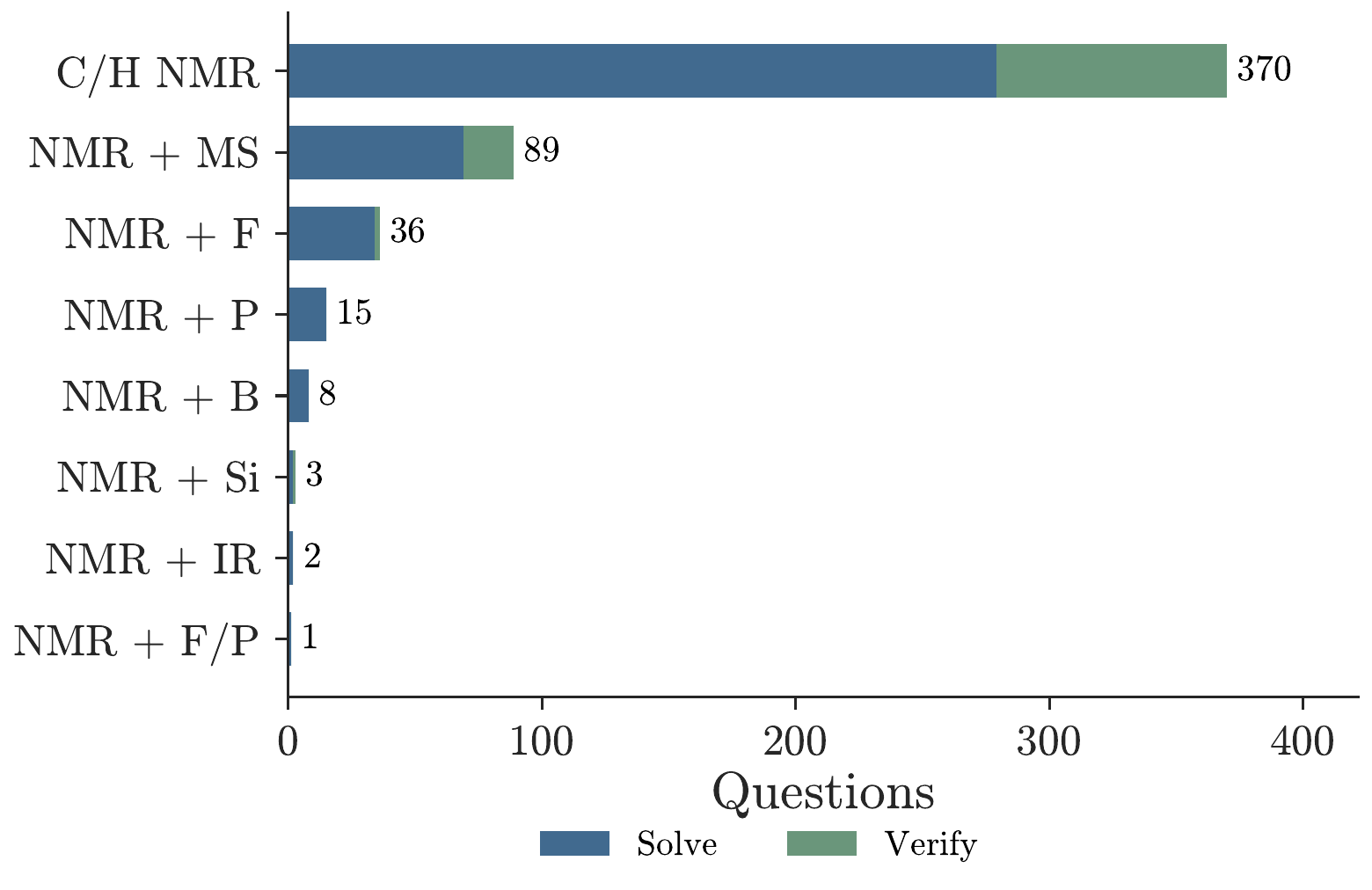}\hfill\pic{.445}{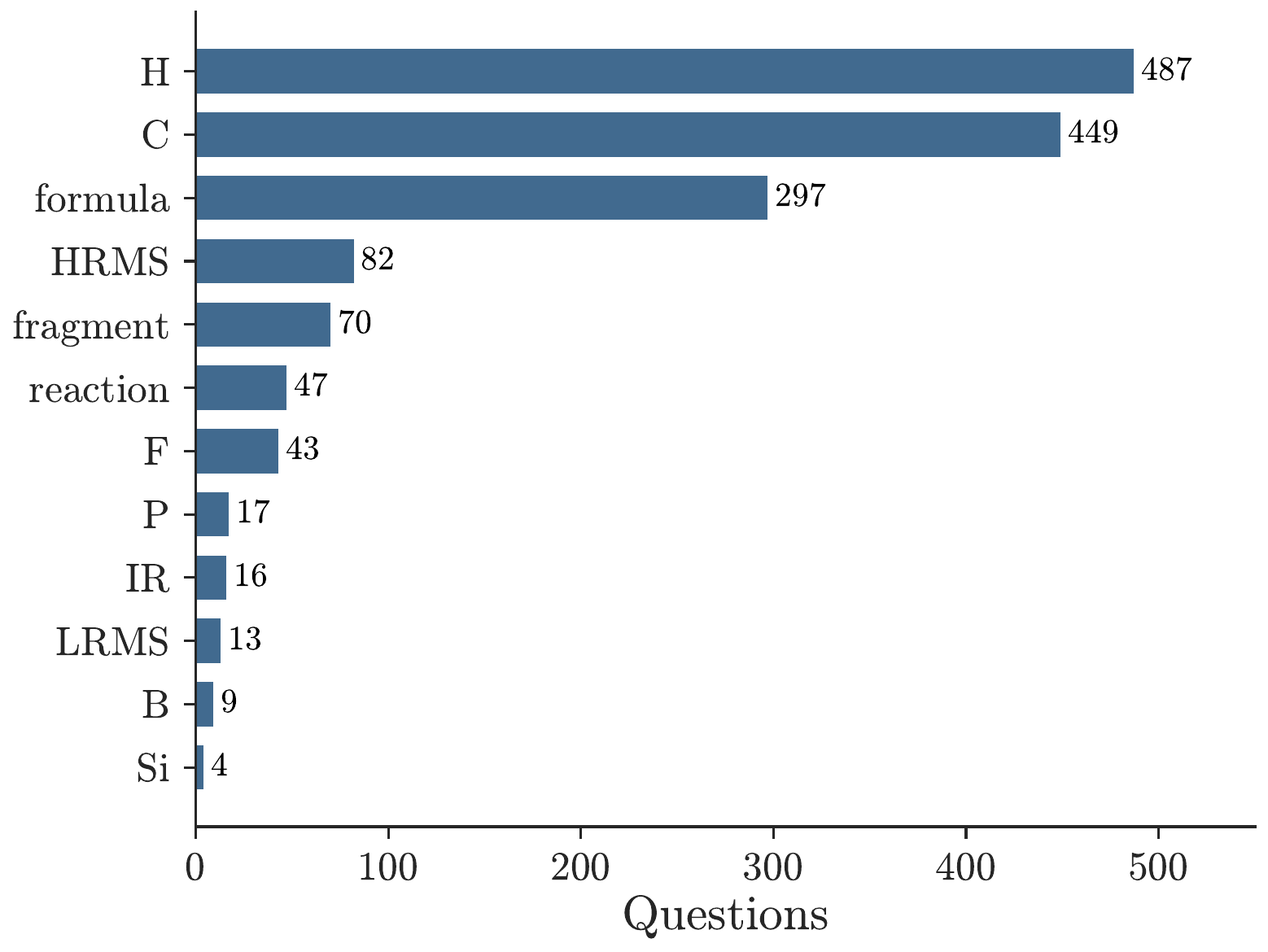}
\caption{\textbf{Tasks and evidence in ST-524.} Left, each question belongs to one spectral group, split into structure elucidation (Solve, blue) and candidate verification (Verify, green). C/H denotes proton NMR, carbon NMR or both. Right, each bar counts all questions containing that type of evidence. For example, 16 questions include infrared spectra (IR), but only two fall in the NMR + IR group because questions that also include mass spectra (MS) are grouped under NMR + MS. F/P denotes both fluorine and phosphorus NMR. }
\label{fig:st-evidence}
\end{reportpanel}
\end{figure}

Figure~\ref{fig:st-evidence} shows how the evidence varies within and across tasks. Of the 370 questions in the C/H group, 279 ask for a structure and 91 supply one for verification. Across all eight groups, 297 questions provide a molecular formula, 70 a known fragment and 47 a reaction record. Only 106 of the 410 elucidation questions give exactly the combination of a proton spectrum, a carbon spectrum and a molecular formula.

\paragraph{FairNMR-500-formula (FN-500).}
Each of the 500 English questions in FN-500 provides a proton spectrum, a carbon spectrum and a molecular formula. Drawn from the NMRexp test split \citep{specxmaster,nmrexp}, these questions reflect a common laboratory problem in which the molecular formula establishes the elemental composition and the chemist uses the spectra to determine how the atoms are connected. ST-524 also tests how an agent handles different combinations of evidence and requests to verify a proposed structure.

\subsection{Ranking structures}

To score the ordered SMILES list for each question, we parse the candidates and the reference with RDKit and remove atom maps and redundant explicit hydrogens before canonical comparison. The scorer ignores a lone tetrahedral stereocenter. When several centers are present, it accepts simultaneous inversion of all assigned tetrahedral centers, allowing relative configurations to distinguish candidates. For stereogenic double bonds, the scorer retains explicit alkene geometry and assigns $E$ when the geometry is unspecified. An exception applies to double bonds involving or directly adjacent to nitrogen, for which the scorer clears the geometric designation. These conventions define which structures count as matches and limit the stereochemical conclusions we can draw from the scores.

Let $r_i$ denote the first rank at which a candidate matches the reference key for question $i$, taking the value $\infty$ if there is no match. Averaging over $N$ questions gives
\begin{equation}
\mathrm{Top@}k = \frac{1}{N}\sum_{i=1}^{N}\mathbf{1}\{r_i\le k\},
\qquad
\mathrm{MRR@}k = \frac{1}{N}\sum_{i=1}^{N}\frac{\mathbf{1}\{r_i\le k\}}{r_i}.
\label{eq:data-rank}
\end{equation}
A missing or malformed answer scores zero. Because repeated and invalid entries retain their positions, a correct structure following two invalid candidates counts as a hit at rank three. Each question carries equal weight within its benchmark, even when several questions share a reference structure. The 524 ST questions map to 498 distinct keys and the 500 FN questions to 500 keys, with two keys shared between the benchmarks. Together the 1024 questions therefore cover 996 distinct reference structures.

\FloatBarrier
\section{Dual-system reinforcement learning}
\label{sec:training}

Two agents may identify the same molecule by quite different routes. One confirms the expert's first choice, whereas the other finds that the predicted shifts favor the third candidate over the positional isomer at the top of the list. Since both agents reach the correct answer, they earn the same structure reward. The second agent has also corrected the expert's ranking, a skill of particular interest when training a policy that already has access to a specialist. We use the expert's recorded predictions to identify such corrections and award a small bonus.

In our main run, we train Flash Next (176B) as System~2 while keeping System~1 frozen. During \emph{mixed RL} (steps 1--700), the agent learns to elucidate and verify structures across a range of experimental conditions. During \emph{alignment RL} (steps 701--902), it can also ask for missing evidence, and we supplement the structure reward with a score for its written interpretation. A single learning-rate schedule spans both stages. We also study world modeling as an auxiliary objective within an RL update (Section~\ref{sec:wm}).

\subsection{Rewarding accurate rankings and successful corrections}
\label{sec:dual-reward}

\paragraph{Credit for a ranked answer.}
After canonicalizing isomeric SMILES with RDKit, we locate the first exact match to the reference molecule $y$ in the submitted list. We number the entries from one, counting even invalid strings when we determine the rank $r$ of this match. Only when the entire list lacks an exact match do we apply the stereochemistry-tolerant comparison described in Section~\ref{sec:data}, denoting the rank of the first such match by $\tilde r$. This gives the structure reward
\begin{equation}
 r_{\mathrm{str}} =
 \begin{cases}
  0.8^{r-1} & \text{if an exact match exists},\\
  0.3\, (0.8)^{\tilde r-1} & \text{if only a tolerant match exists},\\
  0 & \text{otherwise}.
 \end{cases}
 \label{eq:structure-reward}
\end{equation}
We log the exact and tolerant contributions separately as $r_{\mathrm{GT}}$ and $r_{\mathrm{loose}}$. For example, an exact match in second place earns $0.8$ even when the first candidate passes the tolerant comparison. This scoring rule gives partial credit for recovering the relative configuration while placing a premium on the recorded stereochemistry. Because the training reward also depends on rank, its mean can differ from benchmark Top-1 accuracy even for the same set of molecules.

\paragraph{Which decisions count as corrections?}
Over the course of a trajectory $\tau$, the agent may call \texttt{nmr\_generate} several times, varying both the inputs and the number of candidates it requests. We take the first candidate from every call that returns one, then canonicalize these structures and collect the distinct first choices in $F_\tau$. We define the dual reward as
\begin{equation}
 r_{\mathrm{dual}}(\tau)
 = \lambda_{\mathrm{dual}}\,\mathbf{1}\{r=1,\ F_\tau\ne\varnothing,\ y\notin F_\tau\}.
 \label{eq:dual}
\end{equation}
We set the correction bonus $\lambda_{\mathrm{dual}}$ to $0.15$ by default. To earn it, System~2 must rank the exact reference first ($r=1$) after receiving at least one usable prediction from System~1, and every recorded first choice must differ from $y$. This last condition matters when an agent obtains new evidence and consults the expert again. Whether it accepts the new first choice or returns to an earlier one, it earns full structure credit for a correct answer but no bonus if the expert ever ranked $y$ first.

The bonus covers both successful reranking and correct revisions outside the returned lists. It records the outcome, so an insightful calculation, a constraint unavailable to the expert and a lucky guess can earn equal credit. For a fixed positive coefficient, dividing the mean bonus by $\lambda_{\mathrm{dual}}$ gives the frequency of the rewarded event among all sampled trajectories. To estimate the probability of correction \emph{given an expert error}, the denominator must instead count only eligible trajectories on which every expert first choice was wrong.

\paragraph{Penalties for invalid answers and tool use.}
We combine these rewards with bounded penalties $P(\tau)$ and, during alignment, a report score $r_{\mathrm{report}}$. An answer containing one or more invalid SMILES contributes $-0.10$ to the score, regardless of the number of invalid entries. Malformed tool calls cost $0.10$ each, up to $0.30$ in total, while calls beyond the allowance cost $0.01$ each, up to $0.10$. That allowance is 20 calls in the 27B DAPO configuration and 25 in the Claude Code configuration with report grading. For the dedicated code interpreter, missing print statements and execution errors each cost $0.05$ per occurrence, with separate caps of $0.15$ for the two categories. We confine these checks to the interpreter because a shell command such as a file search can legitimately return no text.

\subsection{How rewards translate into policy updates}
\label{sec:group-learning}

For each question $x$, we sample a group of $G$ trajectories from the same policy snapshot and assign trajectory $\tau_i$ the scalar reward
\begin{equation}
 R_i=r_{\mathrm{str},i}+r_{\mathrm{dual},i}+P(\tau_i)+r_{\mathrm{report},i}.
 \label{eq:episode-score}
\end{equation}
During mixed RL, $r_{\mathrm{report},i}=0$. To turn these scores into advantages, we use one of two estimators. Group relative policy optimization (GRPO) \citep{grpo} standardizes each score as $A_i=(R_i-\bar R)/(s_R+\epsilon)$, where $\bar R$ and $s_R$ are the group mean and sample standard deviation. REINFORCE leave-one-out (RLOO) \citep{rloo} takes the mean of the other trajectories as its baseline, giving
\begin{equation}
 A_i^{\mathrm{LOO}}=R_i-\frac{1}{G-1}\sum_{j\ne i}R_j
 =\frac{G}{G-1}(R_i-\bar R).
\end{equation}
Both estimators center the reward within the group, but only GRPO divides by its standard deviation. In either case we assign the resulting advantage to every policy token in the trajectory.

This difference determines how much the correction bonus affects learning. Suppose the expert recommends the same wrong molecule in four rollouts, two of which recover the exact answer while the other two miss it entirely. With all other auxiliary terms set to zero, the default correction bonus changes the scores from $(1,1,0,0)$ to $(1.15,1.15,0,0)$. The RLOO advantages grow in magnitude by 15\%, whereas the normalized GRPO advantages remain unchanged up to the effect of $\epsilon$. Now suppose that in one of the two successful rollouts, the agent calls the expert again and obtains $y$ as the first proposal. The resulting scores, $(1.15,1,0,0)$, distinguish the two successes under either estimator. Even for a fixed molecule, the policy influences $F_\tau$ through its choice of evidence and the timing of subsequent calls.

\paragraph{Policy optimization and group selection.}
We use the clipped policy objective of PPO \citep{ppo}, allowing different clipping distances below and above one \citep{dapo}. For an action token $a_{ij}$ sampled given history $h_{ij}$, let $\rho_{ij}=\pi_\theta(a_{ij}\mid h_{ij})/\pi_{\mathrm{old}}(a_{ij}\mid h_{ij})$ denote the probability ratio between the current and rollout policies. Averaging over the set $\mathcal A$ of retained action positions in the batch gives the loss
\begin{equation}
 \mathcal L_{\mathrm{clip}}
 =-\frac{1}{|\mathcal A|}\sum_{(i,j)\in\mathcal A}
 \min\!\left(\rho_{ij} A_i,\,
 \operatorname{clip}(\rho_{ij},0.80,1.28)A_i\right).
 \label{eq:policy-clip}
\end{equation}
Longer responses can therefore contribute more terms to the loss. User messages and tool responses inform subsequent decisions through the history, although their tokens receive no policy gradient. In the DAPO variant \citep{dapo}, we also replace groups whose total rewards have zero variance. Even four correct answers can survive this filter if their scores differ because of expert use, report quality or execution penalties.

\subsection{Mixed RL with a curriculum over available evidence}
\label{sec:curriculum}

The data pipeline in Section~\ref{sec:data} groups examples by the evidence a user can supply. We use these condition sets to schedule tasks during mixed RL, so that the policy continues to encounter questions on which its rollouts can disagree. To see why disagreement matters, suppose each rollout independently solves a given question with probability $p$. The probability of observing both successes and failures among $G$ rollouts is
\begin{equation}
 P_{\mathrm{mixed}}(p)=1-p^G-(1-p)^G.
\end{equation}
For $G=4$, this probability reaches $87.5\%$ at $p=0.5$ but falls to $18.5\%$ at either $p=0.95$ or $p=0.05$. Although graded rewards introduce additional variation, this simple calculation illustrates why confidence and difficulty can help guide the allocation of rollouts \citep{codapo}.

In structure elucidation we can vary the difficulty of a question by changing the evidence available to the agent. Given a molecular formula and a known fragment, the agent can eliminate candidates by counting atoms and checking substructure matches before assigning any peaks. Given only a proton spectrum, it may still have several plausible candidates after completing the assignment. We therefore order tasks by the number of available conditions, recognizing that this is an imperfect proxy for difficulty. A single diagnostic coupling can distinguish two isomers with the same formula, while overlapping peaks can leave the answer ambiguous even with two spectra.

To apply the Gaussian scheduler of E2H Reasoner \citep{e2h}, we order the $K=58$ condition sets $C_k$ from the data releases in Table~\ref{tab:data-releases} by decreasing size. Among sets of the same size, we place those containing a formula, a fragment or reaction information before those containing spectra alone, breaking any remaining ties by condition identifier. At normalized progress $u=t/T$, the target share of set $k$ is
\begin{equation}
 x(u)=(K-1)u^\beta,\qquad
 p_k(u)=
 \frac{\exp[-(x(u)-(k-1))^2/(2\sigma^2)]}
 {\sum_{\ell=1}^{K}\exp[-(x(u)-(\ell-1))^2/(2\sigma^2)]},
 \quad \beta=\sigma=0.5 .
 \label{eq:curriculum}
\end{equation}
With the square-root schedule, the center moves quickly through the combinations rich in evidence and spends more of the sequence on those with few conditions. We assign probability to complete tasks because sampling each condition independently could yield combinations for which the database has no matching experiment.

\begin{figure}[tbp]
 \begin{reportpanel}
 \includegraphics[width=\linewidth]{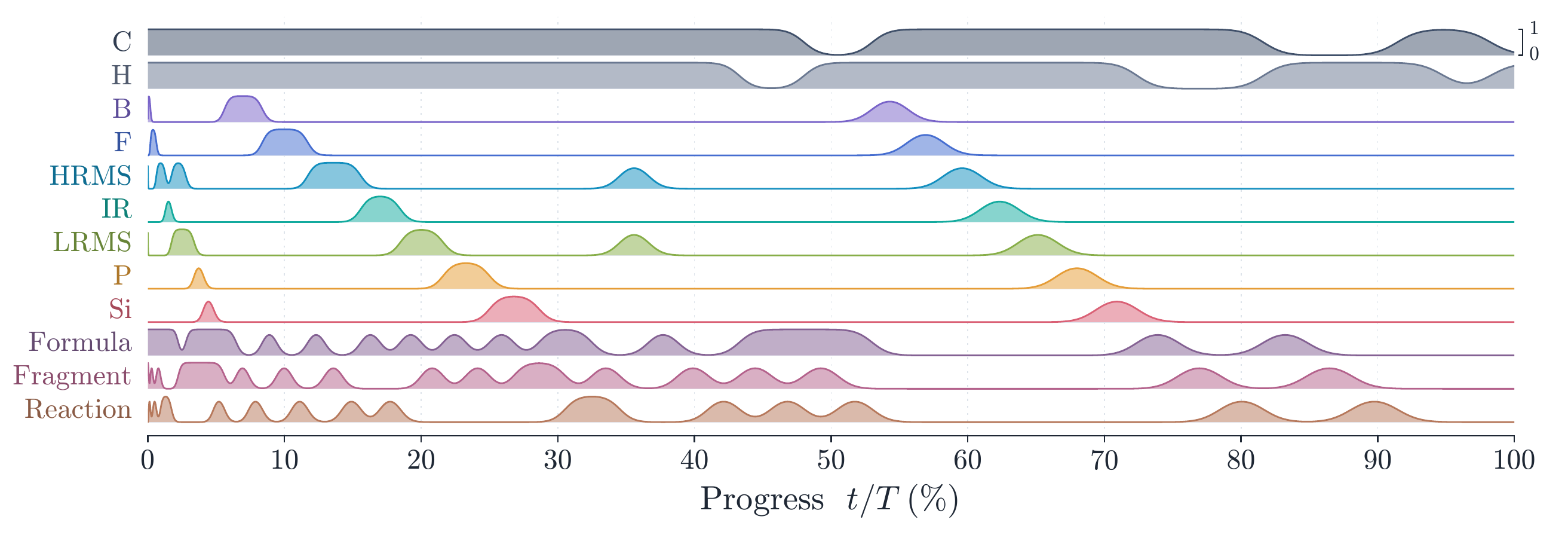}
 \caption{The Gaussian curriculum over 12 types of evidence. Each row gives the marginal probability $\sum_{k:c\in C_k}p_k(u)$ that condition $c$ is available, on a scale from zero to one. Conditions can occur together, and the probability of observing a given nucleus may peak several times as the accompanying evidence changes. The curves show the target distribution before accounting for the number of available examples.}
 \label{fig:curriculum}
\end{reportpanel}
\end{figure}

Summing the rows of Figure~\ref{fig:curriculum} gives the expected number of conditions available over an episode, including those withheld from the opening question. This expectation falls from 5.88 to 1.00, passing through 4.00, 3.00 and 2.02 at successive quarters of the schedule. When the pipeline merges the shards, it uses the schedule to order the examples while preserving each shard's count. In the release capped at 500 examples per condition set, only 52 sets have examples and no molecule qualifies for the six-condition task. The first 1213 of the 12136 training pairs therefore comprise 1022 five-condition tasks and 191 four-condition tasks.

\subsection{World modeling through tool-response cross-entropy}
\label{sec:wm}

Whenever System~2 asks System~1 for candidates or sends a structure to the forward predictor, the response supplies training targets even if the final answer is wrong. Consider two candidates whose carbonyl carbons have different predicted shifts. The terminal reward scores the submitted ranking, but the agent can learn from the predicted shifts of both candidates, including the one it rejects. We use these observations for \emph{world modeling}, training System~2 to anticipate how the tools will respond to its actions.

Learning from the states that follow an agent's actions \citep{earlyagent} involves two design decisions. The first concerns when to train on these observations. ECHO and PaW combine policy learning with observation prediction \citep{echorl,pawrl}, whereas TAPO alternates between policy updates and transition supervision \citep{tapo}. The second concerns what to predict. In agent-authored world modeling, the agent poses questions about each transition \citep{aawm}. We instead use the structure of the NMR interfaces to select response tokens directly, then jointly optimize the policy loss and the cross-entropy on those tokens (\emph{tool CE}).

\begin{figure}[tbp]
 \begin{reportpanel}
 \includegraphics[width=0.70\linewidth]{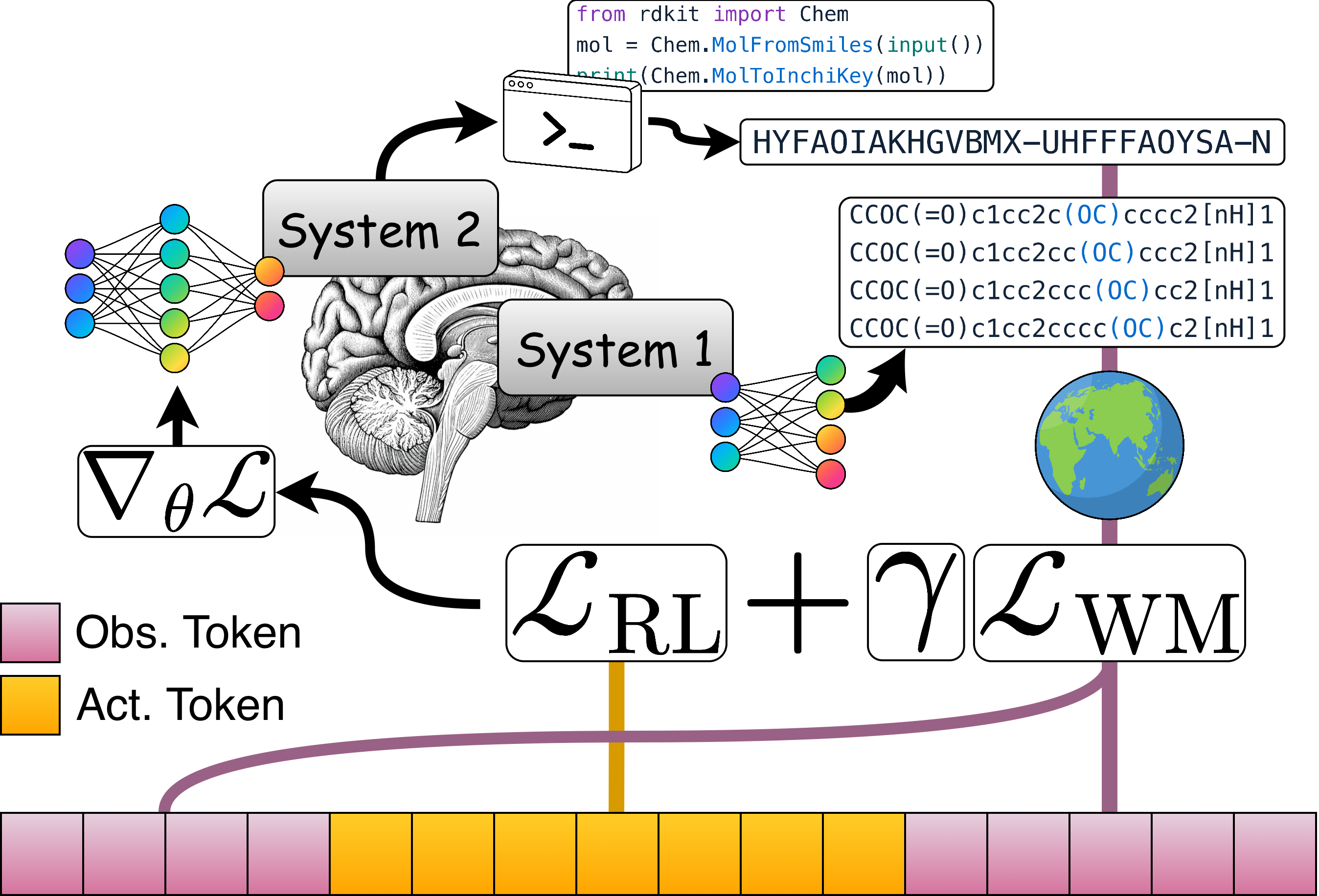}
 \caption{World modeling alongside reinforcement learning. System~2 generates actions (yellow) and observes the results (purple). The policy loss applies to actions, while tool CE applies to selected NMR responses, including candidate lists from System~1. Other observations, such as a structure identifier computed by a program, remain in the context. Both losses update System~2, with System~1 held fixed.}
 \label{fig:wm}
\end{reportpanel}
\end{figure}

Figure~\ref{fig:wm} shows how the two objectives act on disjoint sets of tokens. Let $z_{ij}$ denote token $j$ of trajectory $i$ and $\mathcal O$ the selected observation positions across an optimizer minibatch. The world-modeling loss is the causal cross-entropy on these positions, giving the joint objective
\begin{equation}
 \mathcal L_{\mathrm{WM}}
 =-\frac{\sum_{(i,j)\in\mathcal O}\log\pi_\theta(z_{ij}\mid z_{i,<j})}
 {\max(1,|\mathcal O|)},\qquad
 \mathcal L=\mathcal L_{\mathrm{RL}}+\gamma\mathcal L_{\mathrm{WM}} .
 \label{eq:wm}
\end{equation}
Here $\mathcal L_{\mathrm{RL}}$ includes the clipped policy loss and any reference-policy regularization. Tool CE contributes zero when the minibatch contains no eligible responses. In the joint training experiment, $\gamma=0.15$ sets the weight of this token-level loss independently of $\lambda_{\mathrm{dual}}$, which determines the reward for correcting an expert decision in Eq.~\eqref{eq:dual}.

We restrict the observation mask to complete, successful responses from the candidate generator and the forward predictor. For shell calls, we match the returned text against the receipt recorded by the host and align the verified response with the tokenized transcript. This procedure excludes output paths, truncated previews and error messages. Because we normalize by the total number of eligible tokens across workers, a long candidate list can contribute more to the loss than a short one.

During training, System~2 learns to anticipate the response to its query, while at inference it can check that expectation against the actual tool output. Figure~\ref{fig:val} follows the tool CE loss alongside the correction and exact-match rewards, and Figure~\ref{fig:observed} shows how quickly the joint objective reaches a given reward level.

\subsection{Alignment RL for follow-up questions and written reports}
\label{sec:alignment}

Once the agent can ask follow-up questions, two rollouts that begin with the same spectrum may end with different evidence. If the spectrum admits two substitution patterns, one agent might submit its preferred isomer immediately, while another requests the reaction record and revises its assignment on learning which positions were already substituted in the starting material. Asking a question through \texttt{ask\_user} earns no bonus of its own. The reward depends on how the answer affects the ranking and the explanation. If the record is unavailable, a useful report may instead identify the remaining alternatives and explain which observation could distinguish them.

\paragraph{Evaluating the interpretation.}
We use a language model as a judge \citep{zhengjudge}, taking one sample at temperature zero from Gemini~3.5 Flash \citep{gemini35} by default. A report qualifies for grading if it is nonempty and the submitted list contains an exact or tolerant match. Given the question context, the judge evaluates the report against the first valid candidate. Thus a correct molecule in second place can qualify a report for grading even when the judge must assess the explanation of a different leading candidate.

Following the full rubric in Appendix~\ref{app:rubric}, the judge awards integer marks from zero to four for peak assignment, spectroscopic explanation, integration of evidence, completeness and consistency, calibration of uncertainty, and adherence to the requested format and style. We weight these dimensions by 40, 20, 15, 10, 10 and 5, respectively. Given marks $m_d$ and weights $w_d$, the scorer computes $\sum_d w_dm_d/4$ and then applies a ceiling determined by the judge's severity label. A single critical error limits the score to 60 and multiple critical errors to 40. An explanation of another structure can score at most 25, and a report with no substantive explanation can score at most 10. Lower severity labels leave the weighted total intact.

We map the capped score $s$ to a signed reward by linear interpolation through $(0,-0.08)$, $(60,0)$ and $(100,0.08)$, assigning zero to ineligible or ungraded trajectories. Since the full range of $0.16$ is smaller than the $0.20$ gap between exact matches at ranks one and two, report quality can break ties without reversing this preference when other terms are fixed. Appendix~\ref{app:judge} illustrates the distinction between a plausible assignment and a well-supported one with two reports and a worked scoring example. Figure~\ref{fig:judge} follows the report scores during the separate world-modeling experiment.

\paragraph{When small differences in report quality dominate an update.}
In a pilot run with an earlier training schedule, all four first choices were correct in 55.3\% of the groups retained over steps 101--120 and in 29.0\% over the longer interval of steps 101--249. Within such a group, small differences in report quality can account for the entire policy gradient signal if all other reward terms agree. For instance, scores of $(1.075,1.080,1.080,1.080)$ span just 0.005, yet centering them and dividing by the sample standard deviation yields advantages of approximately $(-1.5,0.5,0.5,0.5)$. Reducing the report weight scales the numerator and denominator together. This interaction between grading and group filtering helped motivate our two-stage schedule, which gives the policy sustained practice at identifying structures before introducing the report objective.

\subsection{Training configurations}
\label{sec:training-config}

We use vLLM \citep{vllm} to sample rollouts and verl \citep{hybridflow} to update the policy. Both configurations in Table~\ref{tab:training-config} use eight-way tensor parallelism for generation. For policy updates, the 27B model uses four-way sequence parallelism, while Flash Next combines eight-way sequence parallelism with eight-way expert parallelism. In the two-tool Claude Code setup, the agent accesses the NMR services through a local command line and can take up to 60 turns per episode. This limit on the entire interaction is independent of the call threshold that triggers the tool-count penalty.

\begin{table}[tbp]
 \begin{reportpanel}
 \caption{Representative training recipes for the two model sizes. The Flash Next configuration uses Claude Code with both NMR tools. Prompt and response limits are given in tokens.}
 \label{tab:training-config}
 \small
 \begin{tabular*}{\linewidth}{@{\extracolsep{\fill}}lll@{}}
 \toprule
 Setting & 27B & 176B Flash Next \\
 \midrule
 Update backend & FSDP & VeOmni \\
 Nodes $\times$ GPUs & $2\times8$ & $5\times8$ \\
 Advantage and sampling & GRPO with DAPO filtering & RLOO \\
 Prompts per update $\times$ rollouts & $32\times4$ & $30\times4$ \\
 Prompt and response limits & 4300 and 40960 & 32768 and 65536 \\
 Temperature and top-$p$ & 0.8 and 1.0 & 0.8 and 1.0 \\
 Clip interval & $[0.80,1.28]$ & $[0.80,1.28]$ \\
 Peak learning rate & $10^{-6}$ & $10^{-6}$ \\
 Warmup and decay & 5\%, cosine & 3\%, cosine \\
 Reference KL coefficient & 0.005 & 0 \\
 Entropy coefficient & 0 & 0 \\
 \bottomrule
 \end{tabular*}
\end{reportpanel}
\end{table}

The Flash Next recipe uses 30 questions with four rollouts each, giving 120 trajectories per update. In the 27B DAPO recipe, dynamic filtering requires sampling a larger pool of questions. We draw prompts in batches of 96 to retain 32 groups of four, or 128 trajectories per update. For curriculum training, we disable shuffling to preserve the order established in Section~\ref{sec:curriculum}.

\FloatBarrier
\section{Benchmark results}\label{sec:results}
\subsection{Models and comparisons}
We post-train two Qwen backbones \citep{qwen3,q27,qflash,qflashreport} to serve as System~2. ShiftMind-27B builds on Qwen3.8-27B, while ShiftMind-176B builds on Qwen3.8-Flash-Next. The 176B designation includes 125B backbone parameters and 51B $n$-gram embedding parameters. The backbone activates 6B parameters per token, and the model card lists a separate 4B multi-token prediction module.

Alongside GPT-6.3 Astra, GPT-6.2 Astra, Gemini 4 Neon and Claude Opus 5.5
\citep{astra63,astra62,neon,opus}, we evaluate five systems both with and
without our NMR tools. These paired comparisons cover Kimi K3.1 Pro, two
snapshots of DeepSeek-V4.1-Flash, Qwen4-Max and GLM-5.4
\citep{kimi,ds1214,ds1017,qmax,glm}. Table~\ref{tab:main} lists the reasoning effort for each external model and both Qwen backbones. We keep the setting fixed across tool conditions.

Each agent receives the evidence in the question, in Chinese for ST-524
and English for FN-500, and returns a ranked list of structures. We score
the first match to the reference using the conventions in
Section~\ref{sec:data}. Where indicated, we supply the inverse generator
and the forward shift predictor. Because other aspects of the runtime can
vary across systems, we compare complete configurations here and examine
the harness in detail in Section~\ref{sec:behavior}.

\begin{table}[!htbp]
\begin{reportpanel}\small
\caption{\textbf{Results on ST-524 and FN-500.} We report
Top-1 accuracy for agents and the fraction of questions for which \tool{nmr\_generate} returns the reference within the stated rank, both as percentages.
A check mark indicates access to the two NMR tools and a cross indicates evaluation without them. ShiftMind-176B-RL achieves the highest scores (bold) using the looped Flash Next model with recursive self-improvement (RSI) at inference time (Sections~\ref{sec:variants-loop} and~\ref{sec:variants-rsi}).}
\label{tab:main}
\setlength{\tabcolsep}{5.2pt}
\newcommand{\effort}[1]{\enspace{\color{muted}+\nobreakspace\texttt{#1}}}
\begin{tabular*}{\linewidth}{@{\extracolsep{\fill}}lcrrr@{}}
\toprule
Model or proposal list & Tools & ST-524 & FN-500 & Overall\\
\midrule
GPT-6.3-Astra\effort{max} & $\times$ & 89.31 & 89.20 & 89.25\\
GPT-6.2-Astra\effort{max} & $\times$ & 87.21 & 83.60 & 85.41\\
Gemini-4-Neon\effort{xhigh} & $\times$ & 88.30 & 85.56 & 86.93\\
Claude-Opus-5.5\effort{xhigh} & $\times$ & 85.84 & 82.63 & 84.23\\
\midrule
Kimi-k3.1-Pro\effort{max} & $\times$ & 62.60 & 41.80 & 52.20\\
 & $\checkmark$ & 87.21 & 88.60 & 87.91\\
DeepSeek-v4.1-Flash-1214\effort{max} & $\times$ & 64.69 & 42.60 & 53.64\\
 & $\checkmark$ & 87.02 & 85.60 & 86.31\\
DeepSeek-v4.1-Flash-1017\effort{max} & $\times$ & 60.69 & 38.20 & 49.45\\
 & $\checkmark$ & 85.31 & 87.20 & 86.25\\
Qwen4-Max\effort{max} & $\times$ & 65.65 & 46.20 & 55.93\\
 & $\checkmark$ & 84.54 & 84.00 & 84.27\\
GLM-5.4\effort{max} & $\times$ & 49.81 & 23.40 & 36.61\\
 & $\checkmark$ & 65.84 & 64.20 & 65.02\\
\midrule
Qwen3.8-27B\effort{xhigh} & $\times$ & 28.05 & 4.20 & 16.13\\
Qwen3.8-Flash-Next\effort{xhigh} & $\times$ & 32.06 & 8.00 & 20.03\\
 & $\checkmark$ & 82.19 & 80.47 & 81.33\\
\midrule
\color{accent}\bfseries ShiftMind-27B-RL & $\checkmark$ & 77.29 & 83.20 & 80.25\\
\color{accent}\bfseries ShiftMind-176B-RL & $\checkmark$ & \textbf{91.41} & \textbf{90.20} & \textbf{90.82}\\
\midrule
\tool{nmr\_generate} hit@1 &  & 74.62 & 75.80 & 75.21\\
\tool{nmr\_generate} hit@5 &  & 82.44 & 89.80 & 86.12\\
\tool{nmr\_generate} hit@10 &  & 86.83 & 91.00 & 88.92\\
\tool{nmr\_generate} hit@20 &  & 87.40 & 91.40 & 89.40\\
\bottomrule
\end{tabular*}
\end{reportpanel}
\end{table}

\subsection{What the tool comparisons establish}
\paragraph{Access to a specialist.}
All five external models evaluated with and without the two tools gain
more on FN-500 than on ST-524. On FN-500, improvements range from 37.80
percentage points for Qwen4-Max (46.20\% to 84.00\%) to 49.00 points for
the October DeepSeek snapshot (38.20\% to 87.20\%). The corresponding range
on ST-524 is 16.03 to 24.62 points. One possible explanation lies in how
directly the agent can pass the evidence to the generator. FN-500 uses a
uniform input format, whereas some ST-524 questions include information
that the agent must apply separately, such as a description of a reaction.

\paragraph{Training with access to the same tools.}
On ST-524, Flash Next reaches 32.06\% without tools and 82.19\% with both NMR tools, while ShiftMind-176B reaches 91.41\%. On FN-500, the corresponding scores are 8.00\%, 80.47\% and 90.20\%. ShiftMind-27B reaches 77.29\% on ST-524 and 83.20\% on FN-500 at the lowest estimated cost per evaluation on both benchmarks (Figure~\ref{fig:front}).

\paragraph{Performance across benchmarks.}
ShiftMind-176B leads GPT-6.3-Astra by 2.10 percentage points on ST-524 and one point on FN-500. It ranks the reference first on 930 of 1024 questions (90.82\% overall), compared with 89.25\% for GPT-6.3-Astra.

\subsection{What the proposal list can explain}
For a fixed list of $k$ candidates, hit@$k$ sets an upper bound on selection accuracy. Expanding the list from one candidate to five raises coverage on FN-500 by 14.00 percentage points, while extending it to ten and then twenty adds only 1.20 and 0.40 points. On ST-524 the corresponding gains are 7.82, 4.39 and 0.57 points.

ShiftMind-176B improves on System~1's first choice by 16.79 percentage points on ST-524 and 14.40 on FN-500. Its Top-1 accuracy exceeds System~1's hit@20 by 4.01 points on ST-524 and falls 1.20 points short on FN-500. As Section~\ref{sec:behavior} and Appendix~\ref{app:cases} show, System~2 can call System~1 again with revised inputs or construct a new candidate.

\section{How System 2 learns to use System 1}\label{sec:behavior}
The gains in Table~\ref{tab:main} raise a question about the division of labor between the two systems. As System~2 learns, does it elicit better proposals from System~1, make better use of alternatives already on the list, or both? We trace the four activities in Figure~\ref{fig:dual} through training episodes from the two RL stages.

\subsection{Dual reward and world modeling during training}
\begin{figure}[!htbp]
\begin{reportpanel}
\pic{.88}{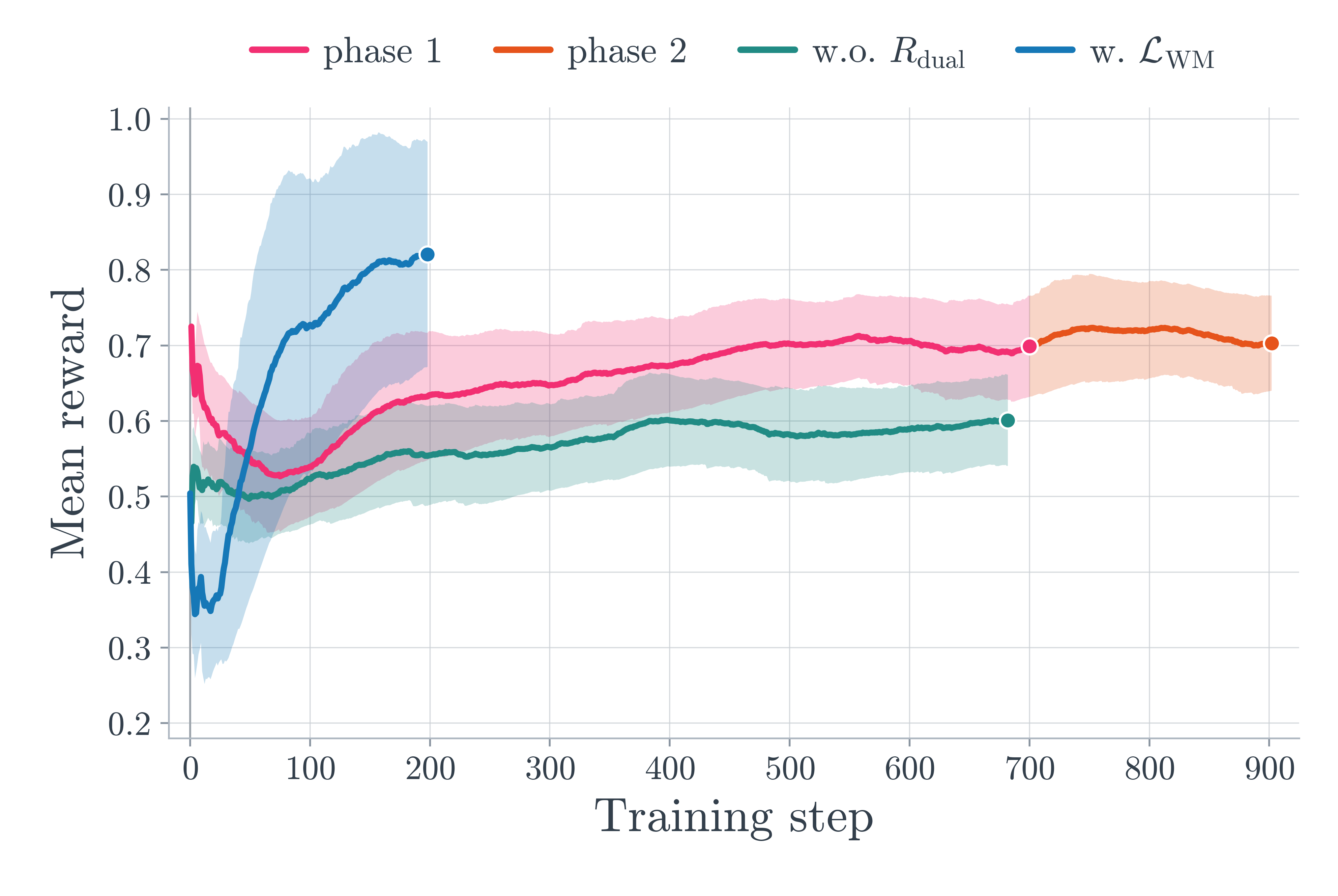}
\caption[Evolution of mean reward during two-stage reinforcement learning.]{\textbf{Evolution of mean reward during two-stage reinforcement learning.}
Phase~1 uses mixed reinforcement learning (Mixed RL) to improve molecular structure elucidation. After step 700, Phase~2 aligns the model for user interaction by introducing an LLM-as-a-Judge reward for spectral interpretation reports and a proactive questioning tool (Proactive). As the model identifies gaps in the evidence during reasoning, it can ask the user for reaction information, structural fragments, a molecular formula or spectra from other modalities. The curves are smoothed with an exponential moving average.\\[3pt]
The control curve without the dual reward (green) lies 0.0845 below the main curve on average. Joint training with the world modeling loss $\mathcal L_{\mathrm{WM}}$ (blue) yields faster reward growth. Starting at step 77, the curve stays at or above 0.70 for 20 consecutive steps, 410 steps earlier than the main curve. At step 198 it reaches 0.821, exceeding the main curve by 0.188 at the same step. The number of training steps required falls by 84.2\%.}
\label{fig:observed}
\end{reportpanel}
\end{figure}

Figure~\ref{fig:observed} follows Flash Next (176B) through both stages of RL. By the end of mixed RL, System~2 has learned to test competing structures against the supplied observations. Alignment RL extends that task to deciding which additional evidence to request and explaining how it bears on the final choice.

\begin{figure}[!htbp]
\begin{reportpanel}
\pic{.486}{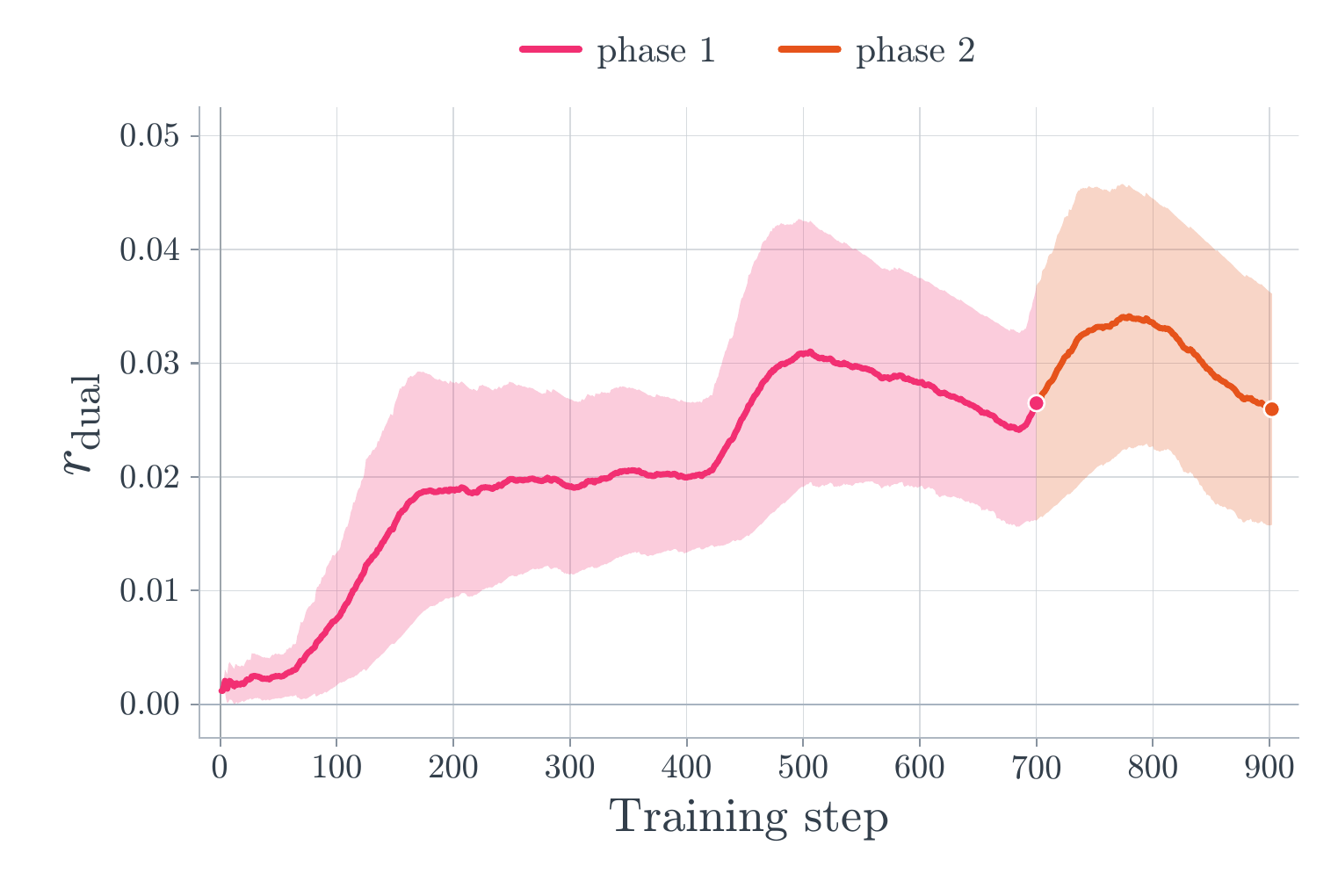}\hfill\pic{.486}{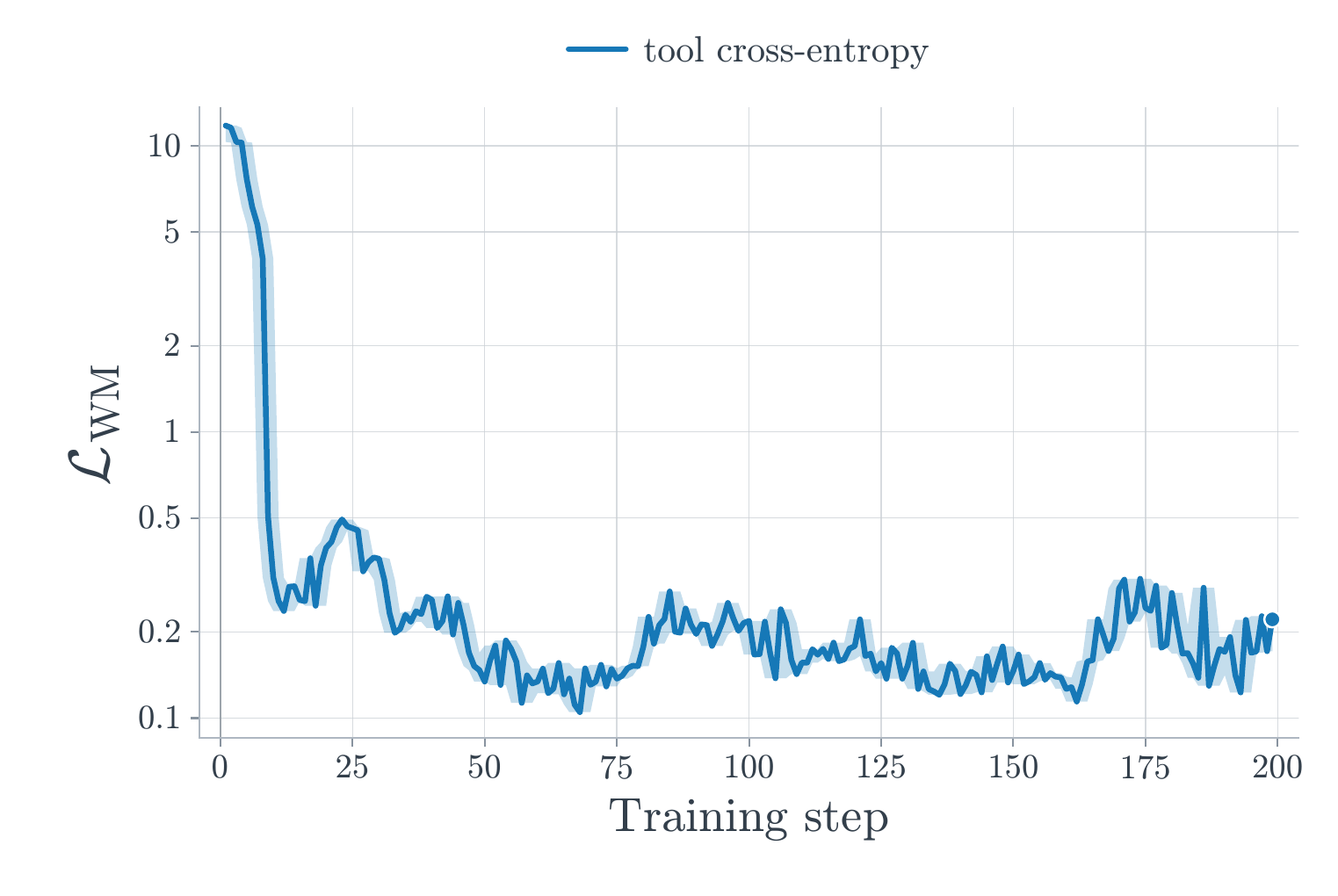}\par\medskip
\pic{.486}{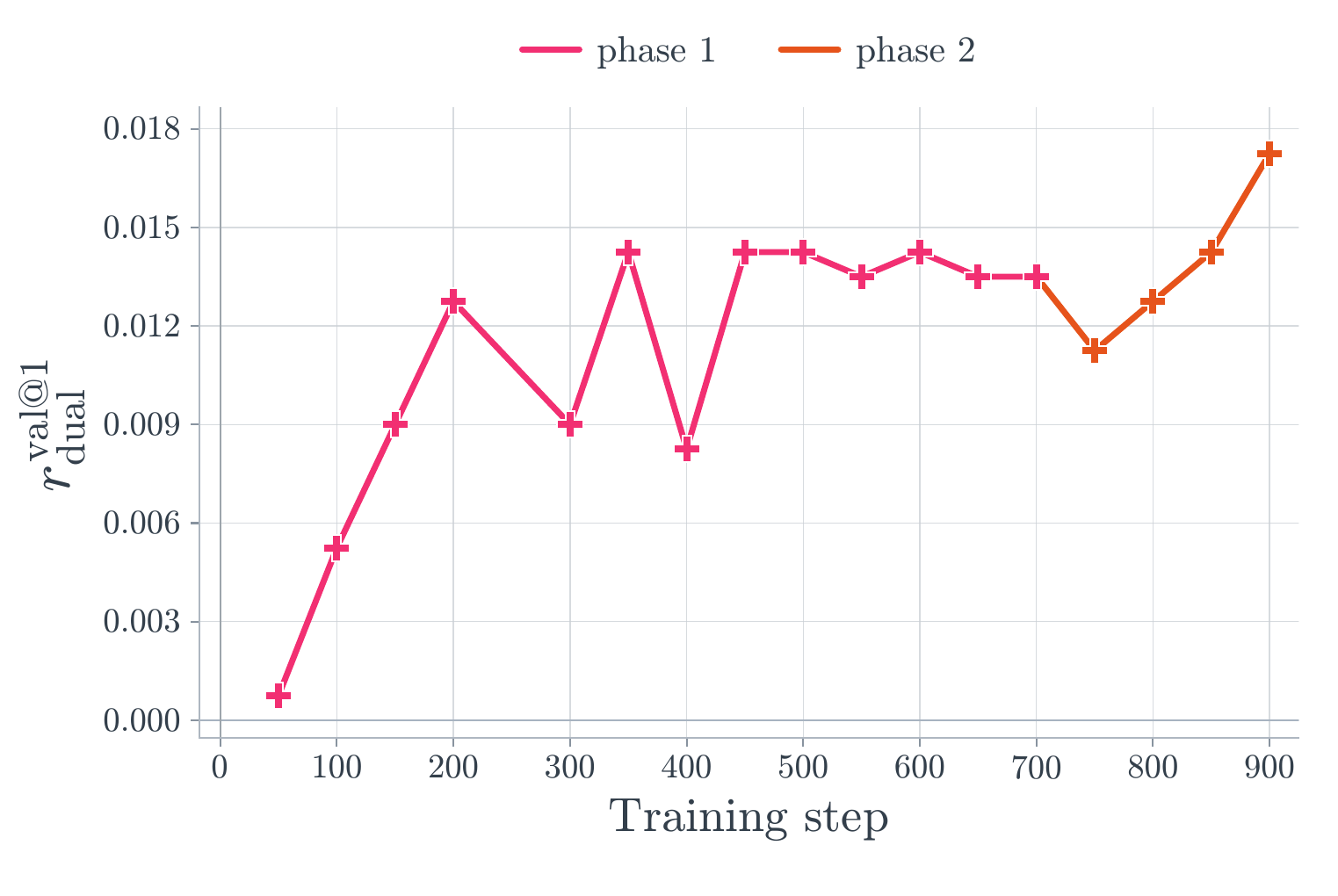}\hfill\pic{.486}{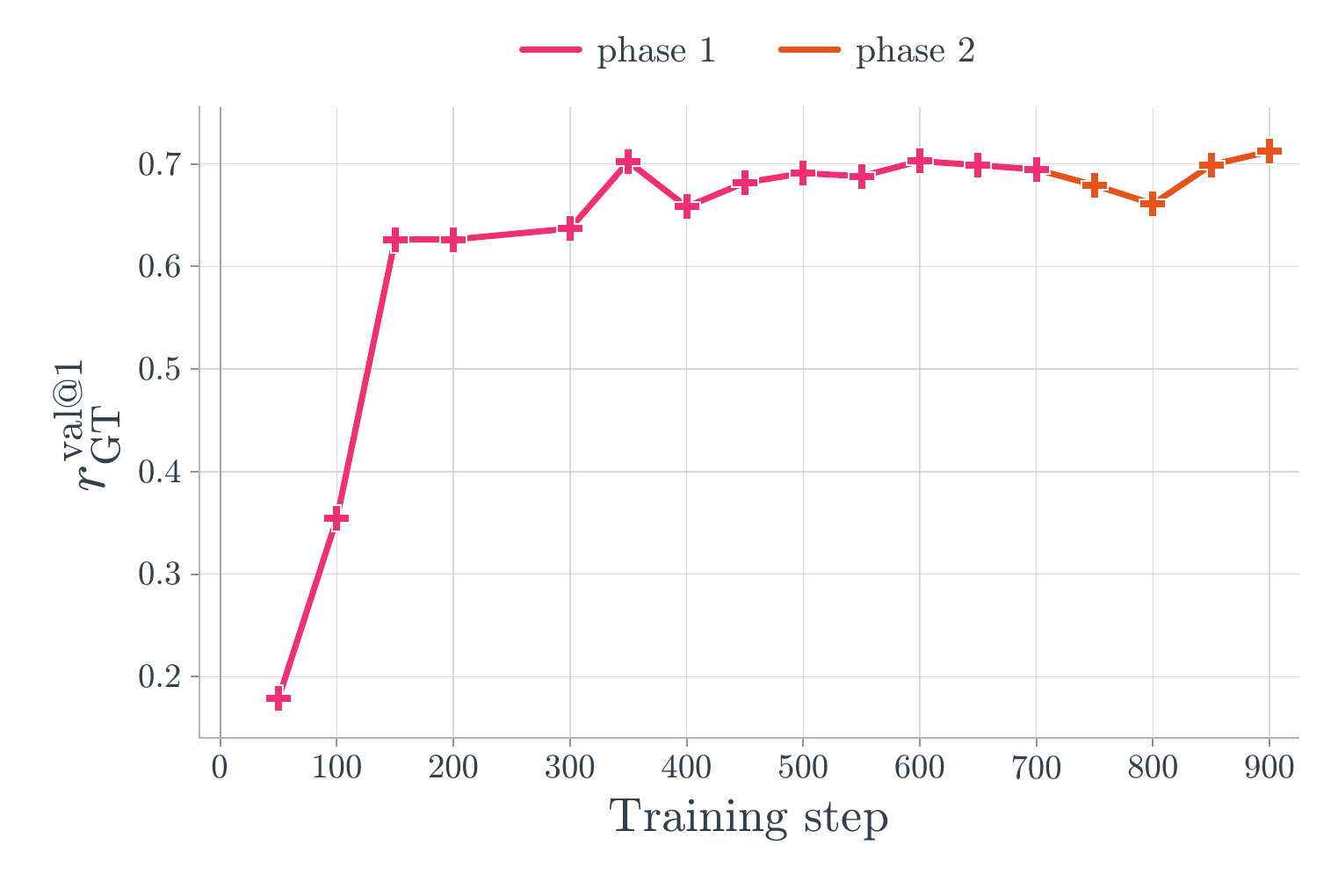}
\caption{\textbf{Training signals and held-out performance.} The top row shows the mean dual reward during two-stage training (left) and the unweighted tool cross-entropy $\mathcal L_{\mathrm{WM}}$ over all 199 updates of the world modeling experiment (right, blue, logarithmic vertical axis). The blue line connects the recorded losses, with shading spanning the local minimum and maximum within two updates on either side. Crosses in the bottom row mark validation dual reward and exact structure reward at 17 checkpoints. We sample one response per question (\texttt{@1}) and retain the rank discount within each response. Pink and orange mark mixed and alignment RL, respectively.}
\label{fig:val}
\end{reportpanel}
\end{figure}

\paragraph{Ablating the dual reward.}
In the ablation in Figure~\ref{fig:observed}, mean reward falls by 0.0845 when we remove the dual reward. Whereas the structure reward gives equal credit for confirming a correct proposal and overturning an incorrect one, the bonus specifically rewards System~2 for recovering the answer when every first choice was wrong. Figure~\ref{fig:val} tracks how often System~2 succeeds on held-out questions.

\paragraph{Faster convergence with world modeling.}
By predicting the response to each eligible tool call, System~2 receives supervision well before it submits a structure. The blue curve in Figure~\ref{fig:observed} rises faster and reaches a higher reward, exceeding the main curve by 0.188 at step 198. The first 20-step interval with mean reward at or above 0.70 begins at step 77 on the blue curve and at step 487 on the main curve, a reduction of 84.2\%. Tool cross-entropy itself falls from 11.76 at the first update to 0.31 at the tenth and averages 0.183 over the final 20 updates.

The mean correction bonus peaks at 0.0310 during mixed RL and 0.0341 during alignment RL. With the default $\lambda_{\mathrm{dual}}=0.15$ in Eq.~\eqref{eq:dual}, these peaks imply that roughly 21\% and 23\% of all sampled trajectories earn the bonus under the same averaging scheme.

On the internal validation set, the exact structure reward rises from 0.1790 at step 50 to 0.6264 at step 150. After dipping to 0.6610 at step 800, it reaches its highest recorded value of 0.7122 at step 900. The dual reward climbs from 0.00075 at step 50 to 0.01275 at step 200 and, following a dip at step 750, rises over three successive evaluations to 0.01725. At that checkpoint, 11.5\% of validation responses place the reference first even though every call to System~1 ranked another structure first.

\subsection{How far down the System 1 list does System 2 look?}
We compare the Claude Code harness (\texttt{cc}) with a baseline that orchestrates the two NMR tools through a system prompt. The two archives contain 115328 and 87168 trajectories, respectively. For a direct comparison we use the 680 step indices present in both archives, giving 87040 trajectories per harness.

\begin{figure}[htbp]
\begin{reportpanel}
\pic{1}{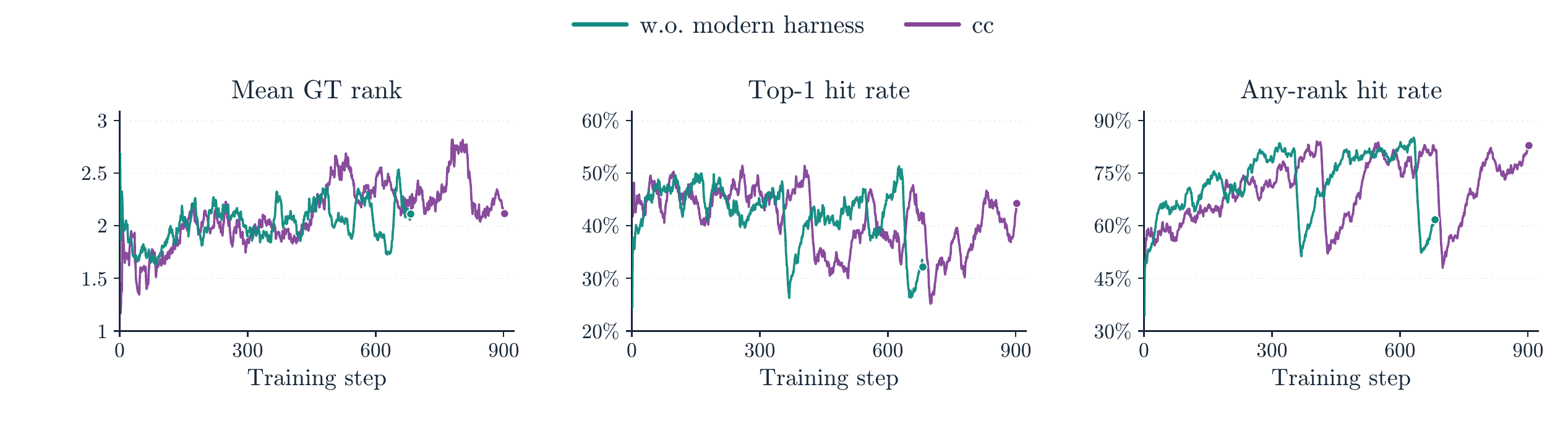}
\caption{\textbf{Rank and coverage of the reference structure under two harnesses.} Both hit rates count each valid list with a known reference once. For mean rank, we further require that the list contain the reference and that the trajectory earn a positive exact-match reward. The curves for \texttt{cc} (purple) and the prompt-driven baseline (teal) use a trailing window of up to 15 recorded steps.}
\label{fig:generation}
\end{reportpanel}
\end{figure}

For each returned list, we record the first rank at which either the candidate SMILES or its stored canonical form matches the reference. In the first 50 steps of \texttt{cc}, the reference appears in 1414 of 2449 evaluable lists and ranks first in 1123. By the last 50 steps, it appears in 5274 of 6698 lists and ranks first in 2729. Subtracting the first-place hits reveals how often the agent could recover the answer by looking \emph{below} rank one. The share of calls offering this opportunity rises from $291/2449=11.9\%$ to $2545/6698=38.0\%$, even as the first-choice hit rate falls from 45.9\% to 40.7\%.

The same shift is evident among calls for which the list contains the reference and the final submission earns exact-match credit. In this subset, the mean rank of the reference moves from 1.63 to 2.19 (Figure~\ref{fig:generation}, left), placing it farther down the list on average. With System~1 frozen, System~2 can broaden the search by requesting longer lists and calling the generator more often. The number of generation calls per trajectory rises from 0.43 in the first window to 1.05 in the last.

The advantage of \texttt{cc} is most pronounced in the final 50 shared steps (633--682). Across 6673 lists from \texttt{cc} and 6304 from the prompt baseline, System~1 places the reference first in 43.37\% versus 30.35\% of calls and anywhere in the list in 81.28\% versus 58.31\%. The additional coverage gives System~2 more opportunities to choose among plausible alternatives by testing them against the spectrum.

\subsection{Tool reliability and trajectory reward}
To relate tool use to the quality of the final answer, we compute the mean total reward of trajectories that invoke tool $u$ at least once, $\mathbb{E}[R(\tau)\mid N_u(\tau)\ge 1]$, where $N_u(\tau)$ counts invocations along trajectory $\tau$. A trajectory can contribute to several tool columns but only once to each, even if the agent runs the same predictor on ten different molecules. For execution reliability, we instead count individual nonempty responses and classify each by whether the tool completed successfully, regardless of the candidate's correctness.

\begin{figure}[htbp]
\begin{reportpanel}
\pic{1}{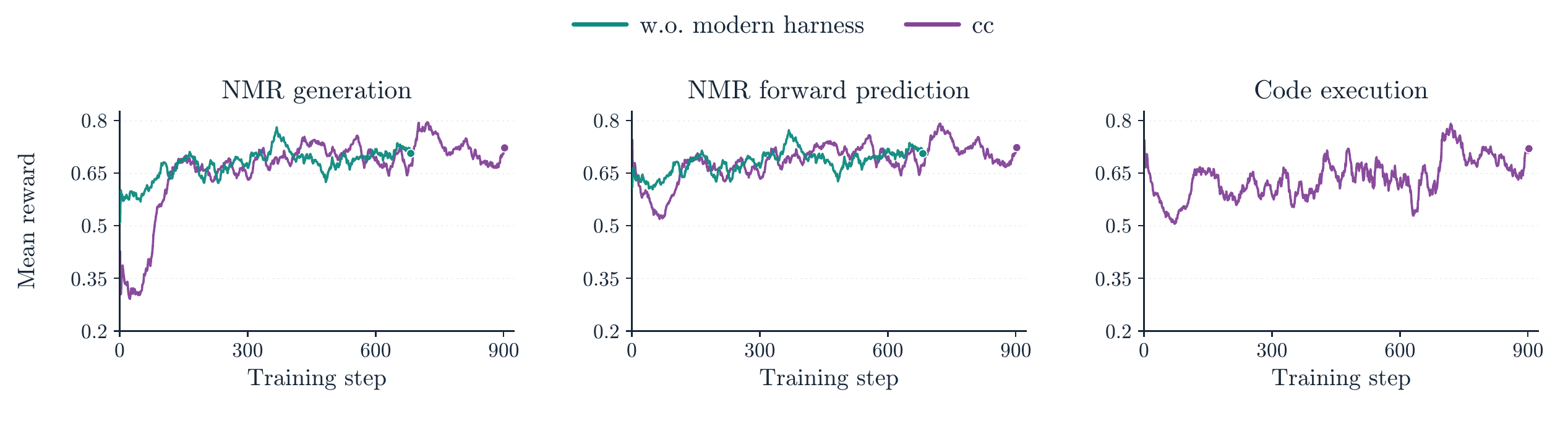}\par\smallskip
\pic{1}{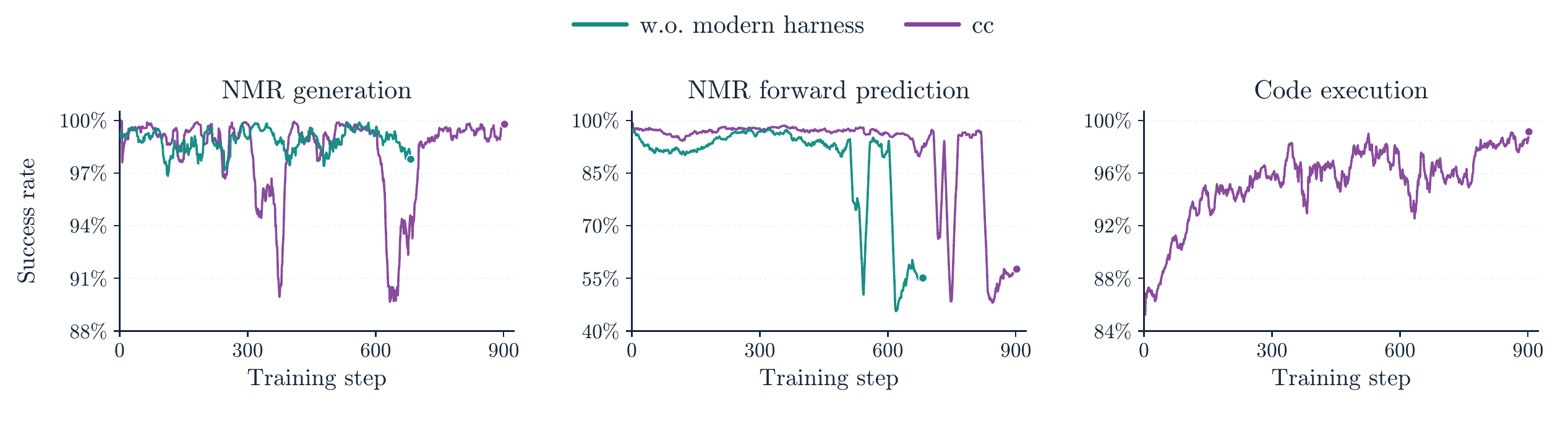}
\caption{\textbf{Trajectory reward and tool reliability.} For candidate generation, forward prediction and code execution, the top row shows mean reward conditional on using the tool and the bottom row gives the fraction of nonempty responses classified as successful. Colors and averaging windows follow Figure~\ref{fig:generation}. Both metrics are undefined for code execution in the prompt-driven baseline, which made no such calls.}
\label{fig:tools}
\end{reportpanel}
\end{figure}

Between the first and last 50 recorded steps of \texttt{cc}, mean reward increases most sharply for trajectories that use the generator, from 0.317 to 0.686. Over the same windows, it rises from 0.589 to 0.690 for forward prediction and from 0.588 to 0.666 for code execution. Both NMR tools reach about 0.72 by the end of the prompt-driven run. The populations behind these averages also change as the agent learns which questions to tackle with each tool. In \texttt{cc}, for example, the agent executes code in 5950 of 6400 trajectories early in training but in only 2108 of 6400 near the end. The conditional means reflect this selection as well as task performance.

The generator succeeds on over 99\% of nonempty responses in both windows of \texttt{cc}. Over the same period, the success rate for code execution rises from 87.6\% to 98.5\%, while that of the forward predictor falls from 97.5\% to 56.1\%. Periods of low reliability coincided with instability in the sandbox service under concurrent load. Even so, trajectories that use the forward predictor retain relatively high rewards. 

\subsection{When does System 2 move from proposal to verification?}
To locate verification within a trajectory, we turn to 76544 logged rollouts from four earlier 27B runs covering 15580 distinct input texts, retaining repeated samples and incomplete responses. After retokenizing the stored inputs and outputs with the backbone tokenizer, we obtain a median context length of 19890 tokens, with quartiles at 13893 and 30167. These counts include both the agent's actions and the results returned by its tools.

\begin{figure}[htbp]
\begin{reportpanel}
\pic{1}{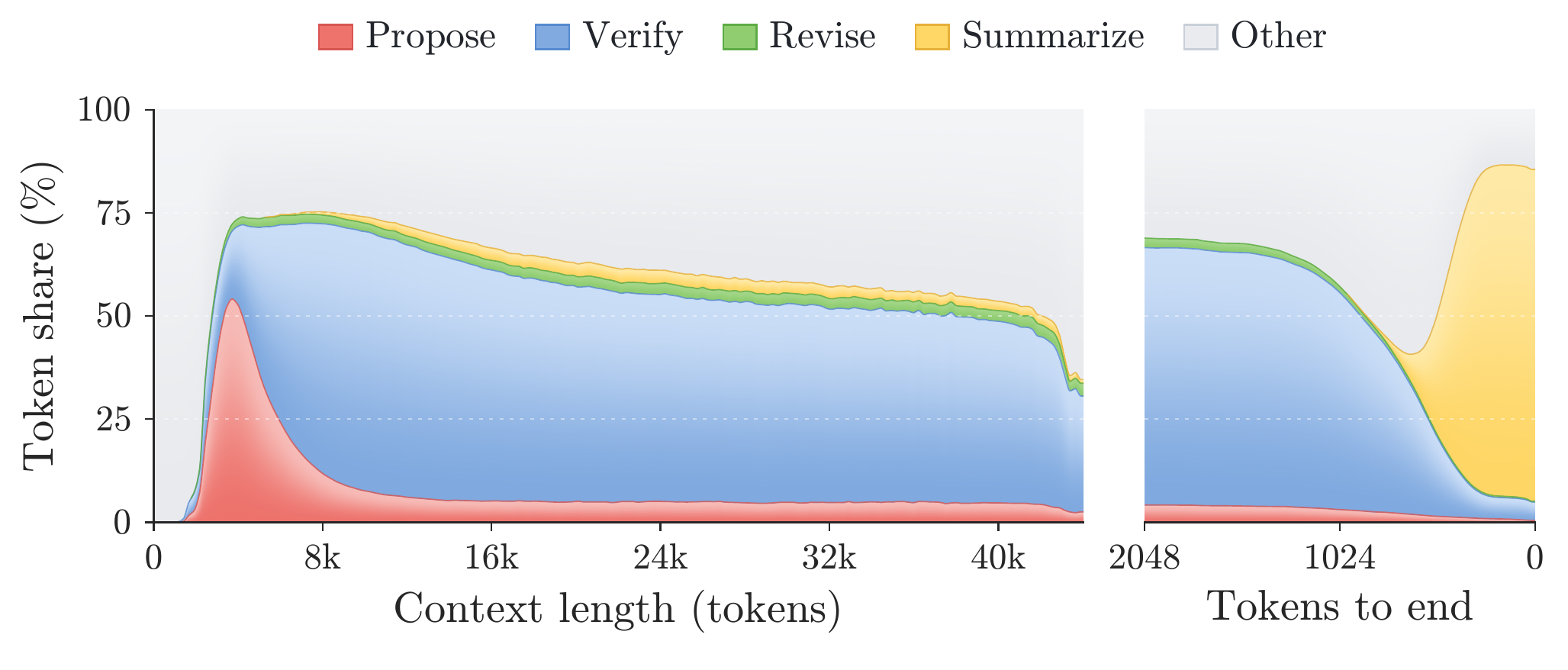}
\caption{\textbf{Reasoning activities aligned to the start and end of each trajectory.} The left panel groups tokens into bins of 256 from the start of the full context, while the right aligns the last 2048 output tokens at the recorded endpoint in bins of 32. Each band represents a share of the tokens present in that bin. Gray includes input and unclassified material. The four activity colors follow Figure~\ref{fig:dual}.}
\label{fig:phases}
\end{reportpanel}
\end{figure}

We label tool calls and their responses by function, identify structured final answers and classify local text in windows of up to 128 tokens, leaving ambiguous spans in a separate category. When several cues coincide, we give revision priority over proposal and verification. A revision can concern either a peak assignment or the molecular graph itself. Of the 69219 rollouts in which the agent calls the generator, 67696 contain a subsequent call to a verification tool.

The share of tokens devoted to proposing candidates peaks at 54.1\% in the 3584--3840 bin. Verification overtakes proposal at 5120--5376 and accounts for 62.9\% of tokens at 9984--10240. As we move farther into the context, shorter trajectories drop out of the denominator. Aligning the same records at their endpoints (Figure~\ref{fig:phases}, right) lets us see how the agent finishes its work across trajectories of different lengths. Verification still occupies 60.3\% of tokens between 2048 and 1024 tokens from the end, whereas the summary accounts for 80.2\% of the final 256 tokens.

\begin{figure}[htbp]
\begin{reportpanel}
\pic{.94}{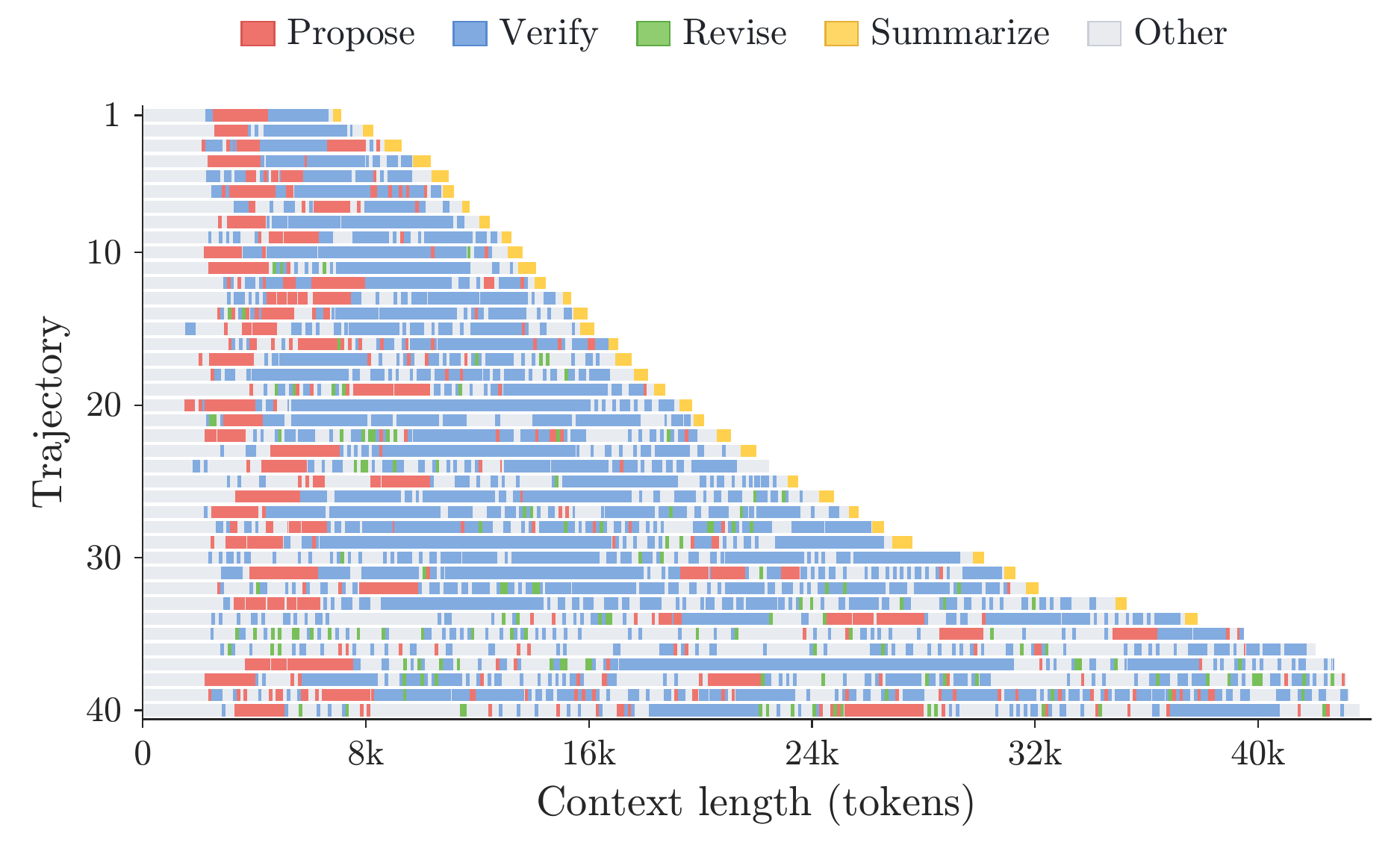}
\caption{\textbf{Individual paths from proposal to submission.} We divide trajectories into 40 equal-frequency groups by length and draw one from each using seed 38, without filtering by reward. Each row preserves absolute token positions, with white space marking the end of the record. In several rows, brief revisions punctuate longer stretches of verification.}
\label{fig:examples}
\end{reportpanel}
\end{figure}

Individual trajectories reveal how often the agent returns to an earlier activity. In Figure~\ref{fig:examples}, row 27 contains several brief revisions, while row 31 returns to candidate generation well into the trajectory. Although revision occupies just 2.03\% of all context tokens, 48330 trajectories (63.1\%) contain at least one revision cue. After we collapse consecutive events of the same kind, 24880 trajectories (32.5\%) contain a verify--revise--verify sequence. The estimate falls to 29.0\% when we halve the text window to 64 tokens and to 14.4\% under a stricter definition that counts only repair calls and explicit correction language. The point at which verification overtakes generation stays in the same bin under both window sizes.

\subsection{When does System 2 depart from the first proposal?}
An agent that reconsiders an assignment may still submit the expert's original first choice. To trace the origin of the final top-ranked structure, we compare it with every parseable generator output using canonical SMILES that retain stereochemical labels. This comparison is possible for 54566 trajectories and requires no reference answer.

\begin{table}[htbp]
\begin{reportpanel}\small
\caption{\textbf{Origin of the agent's first choice.} The three rows partition the comparable trajectories according to where the submitted molecule first appears. The second row can include the leading candidate from a later call. The final column gives the percentage of trajectories in each row that contain at least one revision cue.}
\label{tab:provenance}
\begin{tabular*}{\linewidth}{@{\extracolsep{\fill}}lrrr@{}}
\toprule
Source of the submitted structure & Count & Share (\%) & Revision cue (\%)\\
\midrule
First choice on the first usable list & 36519 & 66.93 & 57.53\\
Elsewhere in the returned lists & 14722 & 26.98 & 63.52\\
Absent from all parseable lists & 3325 & 6.09 & 83.97\\
\bottomrule
\end{tabular*}
\end{reportpanel}
\end{table}

As Table~\ref{tab:provenance} shows, more than half the trajectories that retain the expert's original first choice contain a revision cue, consistent with an agent revisiting a peak assignment and arriving at the same structure. Such cues are particularly common when the submitted molecule falls outside the logged candidate pool, occurring in 2792 of 3325 cases.

\subsection{Quality of the written interpretation}
\begin{figure}[htbp]
\begin{reportpanel}
\pic{.76}{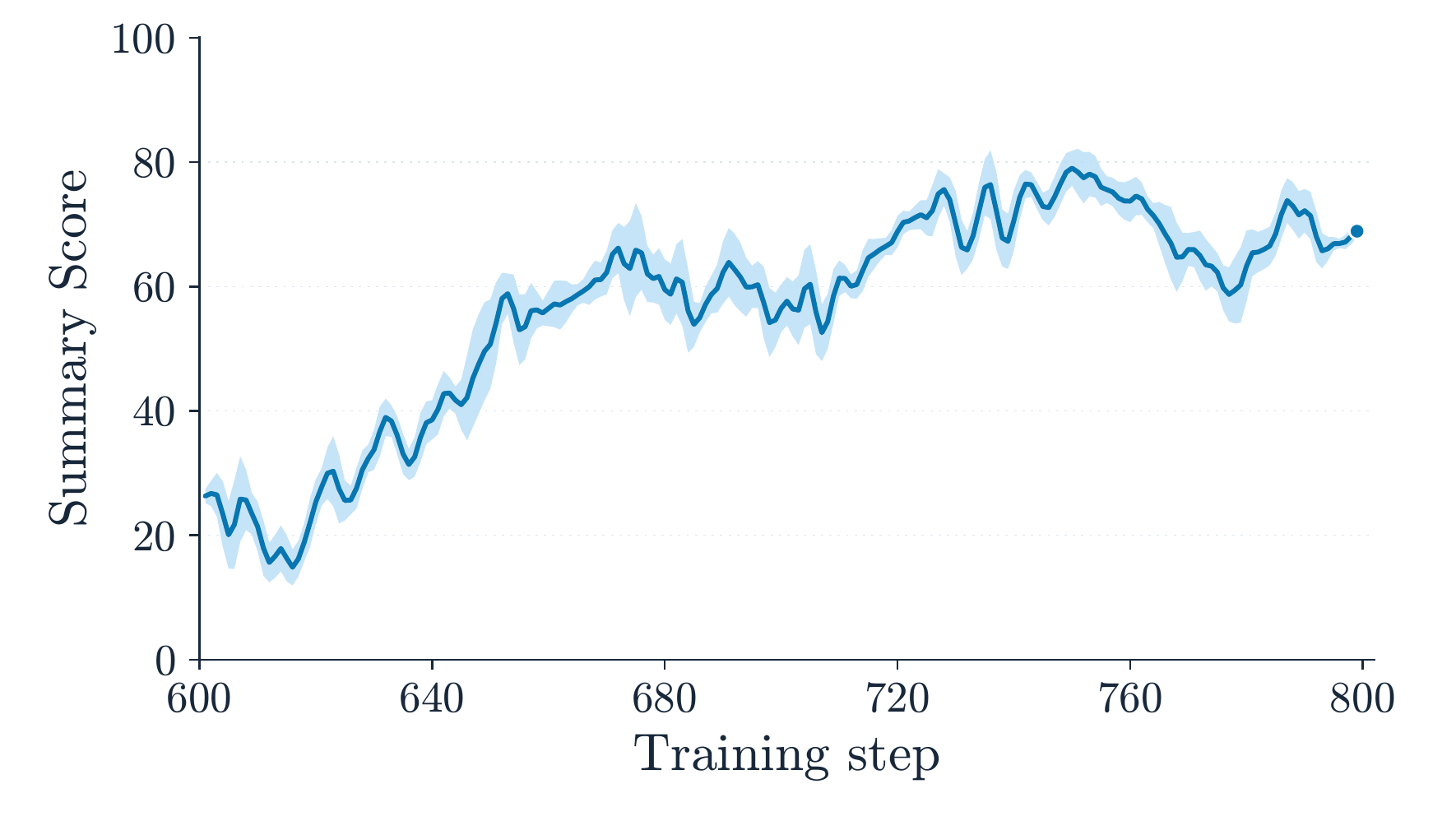}
\caption{\textbf{Interpretation scores.} We average 128 rollout scores per update and smooth the means with a centered Gaussian window of standard deviation one step and radius three. The band shows local variation in the step means.}
\label{fig:judge}
\end{reportpanel}
\end{figure}

Under the rubric in Appendix~\ref{app:rubric}, the average of the raw step means rises from 24.42 over the first ten updates to 68.40 over the last ten on a 100-point scale. The smoothed score peaks near 80 before declining and partially recovering. Since the judge evaluates peak assignments and the links between signals for a supplied structure, a report can earn credit for a sound explanation of a plausible isomer even when the agent has identified the wrong molecule.

The prompt for Figure~\ref{fig:summary102} specifies that the molecule contains a trifluoromethyl group, leaving its position open. System~2 identifies the carbonyl bonded to this group from the carbon--fluorine coupling at 191.4~ppm. Its assignment of chlorine to the aromatic ring rests on less specific evidence, since other substituents can give similar carbon shifts. The rubric rewards reports that make such differences in confidence clear.

\FloatBarrier
\section{Post-training studies}
\label{sec:variants}

An agent can propose the correct structure and even predict its spectrum
before settling on a different molecule. After 450 RL updates, for
example, the 27B policy includes the reference among its first three
answers on 436 questions in ST-524 but ranks it first on only 405.
In the remaining 31 cases, the decisive step was choosing among
structures the agent had already proposed.

World modeling teaches System~2 to anticipate a tool's response (Section~\ref{sec:wm}). How can it learn when the response warrants a change in ranking? We investigate three ways to improve that judgment. On-policy distillation lets a teacher guide the student at the point of uncertainty. With a looped Transformer, we explore whether more computation per token helps the model weigh the evidence. We then hold the looped model fixed and use recursive self-improvement to refine the checks it performs at inference time.

\subsection{On-policy distillation with a larger teacher or a privileged view}
\label{sec:variants-distill}

When a teacher solves a problem from scratch, it may never face the
ambiguous choice that led its student astray. We therefore let the
student generate the full interaction, including its choice of tools, and
ask the teacher to score continuations at the prefixes the student actually
reached \citep{agarwal2024gkd}. Both distillation studies start from the
Qwen3.8-27B RL checkpoint at step 450. We evaluate them on ST-524 in
Chinese and the formula version of FN-500 in English, with both NMR tools
available and reasoning effort set to medium.

\paragraph{Same-family on-policy distillation (OPD).}
The student shares a tokenizer, dialogue template and tool protocol with
its frozen Qwen3.8-176B teacher. We draw prompts from 7090 training
examples balanced between Chinese and English, of which 60\% ask the
student to elucidate a structure and 40\% to verify a candidate. Matching
and mismatched candidates occur equally often in the verification set.

Let $h_t$ denote the question, previous actions and all tool observations
available before the student generates action token $y_t$. Given this
history, the reverse Kullback--Leibler divergence between the student
and teacher policies is
\begin{equation}
 D_{\mathrm{KL}}(\pi_\theta\Vert\pi_T\mid h_t)
 = \mathbb{E}_{y\sim\pi_\theta(\cdot\mid h_t)}
 \left[\log\frac{\pi_\theta(y\mid h_t)}{\pi_T(y\mid h_t)}\right].
 \label{eq:variants-opd}
\end{equation}
Because both policies can score the same sampled token directly, we can
choose where to apply the teacher's feedback. A causal gate admits only
positions at which the teacher is more confident than a frozen reference
policy, and a separate mask protects the syntax of tool calls when the
teacher and reference disagree sharply on protocol tokens. We retain the
task reward and a weak KL penalty to the reference. To keep the scale of
the update tied to task performance even in long interactions, we cap the
norm of the distillation gradient at a quarter of the norm of the task
policy gradient.

\begin{table}[htbp]
\begin{reportpanel}
\caption{Same-family OPD from a 176B teacher to a 27B student. We report
accuracy in percent, with changes from the 27B RL checkpoint in parentheses.
These changes are in percentage points and use the displayed scores.
ST-524 includes 410 elucidation and 114 verification questions.}
\label{tab:variants-opd}
\small
\setlength{\tabcolsep}{4pt}
\begin{tabular*}{\linewidth}{@{\extracolsep{\fill}}lrrrr@{}}
\toprule
\multicolumn{5}{@{}l}{\textit{A. ST-524}}\\
& \multicolumn{3}{c}{Top@1} & Top@3\\
\cmidrule(lr){2-4}
Model & Overall & Elucidation & Verification & Overall\\
\midrule
27B RL, step 450 & 77.29 & 79.02 & 71.05 & 83.21\\
27B OPD & 81.68 ($+4.39$) & 82.20 ($+3.18$) & 79.82 ($+8.77$) & 85.31 ($+2.10$)\\
176B teacher & 85.50 & 85.85 & 84.21 & 87.60\\
\midrule
\multicolumn{5}{@{}l}{\textit{B. FN-500}}\\
Model & \multicolumn{3}{r}{Top@1} & Top@3\\
\midrule
27B RL, step 450 & \multicolumn{3}{r}{83.20} & 88.80\\
27B OPD & \multicolumn{3}{r}{84.00 ($+0.80$)} & 89.40 ($+0.60$)\\
176B teacher & \multicolumn{3}{r}{84.80} & 89.20\\
\bottomrule
\end{tabular*}
\end{reportpanel}
\end{table}

Of the 23 additional first-place hits on ST-524, 13 come from elucidation
and 10 from verification (Table~\ref{tab:variants-opd}). Verification thus
accounts for 43\% of the net increase despite making up only 22\% of the
questions. Top@3 gains 11 hits as the number of answers
with the reference in second or third place falls from 31 to 19. On FN-500 the student gains four first-place
hits and three top-three hits, putting it one question ahead of the
teacher at Top@3 and four behind at rank one.

\paragraph{On-policy self-distillation (OPSD).}
A single 27B model can play both roles if the teacher and student see
different versions of each training example \citep{zhao2026opsd}. The
student receives the ordinary question, which is also the input at test
time. During training only the teacher has access to properties computed
from the reference with RDKit, including the formula, degree of unsaturation,
ring systems and functional groups. For verification questions we also
give the teacher the match label and the structural differences between
the proposed and reference molecules.

Let $z$ denote the extra information and $M$ the set of reasoning
positions eligible for supervision after excluding tool observations,
template boundaries and the final JSON fields containing structures or
verdicts. For each trajectory with $|M|>0$, we ask the teacher to score
the student's token at every position $t\in M$ and center the resulting
log-probability differences within that trajectory,
\begin{equation}
 \delta_t=\log \pi_T(y_t\mid h_t,z)-\log \pi_{\mathrm{old}}(y_t\mid h_t),
 \qquad
 \widetilde{\delta}_t=\delta_t-\frac{1}{|M|}\sum_{s\in M}\delta_s .
 \label{eq:variants-opsd}
\end{equation}
If the extra information raised or lowered the log probability of every reasoning
token by the same amount, centering would remove the entire shift.
The remaining signal captures which steps the teacher favors relative
to others in the same answer.

We use the centered signal both to rescale the task advantage without
changing its sign and to supply a separate additive term. The latter
can distinguish steps even when all four attempts in a group fail and
receive identical outcome rewards. We set its target root mean square
to 8--12\% of the base RL advantage scale and limit the overall update
with symmetric policy clipping, a reference KL penalty and upper and
lower entropy thresholds.

\begin{table}[htbp]
\begin{reportpanel}
\caption{OPSD after five and ten updates under the evaluation protocol
of Table~\ref{tab:variants-opd}. Parentheses give changes from the 27B RL
checkpoint in percentage points, and the final row of each panel shows
the 27B student trained with the 176B teacher for comparison.}
\label{tab:variants-opsd}
\small
\setlength{\tabcolsep}{4pt}
\begin{tabular*}{\linewidth}{@{\extracolsep{\fill}}lrrrr@{}}
\toprule
\multicolumn{5}{@{}l}{\textit{A. ST-524}}\\
& \multicolumn{3}{c}{Top@1} & Top@3\\
\cmidrule(lr){2-4}
Model & Overall & Elucidation & Verification & Overall\\
\midrule
27B RL, step 450 & 77.29 & 79.02 & 71.05 & 83.21\\
OPSD, step 5 & 79.96 ($+2.67$) & 80.98 ($+1.96$) & 76.32 ($+5.27$) & 84.92 ($+1.71$)\\
OPSD, step 10 & 80.73 ($+3.44$) & 82.68 ($+3.66$) & 73.68 ($+2.63$) & 85.31 ($+2.10$)\\
27B OPD & 81.68 & 82.20 & 79.82 & 85.31\\
\midrule
\multicolumn{5}{@{}l}{\textit{B. FN-500}}\\
Model & \multicolumn{3}{r}{Top@1} & Top@3\\
\midrule
27B RL, step 450 & \multicolumn{3}{r}{83.20} & 88.80\\
OPSD, step 5 & \multicolumn{3}{r}{83.60 ($+0.40$)} & 88.80\\
OPSD, step 10 & \multicolumn{3}{r}{81.20 ($-2.00$)} & 88.60 ($-0.20$)\\
27B OPD & \multicolumn{3}{r}{84.00} & 89.40\\
\bottomrule
\end{tabular*}
\end{reportpanel}
\end{table}

In our setting, OPSD yields only modest gains that vary across benchmarks.
The student improves on both benchmarks after five updates
(Table~\ref{tab:variants-opsd}), but the next five updates have different
effects across tasks. On ST-524 the student gains seven first-place hits
on elucidation questions and loses three on verification. On FN-500 the
number of first-place hits falls by twelve even though the top three lose
only one hit. The difference shows up in the number of answers that place
the reference second or third, which rises from 26 at step 5 to 37 at
step 10. A stopping rule based on ST-524 alone would miss this decline
in first-choice accuracy on FN-500. Evaluating the student without
privileged information is particularly important in multi-turn tasks,
where the teacher may reach a conclusion before the student has gathered
the evidence to support it \citep{su2026selfpractice}.

\subsection{Looped Transformers in post-training}
\label{sec:variants-loop}

Iterative refinement is a familiar strategy in molecular modeling. AlphaFold2 recycles geometric features of its predicted protein structure along with intermediate representations for another pass through the network~\citep{jumper2021alphafold}. Uni-Mol+ reuses the same Transformer to refine atomic coordinates before predicting quantum chemical properties~\citep{lu2024unimolplus}, while VD-Gen and O$^{2}$-GEN iteratively reposition virtual particles to generate 3D molecules~\citep{lu20233d,zhao2026fast}. We ask whether a second pass to refine the hidden states before each token prediction can help System~2 weigh the spectral evidence for competing structures.

\begin{figure}[H]
\begin{reportpanel}
\pic{.90}{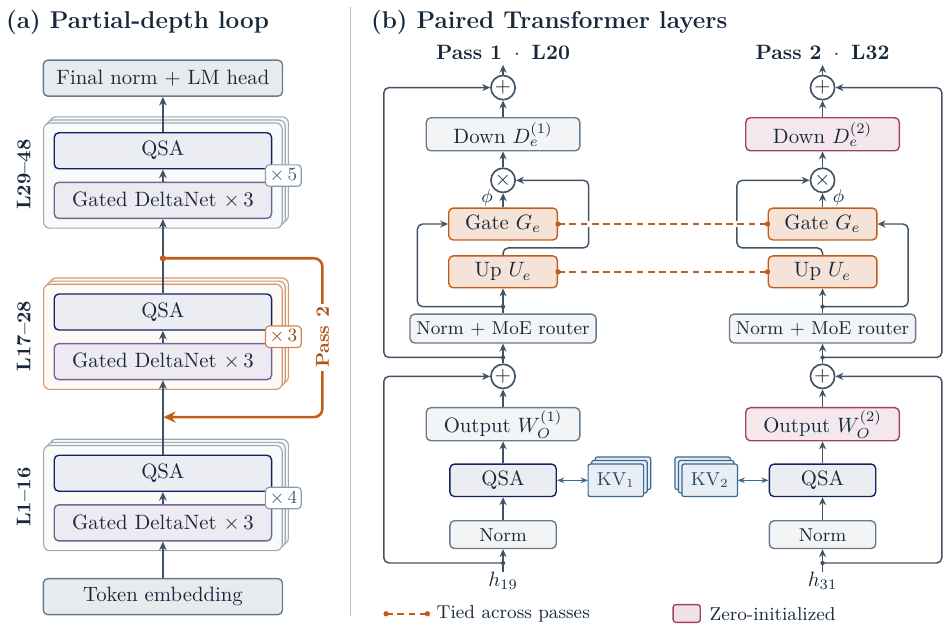}
\caption[Schematic of the looped Transformer.]{\textbf{Schematic of the looped Transformer.} (a) The output of layers 17--28 feeds back into the same block for a second pass. Qwen Sparse Attention (QSA) uses a lightweight indexer to select small blocks of context for attention~\citep{qflash}. (b) The paired QSA layers at positions 20 and 32 maintain separate key--value caches. The dashed lines show that each expert shares its gate ($G_e$) and up ($U_e$) weights across passes. Pink marks the attention output and expert down projections initialized to zero on the second pass. We show one routed expert and simplify the residual paths.}
\label{fig:loop}
\end{reportpanel}
\end{figure}

GLM-5.4 increases the computation per token by running a block of 28 pretrained layers twice~\citep{glm}. We introduce a 12-layer loop during post-training of our 176B mixture-of-experts (MoE) model (Figure~\ref{fig:loop}). Each token traverses the first 16 layers, makes two passes through layers 17--28 and continues through the final 20 layers. A second pass through nine Gated DeltaNet layers and three Qwen Sparse Attention (QSA) layers increases the effective depth from 48 to 60 layers and the number of main key--value caches from 12 to 15.

\FloatBarrier

\paragraph{Partial sharing.}
In MiMiMo, the two passes share all the weights of each expert~\citep{zeng2026loop}.
We adapt this design by tying only the gate and up projections, giving
each pass its own down projection. On pass $p$, expert
$e$ maps an incoming hidden state $h$ to
\begin{equation}
 E_e^{(p)}(h)=D_e^{(p)}\big[\phi(G_e h)\odot(U_e h)\big],
 \qquad p\in\{1,2\}.
 \label{eq:variants-expert}
\end{equation}
Here $\phi$ is the gating nonlinearity and $\odot$ denotes elementwise
multiplication. Both passes use $G_e,U_e$ to extract features, while the
independent matrices $D_e^{(p)}$ determine how those features enter the
residual stream on each pass. Each token activates one shared expert and
10 of the 512 routed experts. Since the two passes have separate routers,
a token can visit different experts on its return through the block.
Attention, normalization and residual connection parameters are also
independent across passes.

Independent down projections allow us to initialize the new pass so that
it preserves the incoming hidden state. Following the block expansion
method of \citet{wu2024llamapro}, we zero the attention output projection
and the down projections of both routed and always-active experts on the
second pass alone. In a residual update $h'=h+W_{\mathrm{out}}F(h)$,
setting $W_{\mathrm{out}}=0$ preserves $h$ while allowing the projection
itself to receive a gradient. We checked this initialization on two test
inputs, for which the expanded model reproduced all 124 tokens decoded
greedily by the original checkpoint with zero measured difference in the
log probabilities of the selected tokens.

\paragraph{Training the expanded model.}
Starting from the 176B checkpoint obtained after 700 steps of mixed RL, we introduced the loop structure and continued reinforcement learning on the same data shards with both NMR tools. Each RLOO update used 32 questions with eight rollouts per question, sampled on 32 A100 GPUs. We allowed up to 20 assistant turns and 49152 tokens per interaction, including at most 4096 prompt tokens.

For each of the 36 tied tensor pairs we summed the two gradients before
clipping, then synchronized the weights by averaging them after the update.
We used peak learning rates of $1.1\times10^{-7}$ for existing and tied
parameters, $2.2\times10^{-7}$ for copied independent parameters and
$6.6\times10^{-7}$ for the new zero-initialized projections, with linear
warmup over the first 1.5\% of scheduled steps followed by cosine decay.
To select a checkpoint, we evaluated the model on 256 validation questions
every 48 steps and ranked checkpoints by Top@1.

\begin{table}[htbp]
\begin{reportpanel}
\caption{Block repetition with 48 additional RL updates. The last column weights the
two benchmarks equally. Subtracting the rounded accuracies can give a
change that differs from the reported gain by 0.01 percentage points.}
\label{tab:variants-loop}
\small
\begin{tabular*}{\linewidth}{@{\extracolsep{\fill}}lrrr@{}}
\toprule
Model & ST-524 & FN-500 & Mean Top@1\\
\midrule
Starting MoE & 84.41\% & 84.13\% & 84.27\%\\
Partially tied loop, step 48 & 85.50\% & 86.60\% & 86.05\%\\
Change (pp) & $+1.08$ & $+2.47$ & $+1.77$\\
\bottomrule
\end{tabular*}
\end{reportpanel}
\end{table}

After 48 updates, the looped model improves over the starting checkpoint on both benchmarks (Table~\ref{tab:variants-loop}). The larger gain comes on FN-500, where Top-1 accuracy rises from 84.13\% to 86.60\%. The comparison measures the combined effect of repeating the block and continuing RL with a rank-sensitive reward. For the RSI experiments in Section~\ref{sec:variants-rsi}, we use the later checkpoint at step~192 and hold its weights fixed across all eight inference variants.

\clearpage
\subsection{Recursive self-improvement through trajectory replay}
\label{sec:variants-rsi}

When the first answer is wrong, we trace where the reference structure
appeared in the interaction to decide what to revise. A reference ranked
second or third is already within reach of a better ordering rule.
Recovering one that appears only in a tool response requires the agent
to reconsider a discarded candidate. If the reference never entered the
visible pool, the agent needs to search beyond that pool.

\paragraph{Proposing and testing changes.}
We use failures on a separate validation set to refine the inference
procedure while keeping both NMR models fixed
\citep{shinn2023reflexion,zhang2026dgm}. In each round of
recursive self-improvement (RSI), a proposed change specifies when to
review a decision, what evidence to collect or how to interpret it.
Before comparing predicted shifts with measured peaks, for instance, a
rule can check that the prediction belongs to the exact candidate under
review. Another rule might preserve the original choice when the proton
and carbon spectra favor different alternatives.

\begin{figure}[htbp]
\begin{reportpanel}
\includegraphics[width=.85\linewidth]{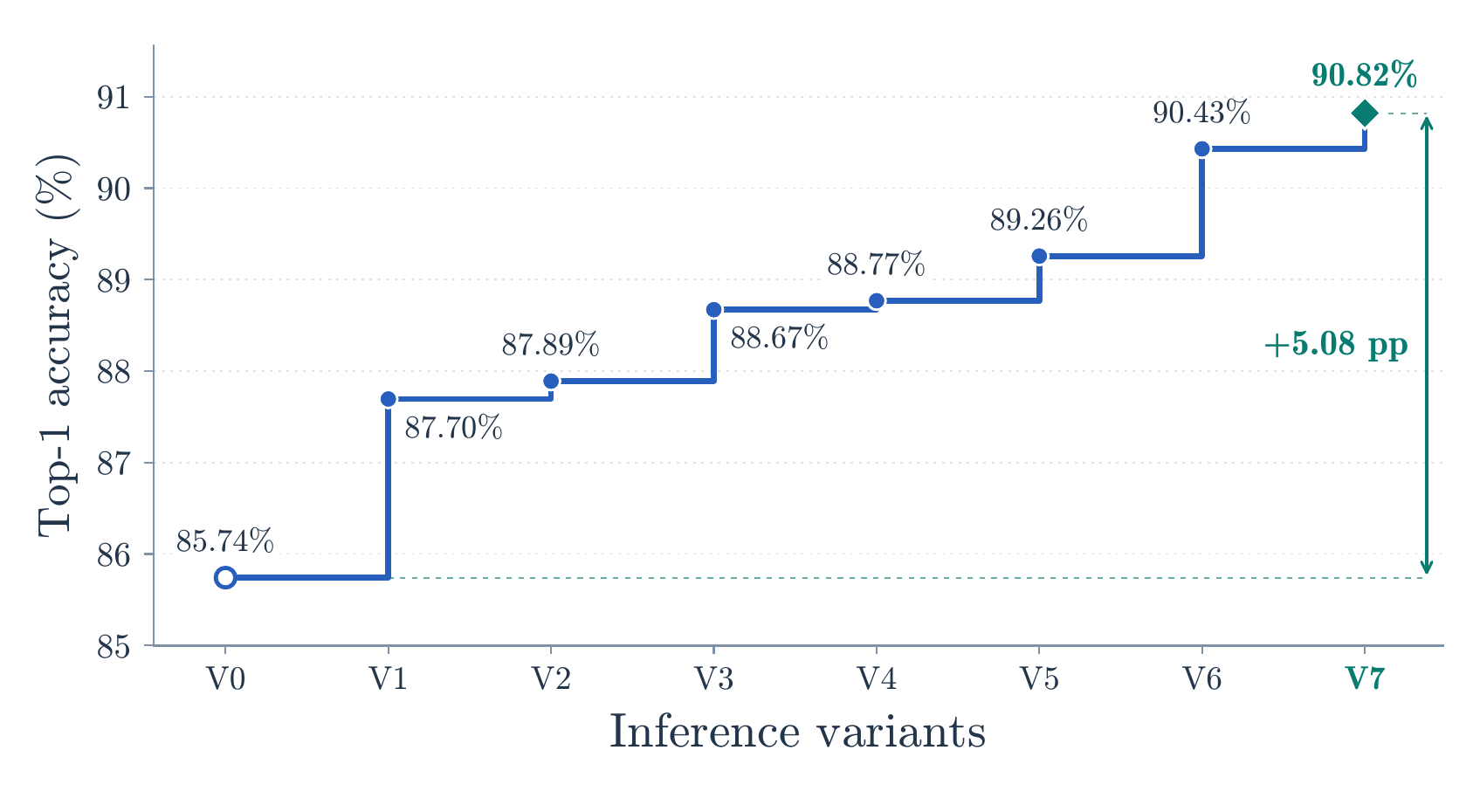}
\caption{\textbf{Recursive self-improvement on the looped 176B model.}
All eight versions use the same step-192 checkpoint. Reviewing the native
trajectory alone raises the number of correct first choices from 878
(V0) to 909 (V4). Selective review with DeepSeek Harness adds another
21 by V7, raising Top-1 accuracy from 85.74\% to 90.82\% overall.}
\label{fig:variants-rsi}
\end{reportpanel}
\end{figure}

We replay each proposed change on the same validation trajectories,
recording fixes, regressions and additional tool calls. Reference structures guide offline
diagnosis and scoring, while the decision rules use only the question,
candidate structures and tool evidence. We freeze the rules and the
review policy before evaluating them on ST-524 and FN-500. Let $c_i(v)$ indicate
whether version $v$ ranks the correct answer first on question $i$. The paired
gain from parent $p$ to child $q$ in percentage points is
\begin{equation}
 \Delta_{p\to q}=\frac{100}{N}\sum_{i=1}^{N}\big[c_i(q)-c_i(p)\big]
 =100\,\frac{n_{0\to1}-n_{1\to0}}{N}.
 \label{eq:variants-paired}
\end{equation}
Here $n_{0\to1}$ counts fixes and $n_{1\to0}$ counts regressions. For the
benchmark comparison in Figure~\ref{fig:variants-rsi}, each question
contributes once per version, so $N=1024$.

\paragraph{Reviewing a single trajectory.}
We collect candidate structures from the submitted answer, the generator's
lists and the requests for forward prediction. Matching predictions by
structure, solvent and predictor version lets us compare a candidate
discarded early in the trajectory with the original first choice under
the same conditions.

The first two revisions check structural validity and agreement with
the molecular formula, proton integrals, known fragments and stereochemical
constraints. V3 fills gaps in the predicted spectra of
ranked candidates, while V4 uses the observed number of distinct carbon
signals to compare ring isomers. Together, these last two changes correct
nine answers without introducing any new errors
(Table~\ref{tab:variants-rsi}).

\paragraph{When to request a second review.}
A high probability of recovering the correct structure can justify
requesting a second answer. Adopting that answer requires chemical
evidence. For selected questions, the same model runs under DSH with
an independent prompt and tools for chemical calculations. We estimate
the probability that this second route will recover the correct structure
using a logistic regression model fitted to trajectories from steps 48
and 144. Its inputs include candidate ranks, differences in spectral
fit, conflicts between proton and carbon spectra, integration errors
and the number of turns. V5 uses these estimates to select 64 questions
for review.

V6 extends review to failed executions, invalid answers and specific
chemical conflicts. For example, if carbon--fluorine splitting is
inconsistent with the proposed structure, the alternative must account
for the splitting and satisfy the other constraints in the question.
V7 also revisits cases in which the first review changed the answer
but the new choice still differs from the generator's leading candidate.

\begin{table}[htbp]
\begin{reportpanel}
\caption{\textbf{Cumulative gains from inference changes on the looped model.}
H denotes a change to the harness, T to tool use and HT to both.
ST/FN gives the net gain in correct answers by benchmark, $F/R$ the
numbers of fixes and regressions, and DSH the total number of questions
sent for a second review. We compute $\Delta$ from unrounded scores.
Each change is relative to the preceding version, except in the last
row, which compares V7 directly with V0.}
\label{tab:variants-rsi}
\footnotesize
\setlength{\tabcolsep}{3.2pt}
\renewcommand{\arraystretch}{1.32}
\begin{tabularx}{\linewidth}{@{}lc>{\raggedright\arraybackslash}Xrrrrr@{}}
\toprule
Ver. & Axis & Change & ST/FN & $F/R$ & DSH & $\Delta$ (pp) & Top-1 (\%)\\
\midrule
V0 & -- & Native Loop Transformer & -- & -- & 0 & -- & 85.74\\
\midrule
V1 & HT & Check structures, formulas and spectral support & 5/15 & 22/2 & 0 & $+1.95$ & 87.70\\
V2 & HT & Check integrals, fragments and stereochemistry & 2/0 & 3/1 & 0 & $+0.20$ & 87.89\\
V3 & T & Fill in missing spectra for ranked candidates & 8/0 & 8/0 & 0 & $+0.78$ & 88.67\\
V4 & T & Test ring isomers against carbon signal counts & 0/1 & 1/0 & 0 & $+0.10$ & 88.77\\
\addlinespace[.3em]
V5 & H & Prioritize DSH review by recovery probability & 3/2 & 6/1 & 64 & $+0.49$ & 89.26\\
V6 & HT & Resolve invalid answers and chemical conflicts & 11/1 & 12/0 & 96 & $+1.17$ & 90.43\\
V7 & H & Recheck revisions that disagree with System~1 & 0/4 & 4/0 & 122 & $+0.39$ & 90.82\\
\midrule
& \textbf{HT} & \textbf{Full RSI vs.\ native inference} & \textbf{29/23} & \textbf{56/4} & \textbf{122} & $\mathbf{+5.08}$ & \textbf{90.82}\\
\bottomrule
\end{tabularx}
\end{reportpanel}
\end{table}

The final procedure routes 122 of 1024 questions (11.91\%) to DSH.
Relative to native inference, it fixes 56 errors and overturns four
correct answers. First-choice hits rise from
450 to 479 on ST-524 and from 428 to 451 on FN-500. Together these
gains bring the total to 930, or 90.82\% (Table~\ref{tab:main}). Candidate review and
local search recover 11 of the 95 questions that both routes initially
answered incorrectly.

\FloatBarrier
\clearpage
\section{Related work and implications}\label{sec:discussion}
\subsection{Fast and slow reasoning in computational systems}
In \emph{Thinking, Fast and Slow}, \citet{kahneman2011} popularized the distinction between an intuitive judgment and the deliberate reasoning that may endorse or revise it. An earlier computational account of when to deliberate appears in Soar \citep{laird1987soar}, where an impasse in selecting an action creates a subgoal whose resolution allows the original task to resume. Language agents make this choice at different levels. DynaThink \citep{pan2024dynathink} uses confidence in an initial solution to decide whether to explore more reasoning paths, while SwiftSage \citep{lin2023swiftsage} pairs a policy trained on action sequences with a language model that plans and grounds subgoals. CoALA \citep{sumers2024coala} offers a broader account of how an agent selects among reasoning, memory operations and actions in the environment.

In ShiftMind, the two systems can return to the same hypothesis several times. A chemist's description of a reaction may change how System~2 interprets a signal, which in turn changes what it asks System~1 to propose. The training problem is to learn when such a revision improves the final structure assignment.

\subsection{From spectral matching to a sequence of tests}
A long-standing aim of automated structure elucidation is to use what a spectrum reveals about individual substructures to narrow the search for the molecule as a whole. Multitask models learn to recognize substructures as they predict the full molecule \citep{hu2024}, while NMR-Solver uses physics-guided fragment optimization to refine candidates retrieved by large-scale spectral matching \citep{nmrsolver}. NMRPeak brings generation, retrieval and prediction into a common experimental setting \citep{nmrpeak}. SpecXMaster \citep{specxmaster} integrates signal processing and peak extraction with multi-turn structure elucidation. Progress on the forward problem has also benefited from the growing availability of experimental records \citep{nmrexp}, since models can learn solvent-dependent patterns in chemical shifts even when the literature gives no atom-by-atom assignments \citep{jin2026shifts}.

When generating molecules from text, MolReasoner \citep{zhao2025molreasoner} rewards agreement with the reference molecule at several levels, including fragments and functional groups. In NMR, even the correct set of functional groups can leave their positions uncertain. For the three fluorinated naphthols in Appendix~\ref{app:cases}, System~2 resolves that ambiguity by comparing the carbon shifts predicted for each isomer with the measured spectrum. In Appendix~\ref{app:reaction-case}, a starting material instead supplies the clue that changes the assignment of a methyl signal.

\subsection{Learning from actions and their consequences}
ReAct \citep{react} interleaves reasoning with actions and observations, an approach that ChemCrow \citep{chemcrow} extended to chemistry tools. In text-guided protein design, the planner in ProtoCycle \citep{ge2026protocycle} reviews feedback from its tools before revising its plan. In ShiftMind, a mismatch between predicted and measured shifts can prompt System~2 to reconsider a peak assignment or revise a candidate structure. The same interaction also provides a training signal for predicting the outcome of a tool call \citep{echorl,pawrl,tapo}.

In Appendix~\ref{app:reaction-case}, the agent chooses the correct molecule but links its $N$-methyl protons to the carbon signal at 52.0~ppm. Its own calculation predicts 29.08~ppm for the $N$-methyl carbon and 52.02~ppm for the side-chain methine. A chemist inspecting the calculation can spot a discrepancy that a score for the final structure would miss.

The dual reward gives System~2 credit for correcting the specialist's ranking, while world modeling teaches it to anticipate the tool's response. A tool can be predictable even when it is wrong. Cases where its predictions conflict with independent measurements offer a way to test whether the agent has also learned when to question it.

\clearpage
\section{Conclusion}
\enlargethispage{.5\baselineskip}
In science, a flash of intuition can give us several hypotheses to test. Sometimes none survives scrutiny, and sometimes the answer was there all along. We modeled ShiftMind on this interplay between intuition and deliberation.

On FN-500, System~1 includes the correct structure among its first twenty candidates for 457 of 500 questions, and ShiftMind-176B ranks it first for 451. On ST-524, even a perfect reranker of the specialist's fixed lists could solve at most 458 questions, while ShiftMind-176B solves 479. System~2 can draw on its pretrained knowledge of chemistry to check the specialist's proposals and, when the evidence warrants it, reopen the search by revising the inputs or proposing a structure of its own.

A specialist can be trained quickly on paired spectra and structures, giving researchers a working system while they refine the reasoning policy. Because System~2 can always retain the first proposal, System~1's accuracy provides a performance floor if training converges to a policy that maximizes Top-1 accuracy on the same task distribution. Equation~\eqref{eq:correction} gives a practical way to track progress against this baseline by counting both the errors that System~2 corrects and the correct answers it overturns.

In practice, ShiftMind-27B exceeds this baseline on both benchmarks at the lowest estimated cost per evaluation. ShiftMind-176B ranks first on both (90.82\% overall), ahead of GPT-6.3-Astra by 2.10 percentage points on ST-524 and one point on FN-500.

For a chemist reviewing a newly isolated compound, the practical opportunity is to shorten the path from a peak list to a defensible structure. The agent can enumerate plausible isomers, calculate the signals that distinguish them and point to the measurement most likely to resolve a remaining ambiguity. The chemist can then concentrate on the few assignments on which the conclusion depends.

Beyond NMR, the most useful training records may be those in which a later experiment resolved an earlier ambiguity. Two proposed crystal structures, for instance, might fit the same powder diffraction pattern yet predict different outcomes for a subsequent measurement. With that measurement held in reserve, a laboratory could use its existing models and simulators to train an agent to decide what to measure next. Could an agent learn from such cases to design a decisive test even when all the experts it consults agree on the wrong hypothesis?

\section{Future work}\label{sec:future}
\paragraph{Scaling scientific data.}
We plan to measure how accuracy scales as we increase the number of distinct molecules and the variety of measurements per molecule. Extending the same experiments to materials, starting with structure determination from powder diffraction, will help us identify when a new measurement is more informative than another training example.

\paragraph{Learning from several teachers.}
We will explore multi-teacher on-policy distillation \citep{ma2026mopd} with specialists in the four activities in Figure~\ref{fig:dual}. A single student would propose, verify, revise and summarize on its own trajectories, consulting a different teacher for feedback at each step. We will test whether assigning teachers by the scientific decision at hand transfers better across tasks than assigning one teacher to each domain.

\paragraph{Continual learning from practice.}
We aim to build a continual learning system around difficult cases that researchers encounter in SpecXMaster. With users' permission, we will collect cases where the model missed a structure or gave an incomplete explanation, review the corrections with domain experts and feed them back into training. By mixing new cases with earlier examples and evaluating each release on held-out problems from both periods, we can track which capabilities improve and detect when an update erodes a skill the model had already mastered.

\label{endmain}
\clearpage
\phantomsection
\markboth{Authors and contributions}{Authors and contributions}
\addcontentsline{toc}{section}{Authors and contributions}
\label{sec:authors}
\begingroup
\setlength{\parindent}{0pt}
\setlength{\parskip}{0pt}
\setlength{\tabcolsep}{0pt}
\renewcommand{\arraystretch}{1.18}
\newcommand{\authorcontact}[3][dp.tech]{%
  #2\par
  {\fontsize{8.5}{10.4}\selectfont\ttfamily
   \href{mailto:#3@#1}{#3\textcolor{muted!85}{@#1}}\par}}
\newcommand{\authorrole}[2]{%
  \par\addvspace{.92em}%
  {\large\bfseries\color{ink}#1\par}%
  \vspace{.16em}{\color{muted!55}\hrule height .42pt}\vspace{.35em}%
  \begin{tabular}{@{}p{.35\linewidth}p{.35\linewidth}p{.30\linewidth}@{}}
    #2
  \end{tabular}\par}

{\large\bfseries DP Technology\par}
\authorrole{Algorithms \& Post-Training}{%
  Jiarun Liu & Yutang Ge & Xueqing Chen\\[.34em]
  Changhao Nai & Boxiao Wang & Zhaoran Feng}
\authorrole{Data, Models \& Platform}{%
  Yaning Cui & Hanzheng Li & Peng Jin\\[.34em]
  Fanjie Xu & Xiaohong Ji & Tianci Yangfeng\\[.34em]
  Junjie Wang & Yongqi Jin & Zheng Zhang\\[.34em]
  Hongshuai Wang & Muhao Ge & Dongxu Cui\\[.34em]
  Qi Wen & Zexu Xiao & Kun Liu\\[.34em]
  Jiankun Wang & &}
\authorrole{Infrastructure Support}{%
  Jinbo Hu & Wenbo Shen & Baoshuo Jia\\[.34em]
  Ye Li & Ruoxue Liao &}
\authorrole{Project Leads}{%
  Zhifeng Gao & Guojiang Zhao &
}
\authorrole{Team Management}{%
  Weinan E & Linfeng Zhang &}
\endgroup

\clearpage
\markboth{References}{References}
\phantomsection\addcontentsline{toc}{section}{References}
\bibliographystyle{unsrtnat}
\bibliography{references}
\clearpage
\appendix
\clearpage
\section{Case studies in structure elucidation}
\label{app:cases}
\subsection{How a third-ranked structure became the first choice}
In two episodes from steps 8 and 21 of the same training run, the agent selected the third proposal after revisiting an earlier judgment. Reading down each column traces one decision, while reading across a row compares the tests the two cases required.

\medskip
\begin{reportpanel}
\casecard{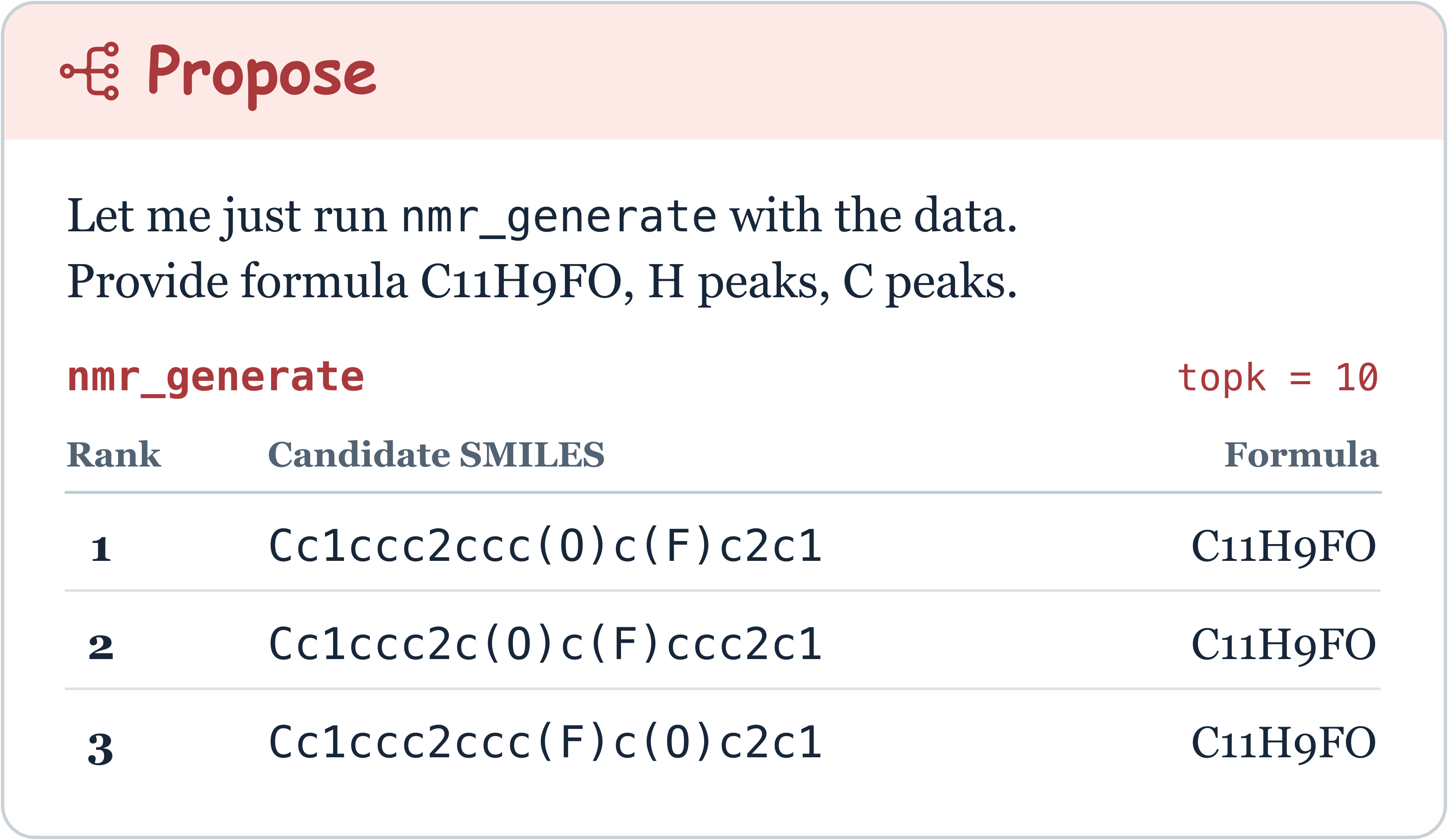}{\textbf{A. Substitution on a naphthalene ring.}
The agent requests ten proposals using both spectra and the formula obtained in Figure~\ref{fig:case-formula}. Since the first three all fit $\mathrm{C}_{11}\mathrm{H}_{9}\mathrm{FO}$, the agent must use the spectra to locate the substituents.}{fig:case-a-proposals}\hfill
\casecard{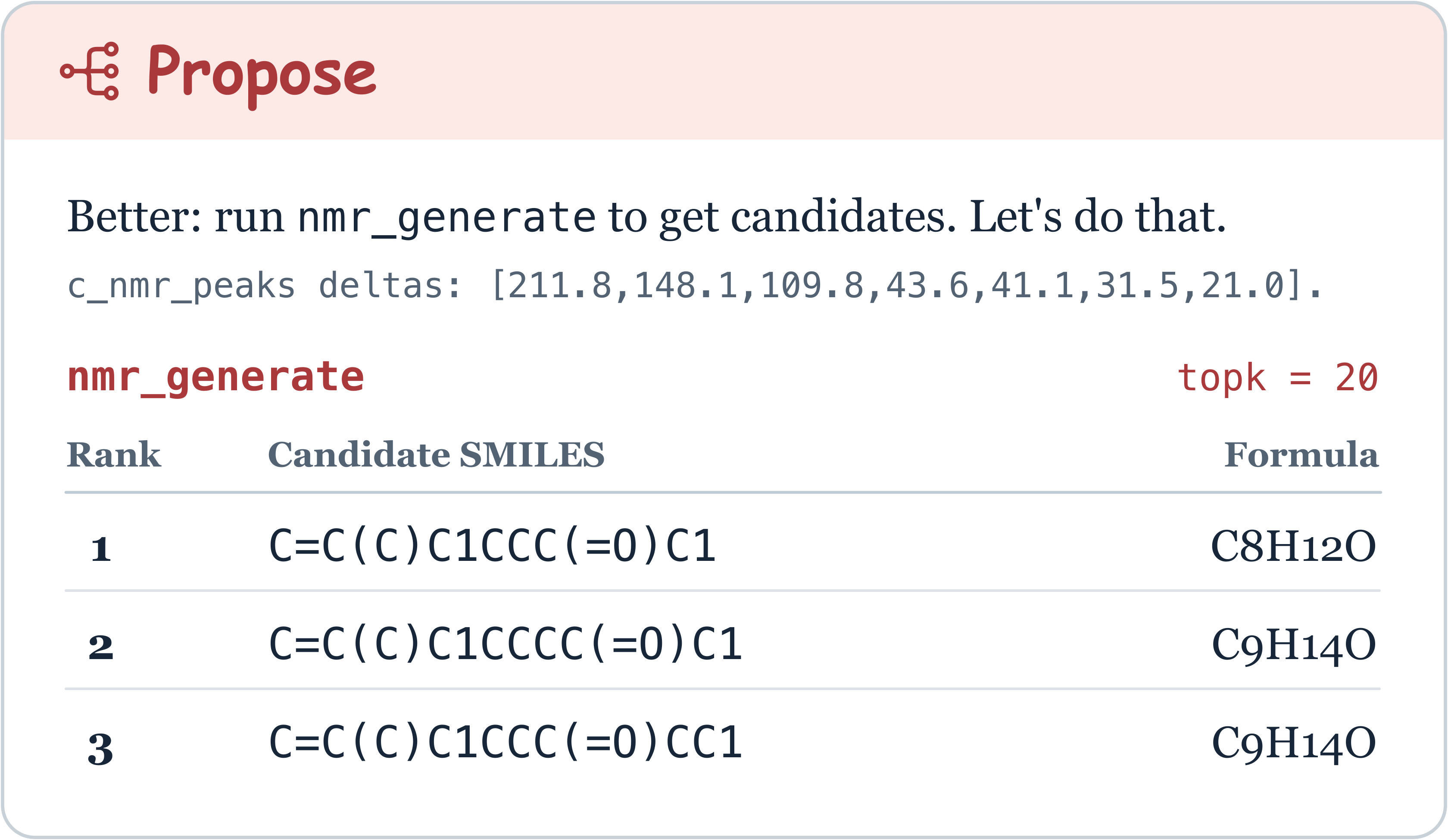}{\textbf{B. Seven carbon signals.}
Of twenty proposals, the first is a five-membered cyclic ketone, while the next two are nine-carbon structures that differ in where the isopropenyl group attaches to a six-membered ring.}{fig:case-b-proposals}
\end{reportpanel}
\vfill
\begin{reportpanel}
\casecard{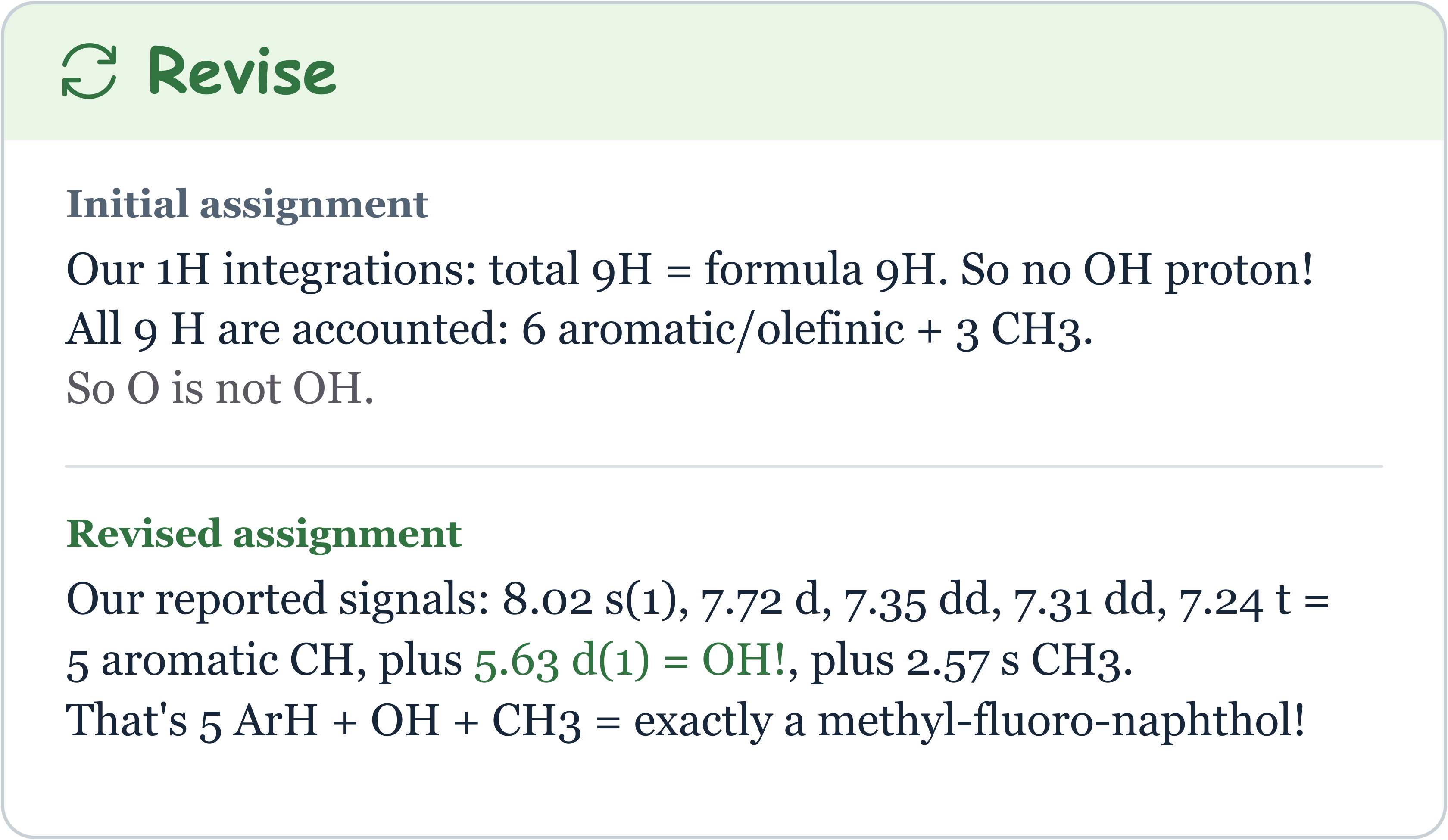}{\textbf{A. Reassigning one proton.}
Of six protons initially assigned to aromatic or olefinic sites, only five lie at 7.24--8.02~ppm. Assigning the 5.63~ppm doublet to OH accounts for the ninth hydrogen, making the naphthols plausible again.}{fig:case-a-revision}\hfill
\casecard{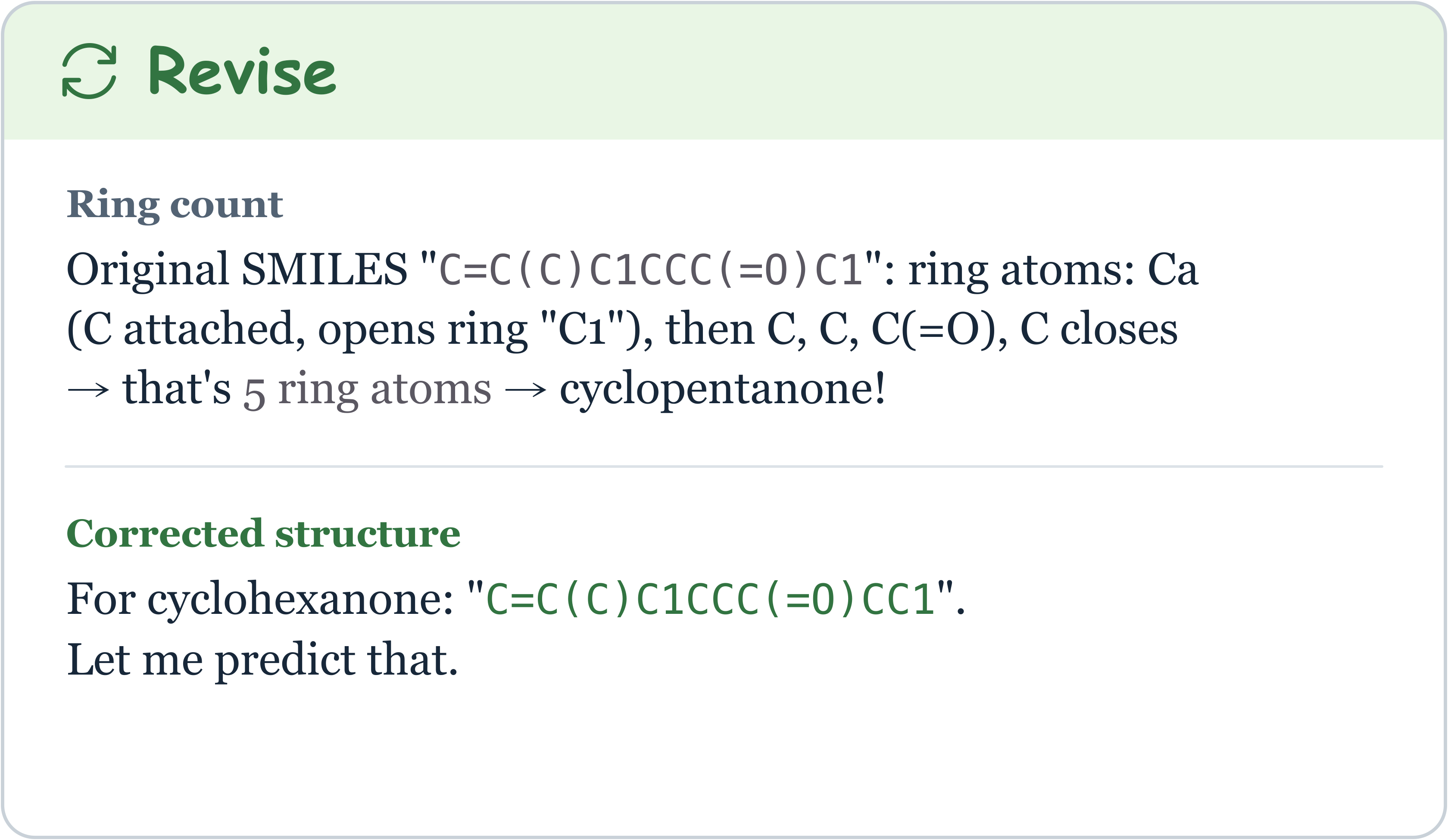}{\textbf{B. Reading a ring closure.}
Tracing the path between the atoms marked by the two occurrences of 1 in the SMILES reveals a five-membered ring. The six-membered alternative the agent meant to test had already appeared at rank three.}{fig:case-b-revision}
\end{reportpanel}
\vfill
\begin{reportpanel}
\casecard{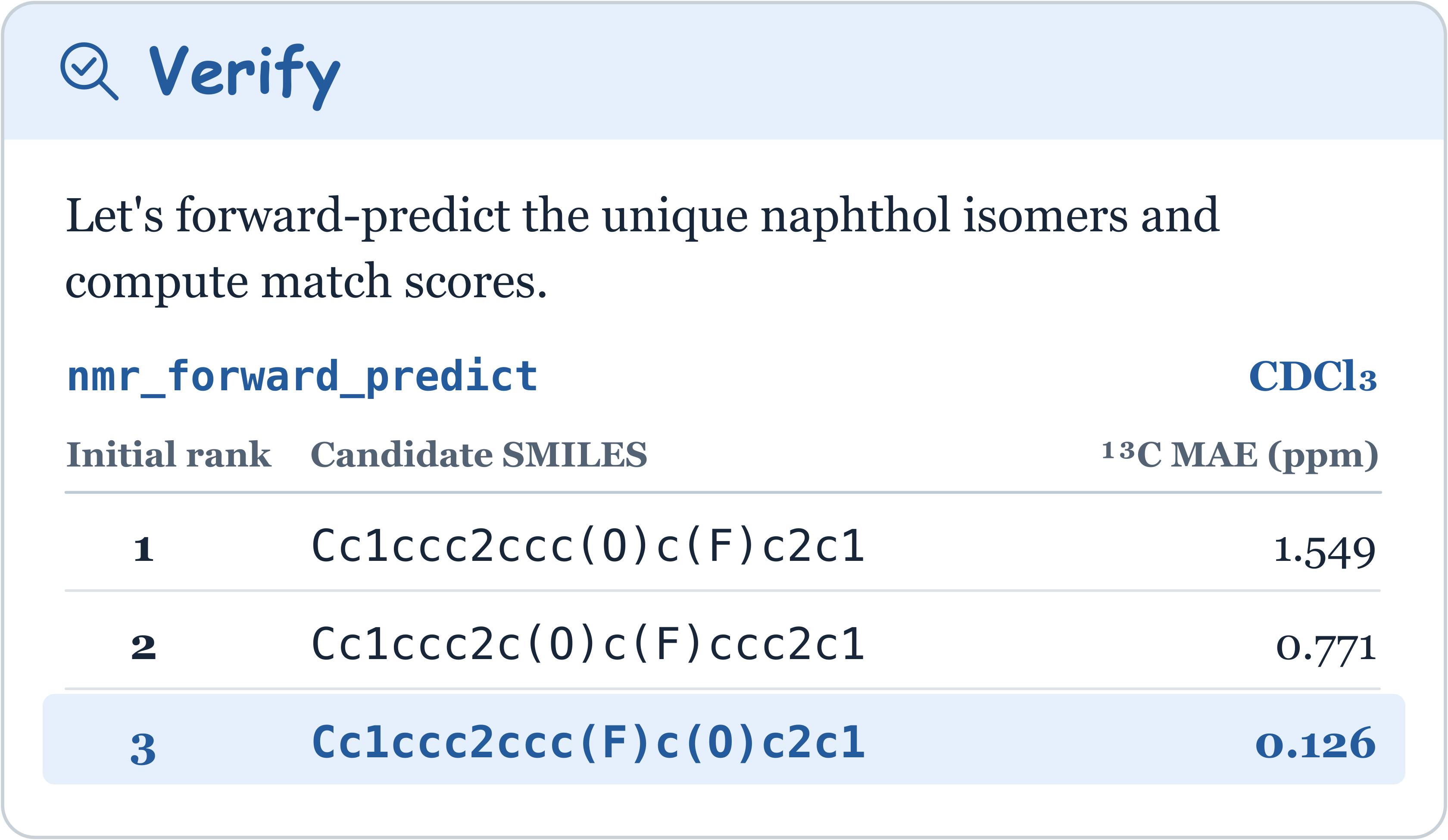}{\textbf{A. Comparing three isomers.}
When the eleven carbon shifts predicted in $\mathrm{CDCl}_3$ are paired with the observations in sorted order, the third isomer gives the smallest mean absolute error (0.126~ppm, compared with 1.549 and 0.771~ppm for the first two).}{fig:case-a-verify}\hfill
\casecard{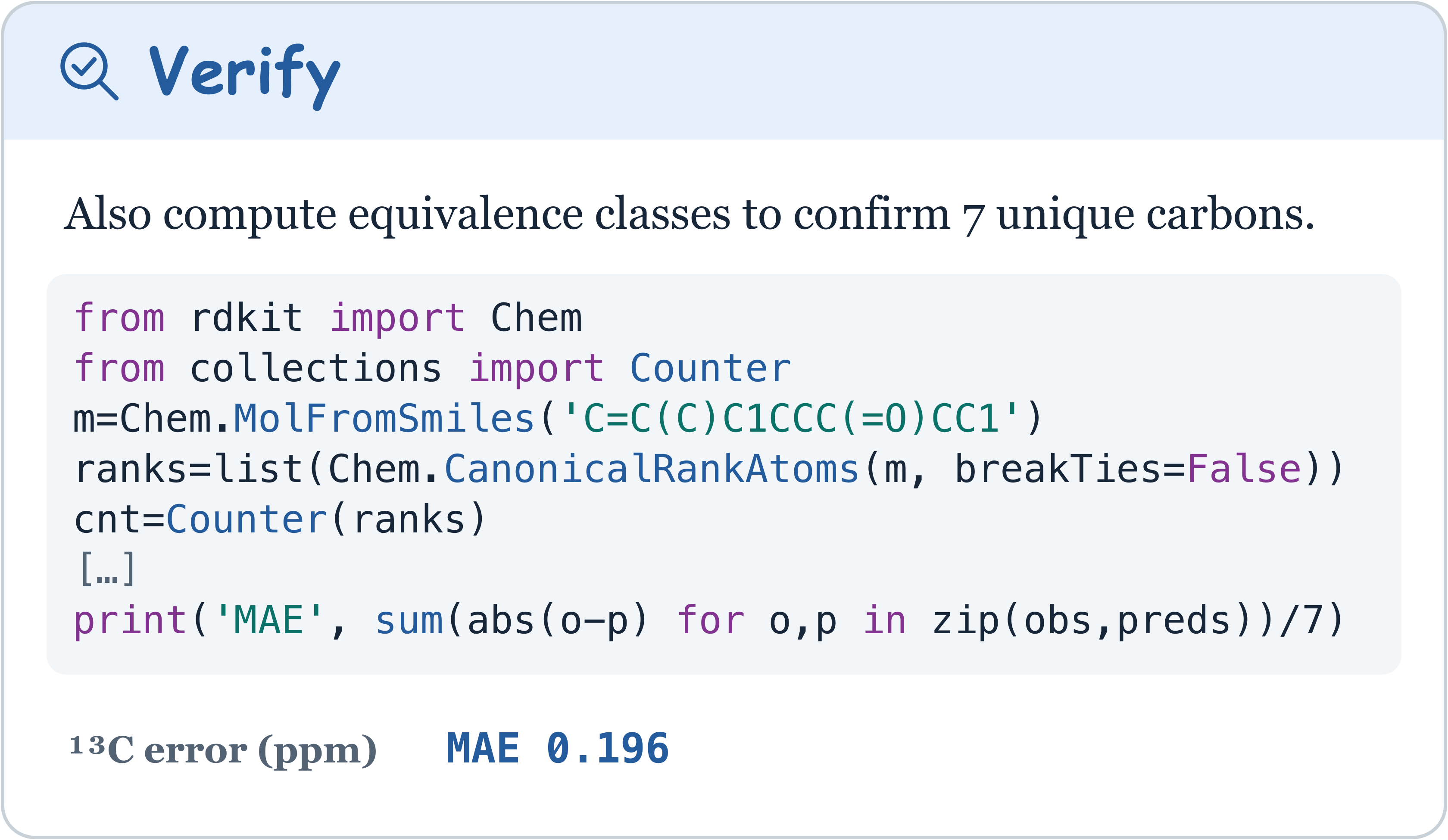}{\textbf{B. Accounting for symmetry.}
By preserving ties in RDKit's canonical ranks, the agent groups nine carbons into seven classes. A filtering loop omitted here retains one prediction per class, giving a mean absolute error of 0.196~ppm against the sorted observations.}{fig:case-b-verify}
\end{reportpanel}

\clearpage
\noindent\textbf{\color{ink}What the agent could conclude.}
Although the two agents arrived at the same change in rank, they had different grounds for preferring the third structure. In A, the carbon shifts distinguished isomers once the proton count had been reconciled with the formula. In B, symmetry explained why the observed peak count was compatible with a larger ring.

\medskip
\begin{reportpanel}
\casecard{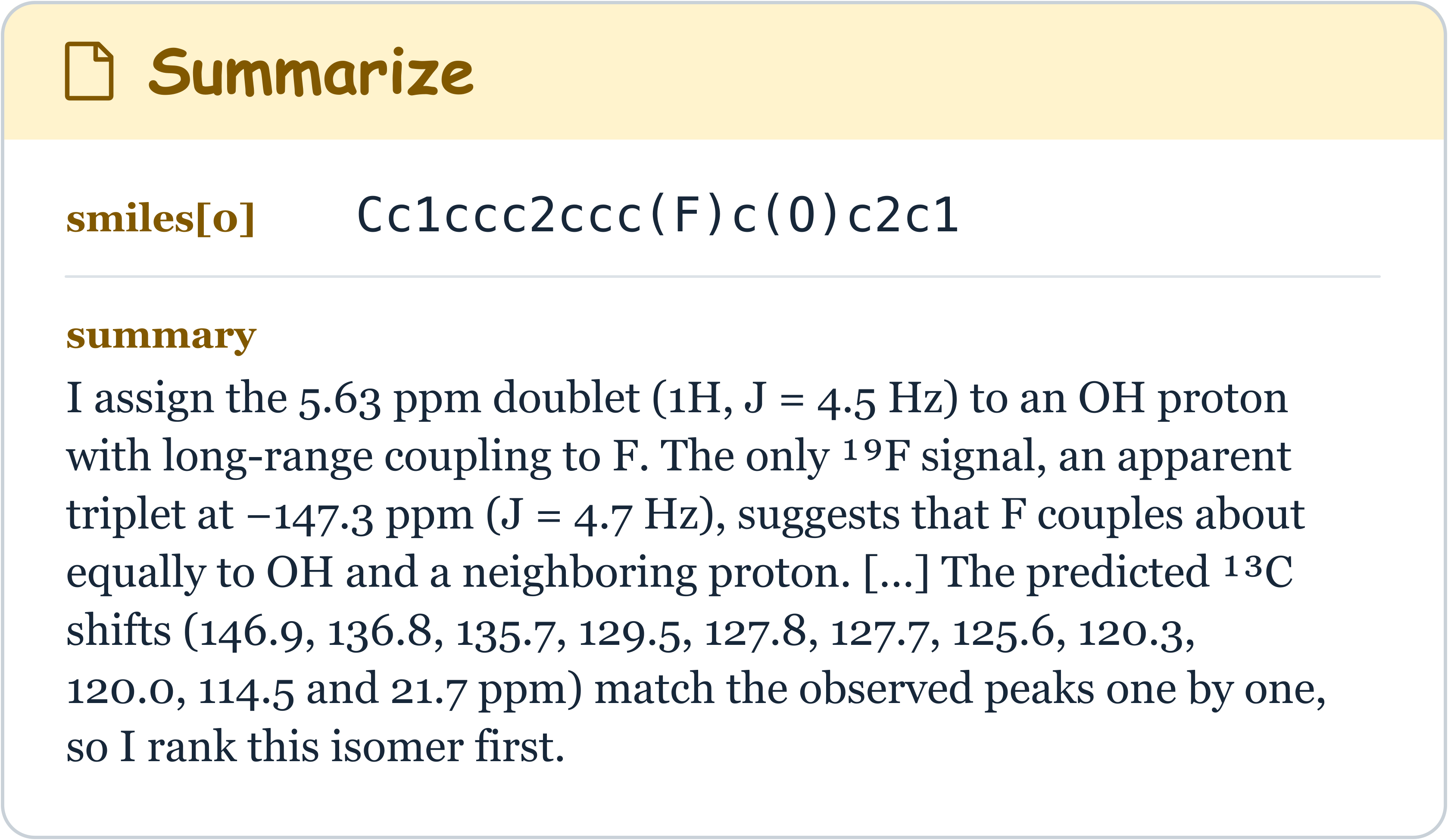}{\textbf{A. The submitted interpretation.}
The agent places fluorine next to OH and attributes the 5.63~ppm doublet ($J=4.5$~Hz) to OH--F coupling. It interprets the apparent $^{19}$F triplet at $-147.3$~ppm ($J=4.7$~Hz) as similar couplings to OH and a neighboring proton. The structure matches the reference, although the coupling assignment remains tentative.}{fig:case-a-summary}\hfill
\casecard{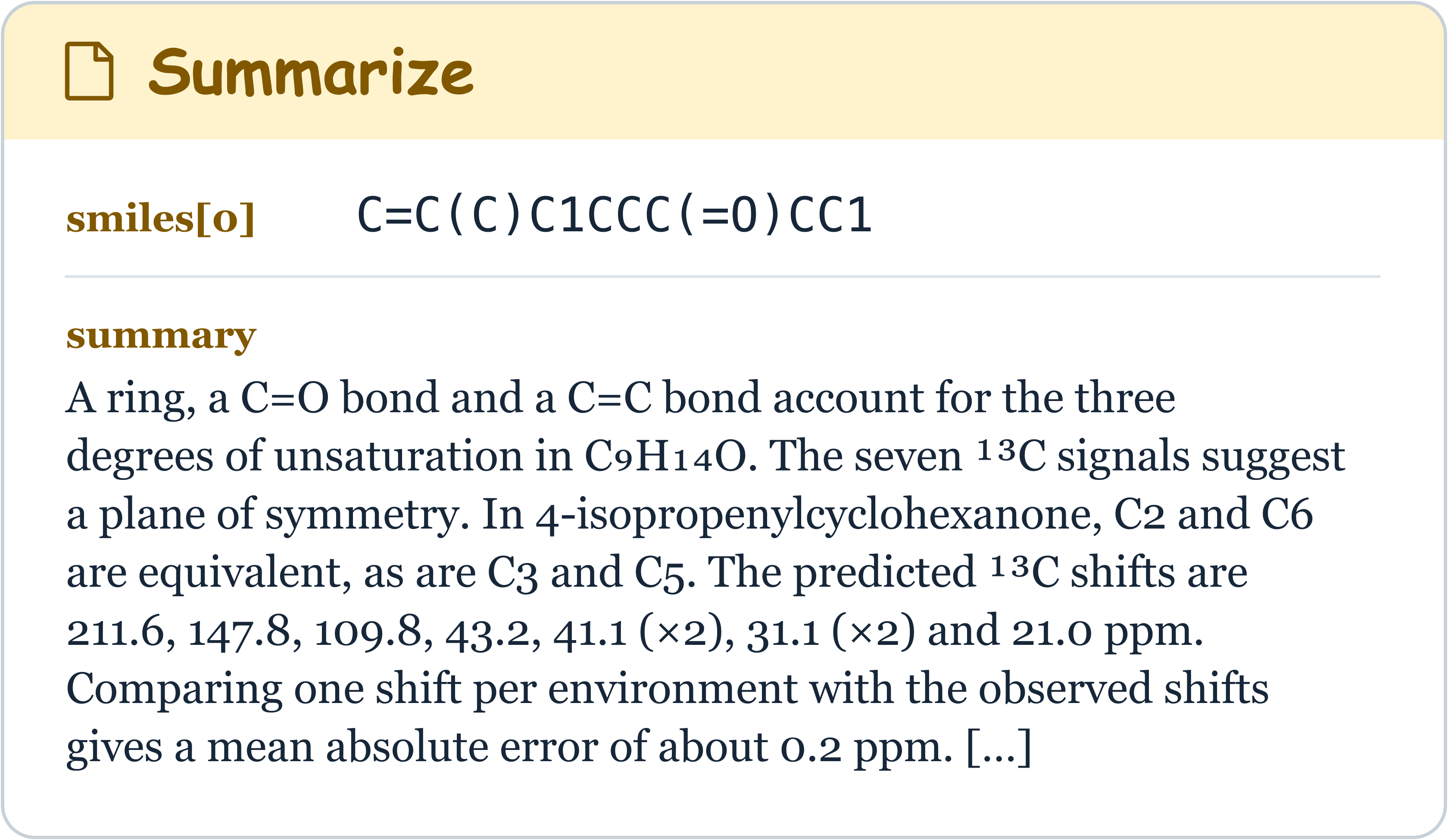}{\textbf{B. The submitted interpretation.}
In 4-isopropenylcyclohexanone, the nine carbons occupy seven distinct $^{13}$C environments because C2 and C6 are equivalent, as are C3 and C5. Pairing the predicted and observed shifts in rank order gives a mean absolute error of approximately 0.2~ppm. The seven signals are consistent with a six-membered ring, although the count alone does not establish the ring size.}{fig:case-b-summary}
\end{reportpanel}
\vfill
\noindent\textbf{\color{ink}What a follow-up can establish.}
The next two excerpts illustrate how the same request interface can supply quite different kinds of evidence. A formula constrains every candidate before generation, whereas a reaction record can suggest a bond to test even when the product is unknown.

\medskip
\begin{reportpanel}
\casecard{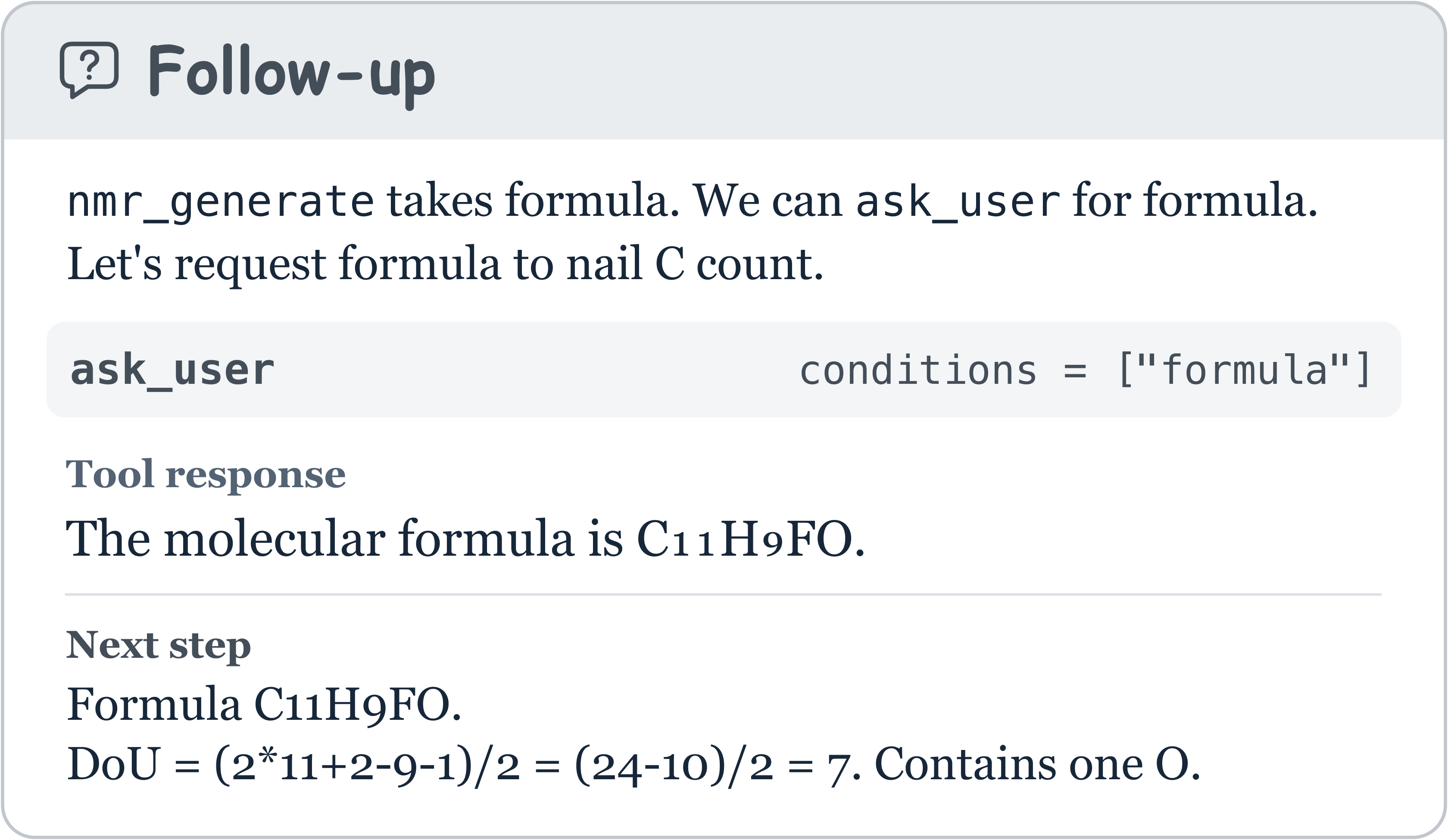}{\textbf{A. Requesting the formula.}
Before the call in Figure~\ref{fig:case-a-proposals}, the agent asks for the formula to establish the carbon count. The reply gives $\mathrm{C}_{11}\mathrm{H}_{9}\mathrm{FO}$, which implies $(2\times11+2-9-1)/2=7$ degrees of unsaturation when fluorine counts as one hydrogen equivalent.}{fig:case-formula}\hfill
\casecard{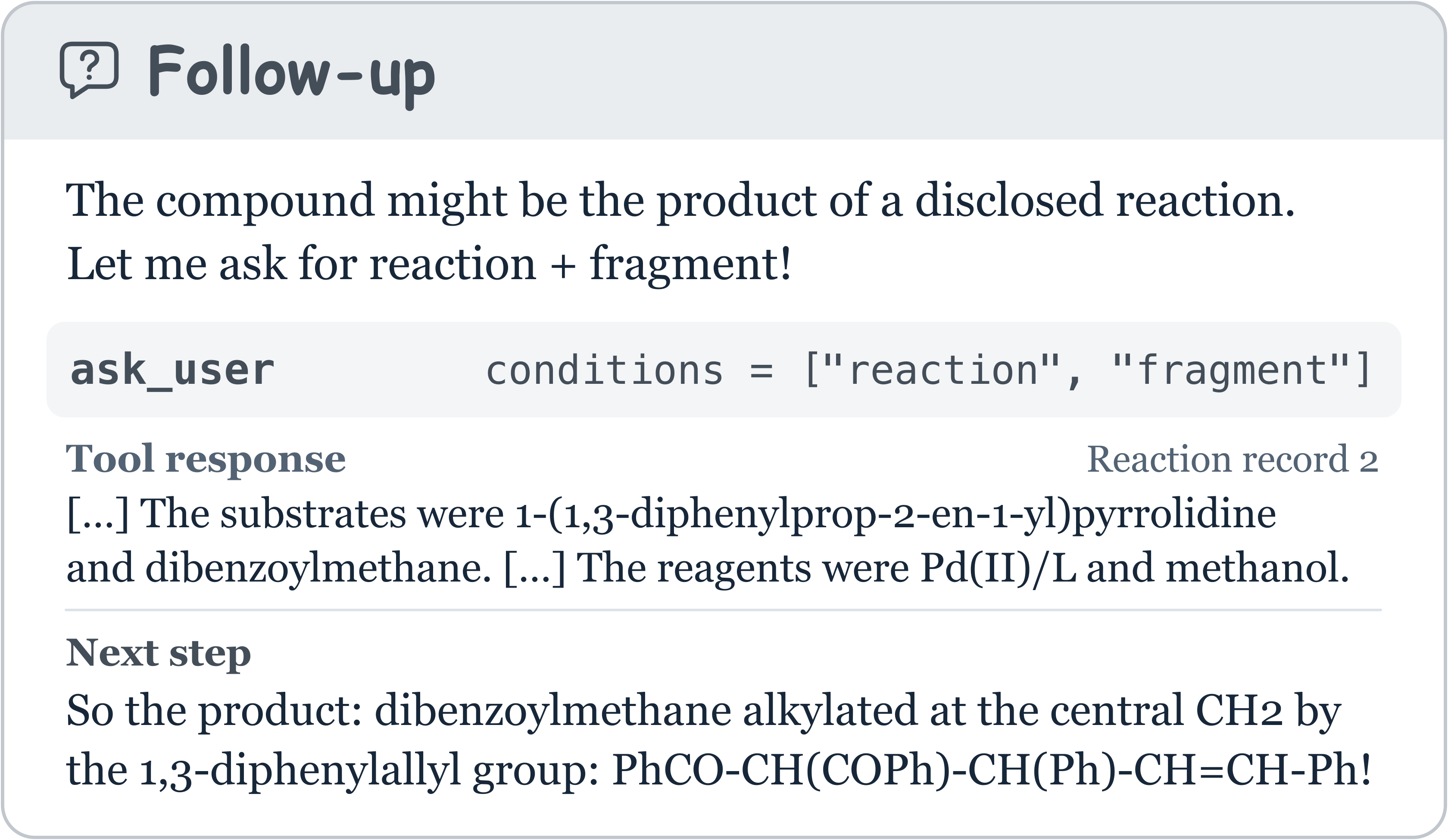}{\textbf{A separate episode at step 19.}
A request yields reaction details but no fragment. The second record lists a diphenylallyl-substituted pyrrolidine and dibenzoylmethane with Pd(II), a ligand and methanol, leading the agent to propose transfer of the diphenylallyl group to the central methylene of dibenzoylmethane.}{fig:case-reaction}
\end{reportpanel}
\vfill
The next episode follows a request of this kind through to the final submission, showing how the agent uses the reaction record to reconsider a signal it had already assigned and then tests its revised interpretation by predicting the spectrum.
\clearpage
\subsection{A reaction record changes the reading of a 3.72 ppm singlet}
\label{app:reaction-case}

A single bond in a starting material prompted the agent to reconsider a candidate it had dismissed on the evidence of the proton spectrum. We abridge the episode in the order of the tool calls, using the recorded structures to standardize the chemical names.

\vspace{6pt}
\begin{reportpanel}\raggedright
\newcommand{\traceevent}[3]{%
  \par\addvspace{9pt}%
  {\color{accent!32}\hrule height .55pt}\vspace{8pt}%
  \noindent\begin{minipage}[t]{.157\linewidth}
    \raggedright\sffamily\bfseries\color{accent}#1\par
    \small\color{ink}#2
  \end{minipage}\hfill
  \begin{minipage}[t]{.826\linewidth}
    \small\setlength{\parskip}{4pt}#3
  \end{minipage}\par}

\traceevent{01}{Input}{
  \textbf{$\mathrm{C}_{18}\mathrm{H}_{24}\mathrm{N}_{4}\mathrm{O}_{4}$ in $\mathrm{CDCl}_3$.}
  Shifts in ppm and couplings in Hz.

  $^{1}$H (400 MHz)\enspace
  7.87 (dd, $J=8.0,1.5$, 1H), 7.59 (t, $J=7.4$, 1H), 7.34--7.40 (m, 2H), 6.75 (s, 1H), 6.08 (d, $J=8.9$, 1H), 5.67 (s, 1H), 5.25--5.31 (m, 1H), \mbox{\textcolor{accent}{\textbf{3.72 (s, 3H)}}}, 2.36--2.52 (m, 2H), 2.23--2.30 (m, 1H), 1.95--2.02 (m, 1H), 1.47 (s, 9H).

  $^{13}$C (101 MHz)\enspace
  175.2, 157.8, 156.1, 153.8, 133.2, 132.1, 130.6, 130.0, 123.9, 113.8, 79.8, 52.0, 32.5, 30.8, 29.2, 28.4.
}

\traceevent{02}{Propose}{
  \tool{nmr\_generate}\enspace Both spectra and the formula, \tool{topk=20}.

  \textbf{Rank 6}\enspace\texttt{Cn1c(=O)c(C(CCC(N)=O)NC(=O)OC(C)(C)C)nc2ccccc21}

  Although the formula matches, the agent rejects this candidate because it expects a methoxy group to account for the 3.72~ppm singlet. Correcting a separate transcription error in later calls, from 3H to 9H at 1.47~ppm, still leaves the singlet unexplained.
}

\traceevent{03}{Ask}{
  \tool{ask\_user(["IR"])}\enspace No infrared data available.

  \tool{ask\_user(["fragment", "reaction", "LRMS"])}

  \textbf{Reply, condensed.} The only available evidence is a reaction record listing two substrates, \texttt{\textcolor{accent}{\textbf{Cn1}}c(=O)cnc2ccccc21} and $N$-Boc-glutamine, along with 4CzIPN, $\mathrm{Cs}_2\mathrm{CO}_3$ and $N,N$-dimethylacetamide.

  The bond between the first two atoms in \texttt{\textcolor{accent}{\textbf{Cn1}}} identifies an $N$-methyl group that could account for the singlet if retained in the product. Decarboxylation of the second substrate suggests a bond between its $\alpha$ carbon and C3 of the heterocycle.
}

\traceevent{04}{Check}{
  \tool{nmr\_forward\_predict} places the $N$-methyl protons of candidate 6 at 3.64--3.66 ppm. To distinguish two ways of attaching the chain to the ring ($Q$), the agent checks the methine multiplet at \textbf{5.25--5.31 ppm}.

  \begingroup\centering\setlength{\tabcolsep}{3pt}\renewcommand{\arraystretch}{1.25}
  \begin{tabular*}{\reportwidth}{@{\extracolsep{\fill}}lrrr@{}}
  \toprule
  Side chain on $Q$ & $\delta_\mathrm{H}$ (CH) & $\delta_\mathrm{C}$ (CH) & $^{13}$C MAE \\
  \midrule
  $Q$--CH(NHBoc)--CH$_2$--CH$_2$--CONH$_2$ & \textbf{5.10} & \textbf{52.02} & \textbf{0.22} \\
  $Q$--CH$_2$--CH$_2$--CH(NHBoc)--CONH$_2$ & 4.20 & 55.07 & 0.75 \\
  \bottomrule
  \end{tabular*}\par\endgroup
  We calculated the errors in ppm from the logged predictions, counting the three equivalent tert-butyl methyl carbons once and pairing the 16 sorted shifts with the 16 observations.
}

\traceevent{05}{Submit}{
  \textbf{First choice, exact reference match}\par
  \texttt{\textcolor{accent}{\textbf{Cn1}}c(=O)c(C(CCC(N)=O)NC(=O)OC(C)(C)C)nc2ccccc21}

  \textbf{Assignment check.} Although the agent correctly promoted candidate 6 to first place, it paired the methyl protons with the 52.0 ppm carbon in its explanation. Its own forward calculation put the $N$-methyl carbon at 29.08 ppm and the side-chain methine at 52.02 ppm.
}
\end{reportpanel}

\clearpage
\section{RDKit guides available to the agent}
\label{app:skills}
The coding environment includes an index and five short guides that the agent can consult when designing a test. The excerpts below show the documentation available to the agent, with the calculations it actually ran illustrated in Appendix~\ref{app:cases}.

\medskip
\begin{reportpanel}
\casecard{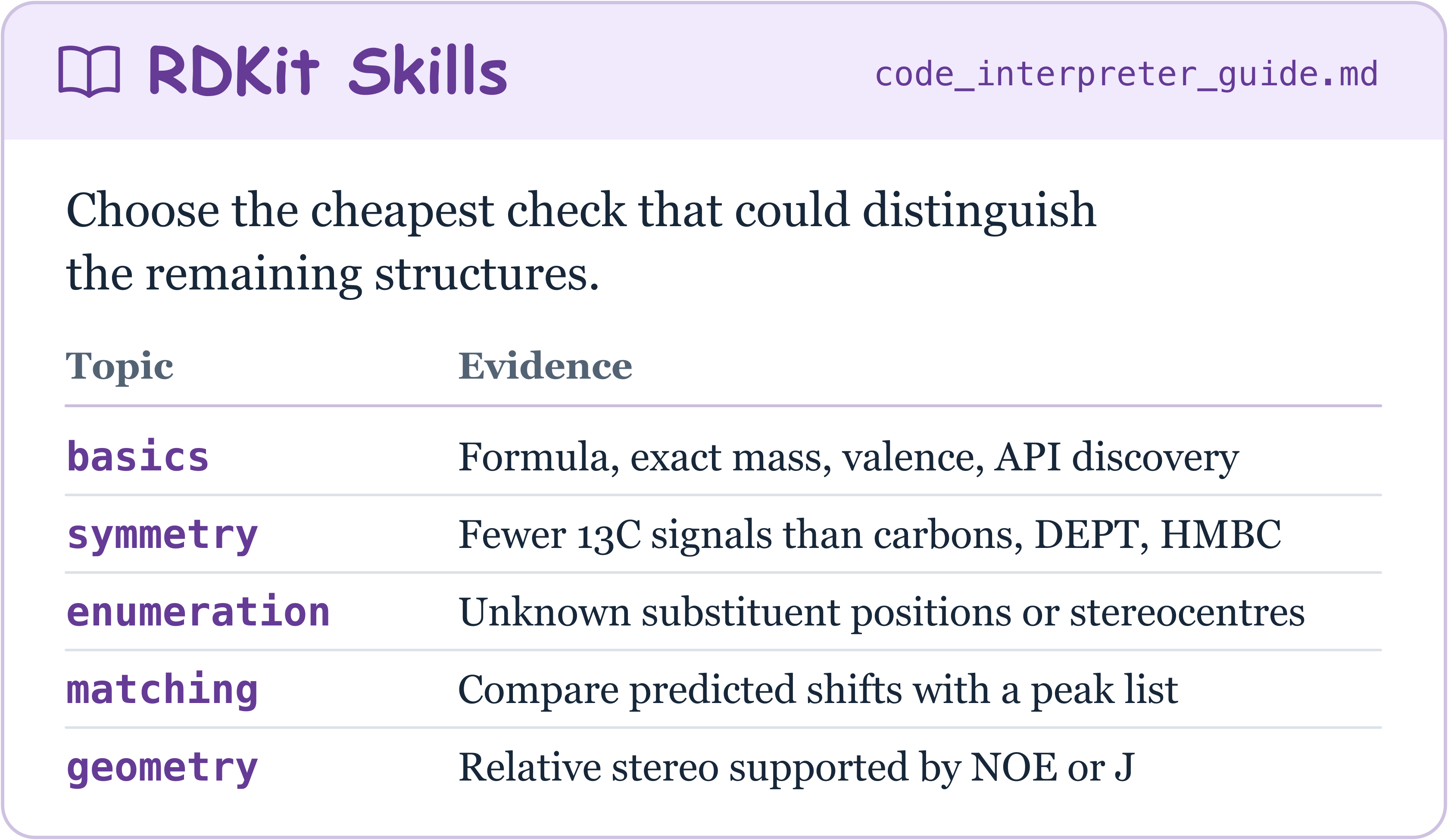}{\textbf{Choosing a check.}
The index directs the agent to symmetry calculations when carbon counts disagree, enumeration when substitution sites are uncertain and conformer comparisons when spatial constraints are available.}{fig:skill-index}\hfill
\casecard{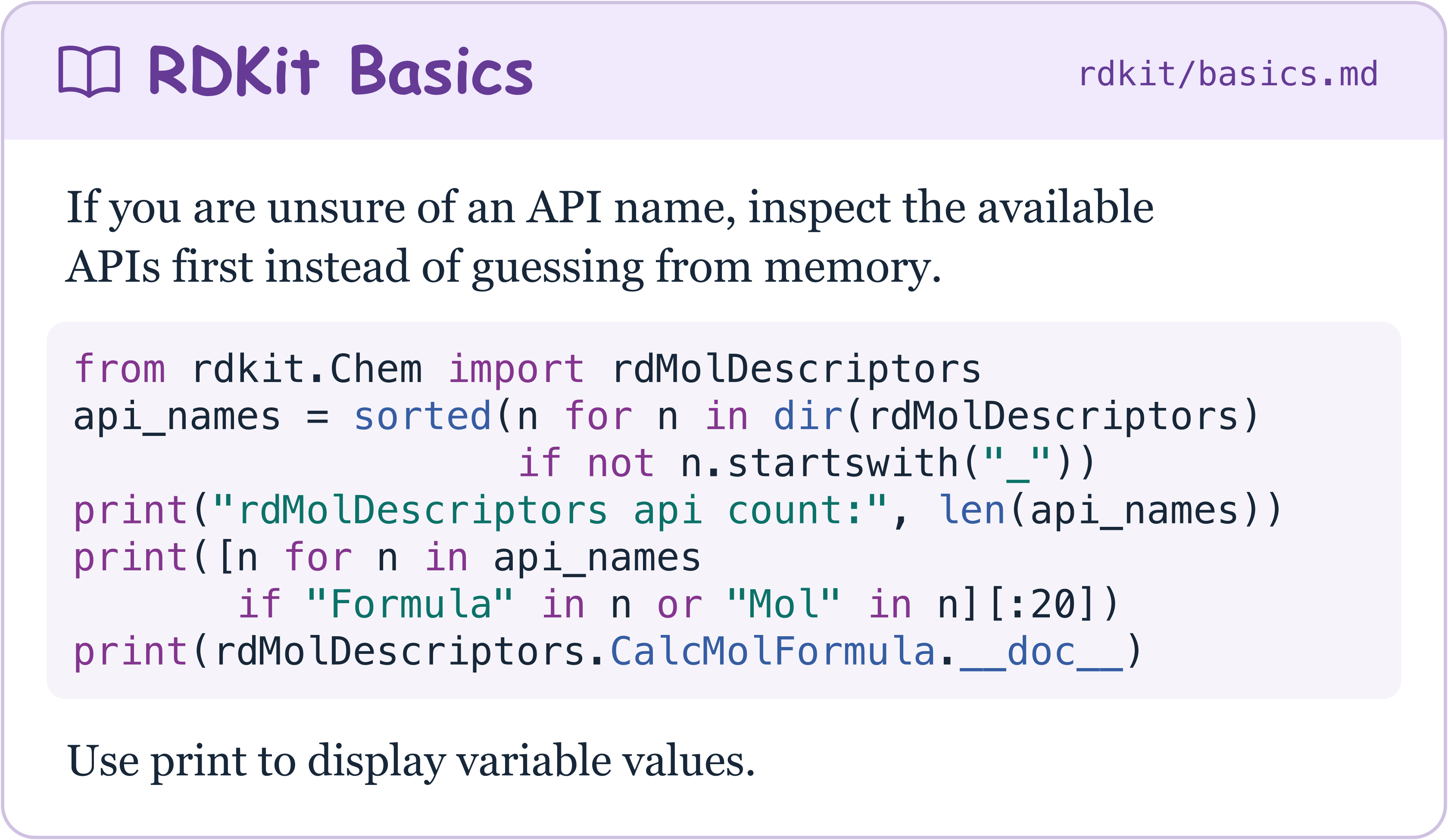}{\textbf{Looking up a molecular descriptor.}
After filtering the installed descriptor functions by name, the example displays the documentation for \texttt{CalcMolFormula} and prints the result so the agent can read it in the next observation.}{fig:skill-basics}
\end{reportpanel}
\vfill
\begin{reportpanel}
\casecard{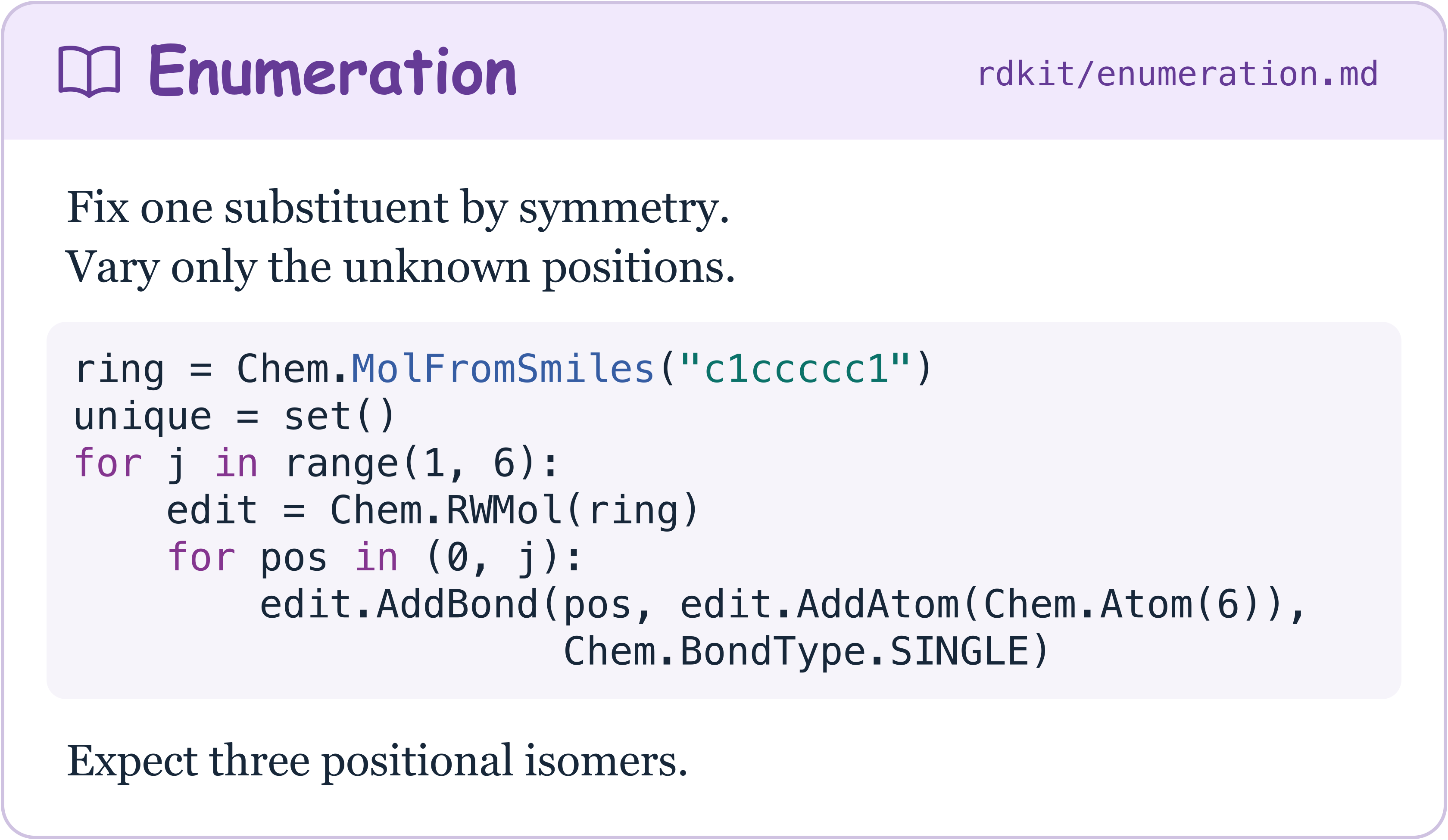}{\textbf{Enumerating positional isomers.}
With one methyl group fixed at atom zero, the second can occupy five sites on the benzene ring. Reflection relates 1 to 5 and 2 to 4, leaving the ortho, meta and para isomers after duplicate graphs are removed.}{fig:skill-enumeration}\hfill
\casecard{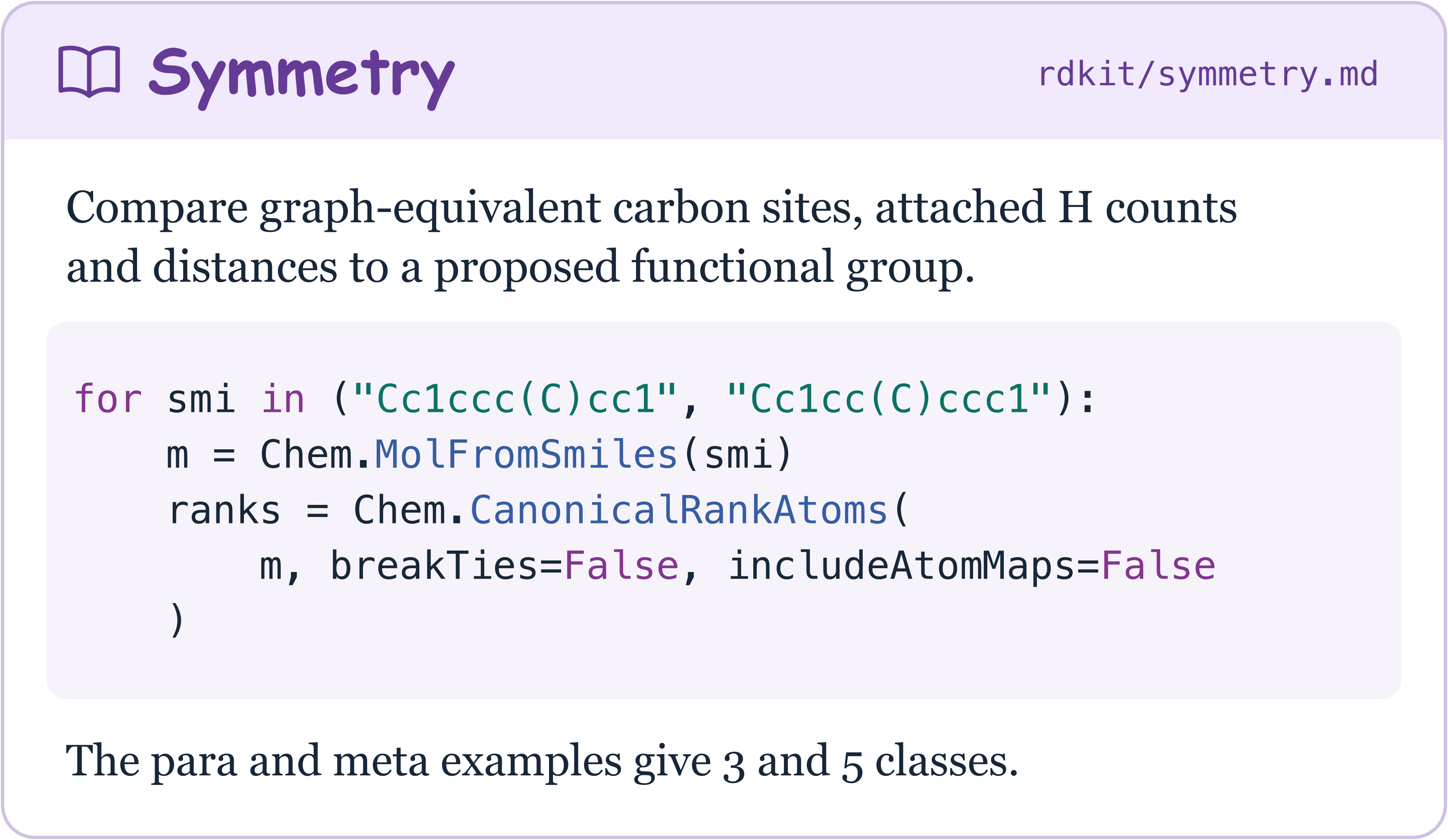}{\textbf{Counting distinct carbon sites.}
Preserving ties and ignoring atom maps yields three carbon classes for the para isomer and five for the meta isomer, even though both have eight carbons. The number of resolved signals also depends on the measurement.}{fig:skill-symmetry}
\end{reportpanel}
\vfill
\begin{reportpanel}
\casecard{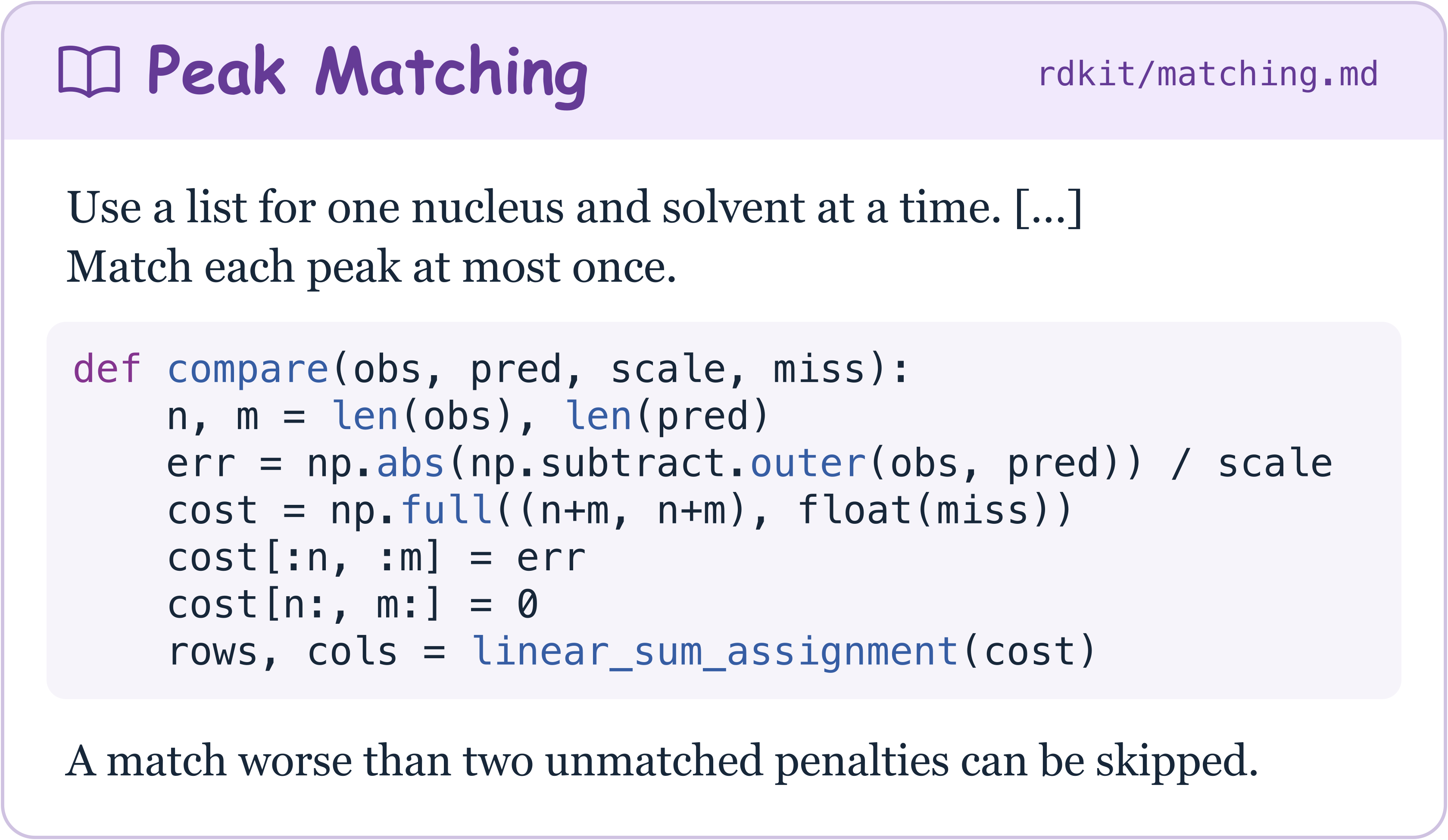}{\textbf{Matching incomplete peak lists.}
For a given nucleus and solvent, each shift can enter at most one pair. Extra rows and columns allow unmatched values on either side, so a pair whose scaled error exceeds two penalties can be left apart.}{fig:skill-matching}\hfill
\casecard{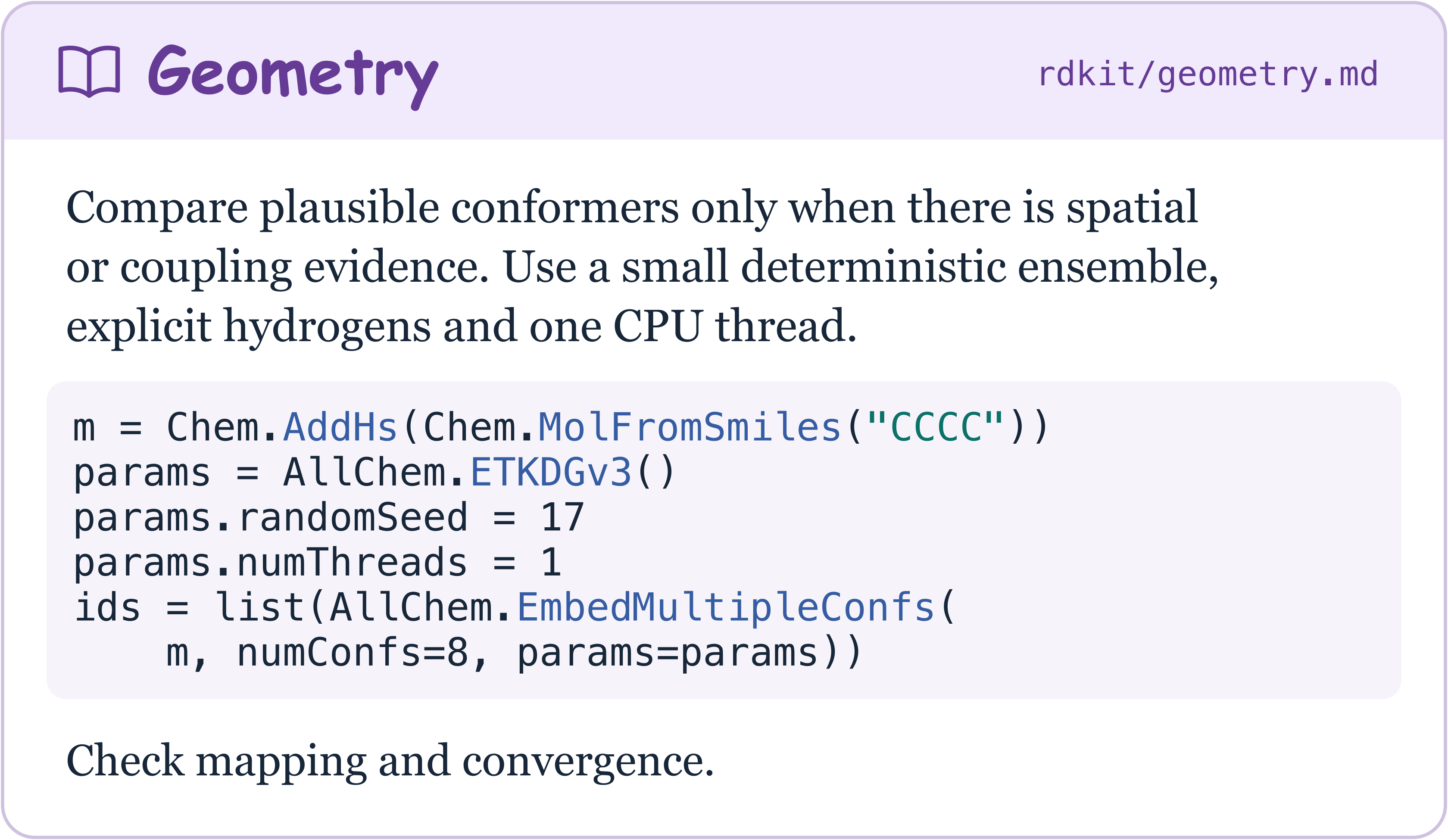}{\textbf{Testing a spatial hypothesis.}
After adding explicit hydrogens to butane, the guide requests eight ETKDGv3 conformers with seed 17 on one CPU thread. Interpreting the geometry still requires checks of atom correspondence and convergence.}{fig:skill-geometry}
\end{reportpanel}
\clearpage

\section{Assessing a written interpretation}\label{app:judge}
\subsection{Two reports on different molecules}
Each excerpt shows how the agent uses spectral evidence to rank candidate structures and where the assignment remains uncertain. Local step~102 in the second example corresponds to update~702 in Figure~\ref{fig:judge}.

\medskip
\begin{reportpanel}
\casecard{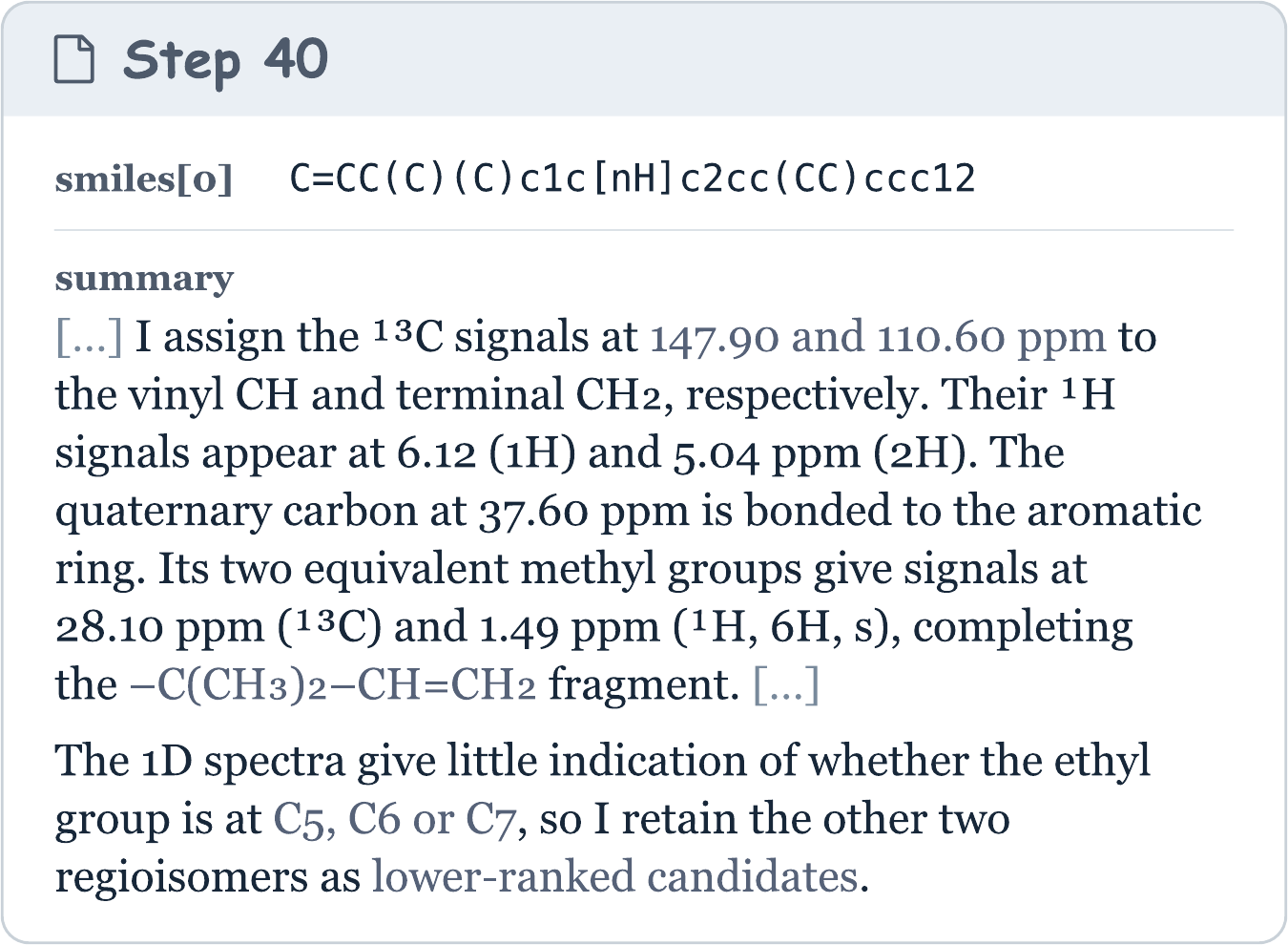}{\textbf{Step 40.}
The report assigns the 147.90 and 110.60~ppm signals to a vinyl CH and a terminal methylene, while a quaternary carbon at 37.60~ppm and a six-proton singlet support two equivalent methyl groups. It leaves three positions for an ethyl substituent open, with little discussion of their ranking.}{fig:summary40}\hfill
\casecard{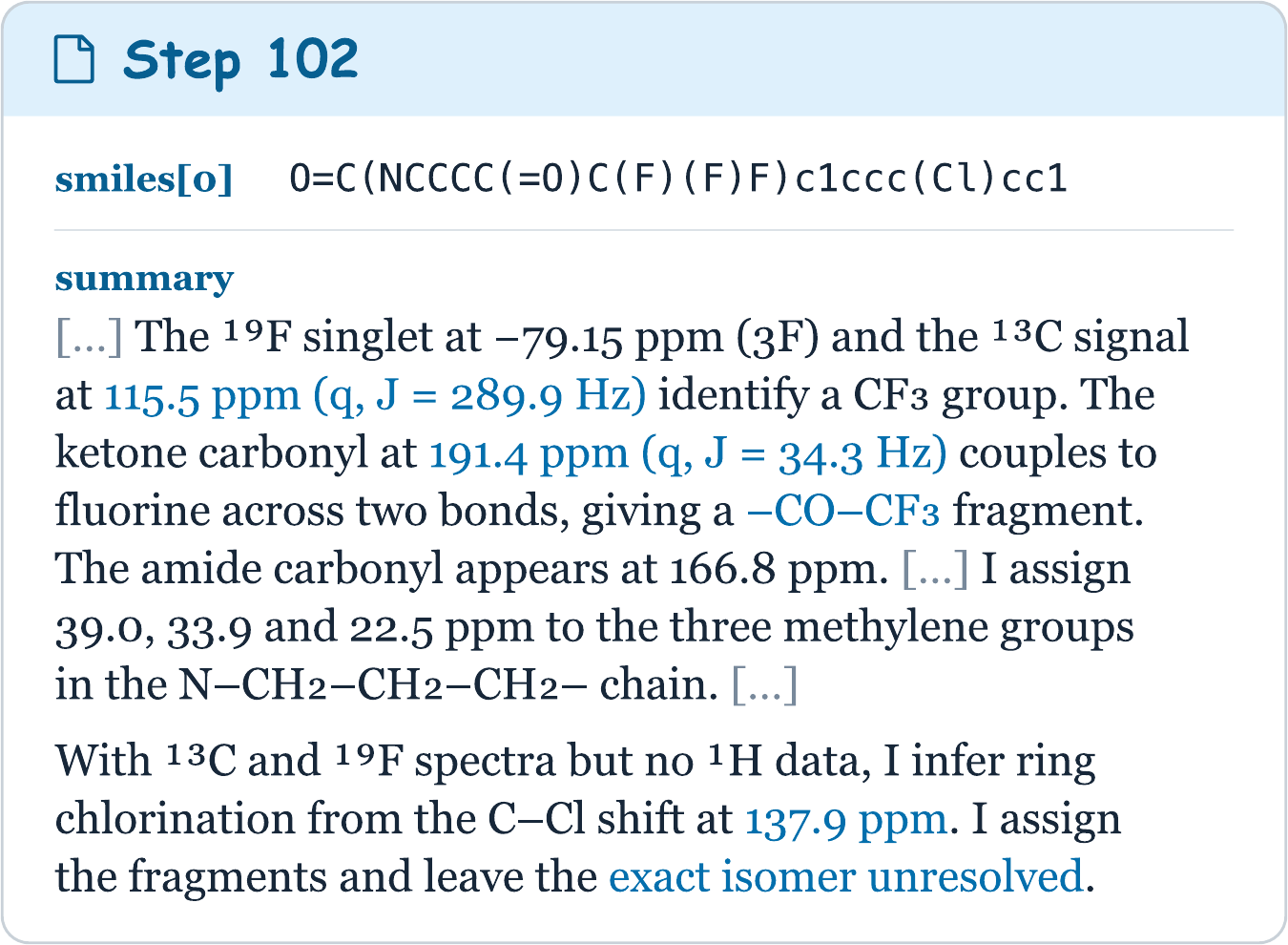}{\textbf{Step 102.}
The $^{13}$C quartets at 115.5 and 191.4~ppm show one-bond (289.9~Hz) and two-bond (34.3~Hz) coupling to fluorine, respectively. This places the $\mathrm{CF}_3$ group directly on the ketone carbonyl carbon. The top-ranked structure matches compound~\textbf{2n} reported by \citet{zhang2018trifluoromethylation}.}{fig:summary102}
\end{reportpanel}

\paragraph{Reading the two reports.}
The first report identifies a vinyl group but gives little reason to favor one position for the ethyl group over the other two. In the second, we can check the proposed chlorine substitution against two predictions from the trajectory. For the ring carbon para to the amide, the forward model predicts 138.0~ppm with chlorine and 131.75~ppm with hydrogen. The observed signal at 137.9~ppm favors the chlorinated candidate in this comparison, although the shift alone does not uniquely identify the substituent.

\paragraph{Worked scoring example.}
For a hypothetical report with marks $(3,4,3,4,2,4)$, the six dimensions give an uncapped score of
\[
 (40\cdot3+20\cdot4+15\cdot3+10\cdot4+10\cdot2+5\cdot4)/4=81.25.
\]
If no severity ceiling binds, the report contributes $0.08(81.25-60)/40=0.0425$ to the training reward. A critical error would cap the same total at 60, where the contribution falls to zero. These marks illustrate the calculation independently of the two examples above.

\medskip
\begin{reportpanel}
\small
\begin{tabular*}{\linewidth}{@{\extracolsep{\fill}}lr@{}}
\toprule
Highest severity in the report & Maximum score\\
\midrule
None, minor or major & 100\\
Critical & 60\\
Multiple critical errors & 40\\
Description of another structure & 25\\
Empty or substantively empty report & 10\\
\bottomrule
\end{tabular*}
\end{reportpanel}

\clearpage
\subsection{Full grading rubric}
\label{app:rubric}
\begingroup
\small
\newcommand{\rubrictitle}[1]{\par\addvspace{.9em}\noindent{\normalsize\color{ink}\bfseries #1}\par\nobreak\smallskip}

Given the target SMILES and the report, with the original question as
background, the judge first identifies functional groups, key fragments,
ring systems, symmetry and equivalent atomic environments in the target.
It then extracts each peak assignment and its explanation from the report
and classifies each assignment before scoring the six dimensions.

\setlength{\tabcolsep}{5pt}
\renewcommand{\arraystretch}{1.08}
\newcommand{\rubrichead}[1]{\textnormal{\sffamily\bfseries\color{ink}#1}}
\newcommand{\rubricid}[1]{\textnormal{\sffamily\bfseries\color{accent}#1}}

\rubrictitle{Grading assumptions}
\begin{enumerate}[label=\rubricid{\arabic*.},leftmargin=1.85em,itemsep=.2em]
\item Grade how well the report explains the supplied SMILES, taking
the structure as given without assessing its identity or the accuracy of its prediction.
\item Take the quoted chemical shifts, integrals, multiplicities and $J$ values
as given, without assessing peak extraction quality.
\item Check the assignment of signals to atoms, equivalent atom groups,
functional groups or fragments in the target and assess each explanation
against NMR principles.
\item Give priority to accuracy, followed in order by calibration of the
conclusions, supporting evidence, completeness and writing style. Length,
fluency and technical vocabulary alone earn no extra chemistry credit.
\item Allow reasonable ambiguity when one-dimensional NMR cannot establish
a unique assignment, and give credit for acknowledging it explicitly.
\item The original peak list is unavailable, so omitted experimental peaks are
outside the assessment.
\item Charge each issue to one primary dimension to avoid penalizing it
twice.
\end{enumerate}

\rubrictitle{Assignment categories}
\begin{reportpanel}
\small
\begin{tabularx}{\linewidth}{@{}>{\ttfamily\footnotesize}l>{\raggedright\arraybackslash}X@{}}
\toprule
\rubrichead{Category} & \rubrichead{How to classify an assignment}\\
\midrule
correct & The assignment is diagnostically informative and agrees with
the structural environment, integral, chemical shift and peak pattern.\\
\addlinespace
plausible\_ambiguous & The assignment is chemically plausible, but
one-dimensional spectra leave several possibilities. Examples include
interchangeable aromatic protons, uncertain signal order in overlapping
multiplets and alternative assignments among similar carbonyl or methylene
groups. Apply at most a small penalty if the wording reflects the ambiguity.\\
\addlinespace
incorrect & The assignment contradicts the structure or NMR principles, e.g.,
an invented functional group, an integral at odds with the proton count,
a carbonyl carbon described as saturated or splitting attributed to
nonexistent neighboring protons.\\
\addlinespace
unsupported\_specificity & The fragment is plausible, but the evidence
does not justify the stated atom number or substitution site. Penalize
primarily under D5. Classify the assignment as incorrect if it also
violates chemical shift, integral or coupling relationships.\\
\addlinespace
unverifiable & Claims such as \emph{all peaks have been matched} or
\emph{prediction error is small} cannot be verified from the SMILES and
report alone. Leave D1 unchanged for the claim itself and penalize D5
if the report uses it to support a strong conclusion.\\
\bottomrule
\end{tabularx}
\end{reportpanel}

\rubrictitle{Marks for individual dimensions}
\begin{reportpanel}
\small
\begin{tabularx}{\linewidth}{@{}>{\centering\arraybackslash}p{.09\linewidth}X@{}}
\toprule
\rubrichead{Mark} & \rubrichead{Standard}\\
\midrule
4 & Accurate and complete, with no substantive issues.\\
3 & Mostly correct. Minor flaws leave fragment identification and conclusions intact.\\
2 & One major issue or several minor issues.\\
1 & Multiple major errors that make the account unreliable.\\
0 & Fundamentally incorrect or essentially unusable.\\
\bottomrule
\end{tabularx}
\end{reportpanel}

\clearpage
\rubrictitle{Dimensions and weights}
\noindent Assign an integer from 0 to 4 to each dimension. The first three dimensions
carry 75 of the 100 points and assess how the report connects the observed
signals to the proposed structure.

\begin{reportpanel}
\small
\begin{tabularx}{\linewidth}{@{}l>{\raggedright\arraybackslash}Xr@{}}
\toprule
\rubrichead{ID} & \rubrichead{Criterion} & \rubrichead{Weight}\\
\midrule
\rubricid{D1} & \textbf{Peak-to-structure assignment accuracy.}
Verify assignments to atoms, equivalent atom groups, functional groups or
fragments. Check group presence, proton counts, carbon types, equivalence
and peak overlap. & 40\\
\addlinespace
\rubricid{D2} & \textbf{Accuracy of spectroscopic explanations.}
Check shifts and shielding, integrals and proton counts, multiplicities
and neighboring protons, agreement of $J$ values, aromaticity, heteroatom
effects, $\mathrm{sp}^2$ and $\mathrm{sp}^3$ hybridization and the distinction
among $\mathrm{CH}_3$, $\mathrm{CH}_2$, $\mathrm{CH}$ and quaternary carbons. & 20\\
\addlinespace
\rubricid{D3} & \textbf{Evidence across signals and identification logic.}
Look beyond peak lists for an account of how signals jointly support
a fragment. Check coherence within each spin system, corroboration
between proton and carbon spectra and the distinction between strongly
diagnostic and background signals. & 15\\
\addlinespace
\rubricid{D4} & \textbf{Completeness and internal consistency.}
Check major peaks and key fragments for coverage, contradictory or mutually
exclusive assignments, misgrouped equivalent atoms and double counting
of overlapping peaks. & 10\\
\addlinespace
\rubricid{D5} & \textbf{Calibration of conclusions and uncertainty.}
Check that confidence matches the evidence, especially in claims such
as \emph{uniquely proves} or \emph{completely rules out isomers}. Flag
assertions of long-range correlations without two-dimensional spectra. & 10\\
\addlinespace
\rubricid{D6} & \textbf{Instruction following and writing quality.}
Expect concise, professional prose about the top choice alone, with no
extra SMILES, compound names, copied spectral text or rote comparisons
of measured and predicted values. & 5\\
\bottomrule
\end{tabularx}
\end{reportpanel}

\rubrictitle{Severity and score ceilings}
\noindent Choose the most severe applicable label for the report as a whole. Two
independent critical errors count separately even within the same dimension.

\begin{reportpanel}
\small
\begin{tabularx}{\linewidth}{@{}>{\ttfamily\footnotesize}l>{\raggedright\arraybackslash}Xr@{}}
\toprule
\rubrichead{Severity} & \rubrichead{Condition} & \rubrichead{Ceiling}\\
\midrule
none & No substantive defects. & 100\\
\addlinespace[.25em]
minor & Keep slightly over-specific aromatic assignments, isolated vague
explanations, minor repetition and formatting issues at this level. & 100\\
\addlinespace[.25em]
major & A key diagnostic fragment is misassigned, an important integral or
multiplicity is misread, one peak has mutually exclusive assignments or
isomers are ruled out without evidence. & 100\\
\addlinespace[.25em]
critical & One error suffices if the report invents a key functional group,
assigns a key diagnostic peak to a wholly incompatible fragment, systematically
misreads major fragments or seriously violates integral, carbon type or
coupling constraints. & 60\\
\addlinespace[.25em]
critical\_multiple & At least two independent critical errors. & 40\\
\addlinespace[.25em]
fatal\_other\_structure & The report as a whole describes a structure
different from the supplied SMILES. & 25\\
\addlinespace[.25em]
fatal\_empty & The report is empty, refuses to answer or gives no
substantive NMR assignments. & 10\\
\bottomrule
\end{tabularx}
\end{reportpanel}

\par\medskip\noindent\textbf{Judge output.}
Return a single JSON object with the six integer marks in \texttt{dimensions},
one label in \texttt{severity} and a one-sentence \texttt{reason} citing
specific chemical grounds for the main deductions. The scoring program
calculates the weighted total and applies the ceiling.
\endgroup

\clearpage
\section{Training diagnostics}\label{app:curves}
The main 176B Flash Next run records 901 updates from step 1 through
step 902. Of the 19 training and
validation metrics, Figure~\ref{fig:val} shows three and this appendix
presents the remaining 16. Figure~\ref{fig:val} also shows the
cross-entropy loss for predicting tool observations (\texttt{tool\_ce\_loss}).
We smooth the 19 series except for the learning rate and the validation
measurements. At record $n$, observation $i$ receives a normalized weight
proportional to $0.99^{n-i}$, with the average carried continuously across
the stage boundary at step~700.

\subsection{Optimization}
\begin{reportpanel}
\pic{.485}{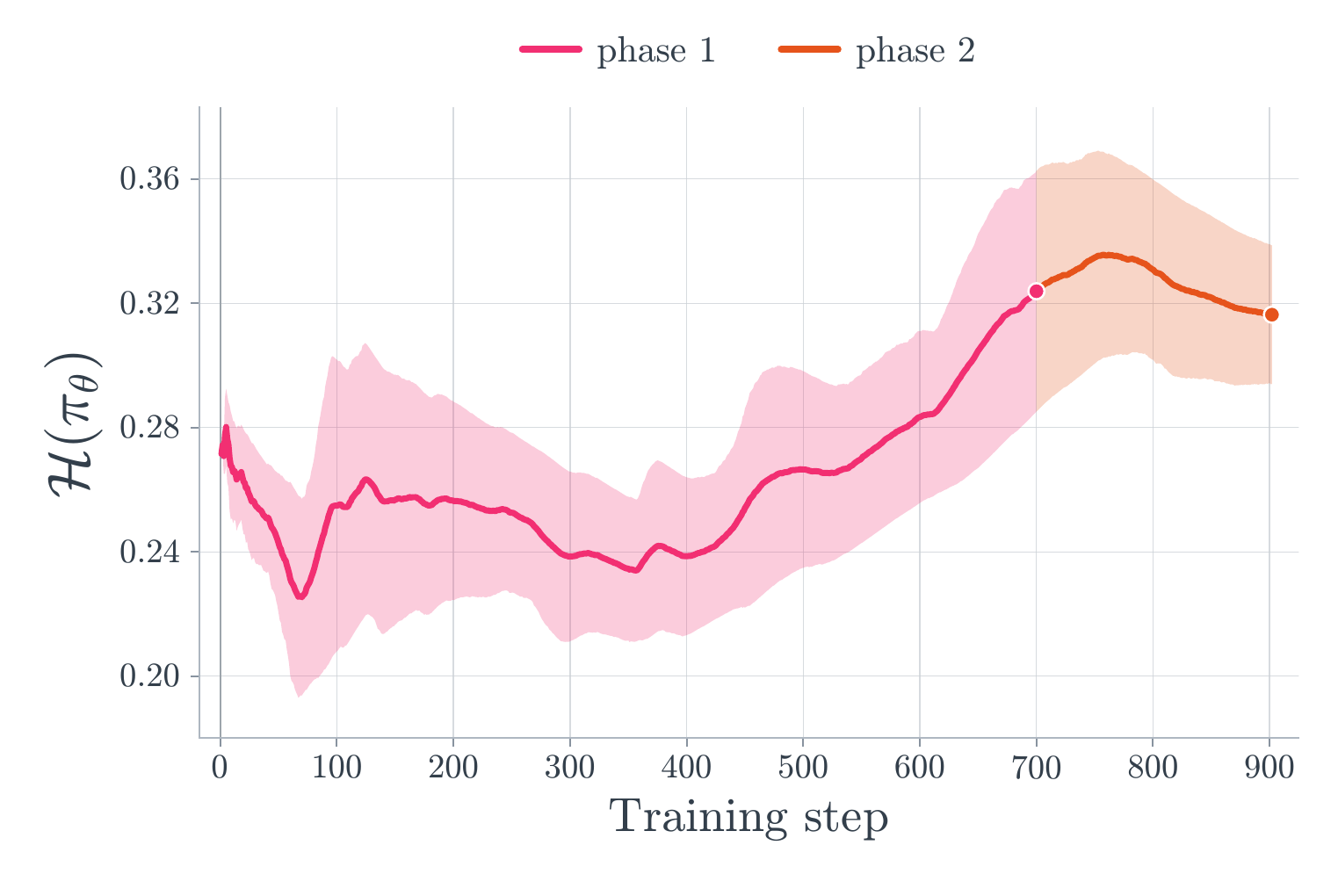}\hfill\pic{.485}{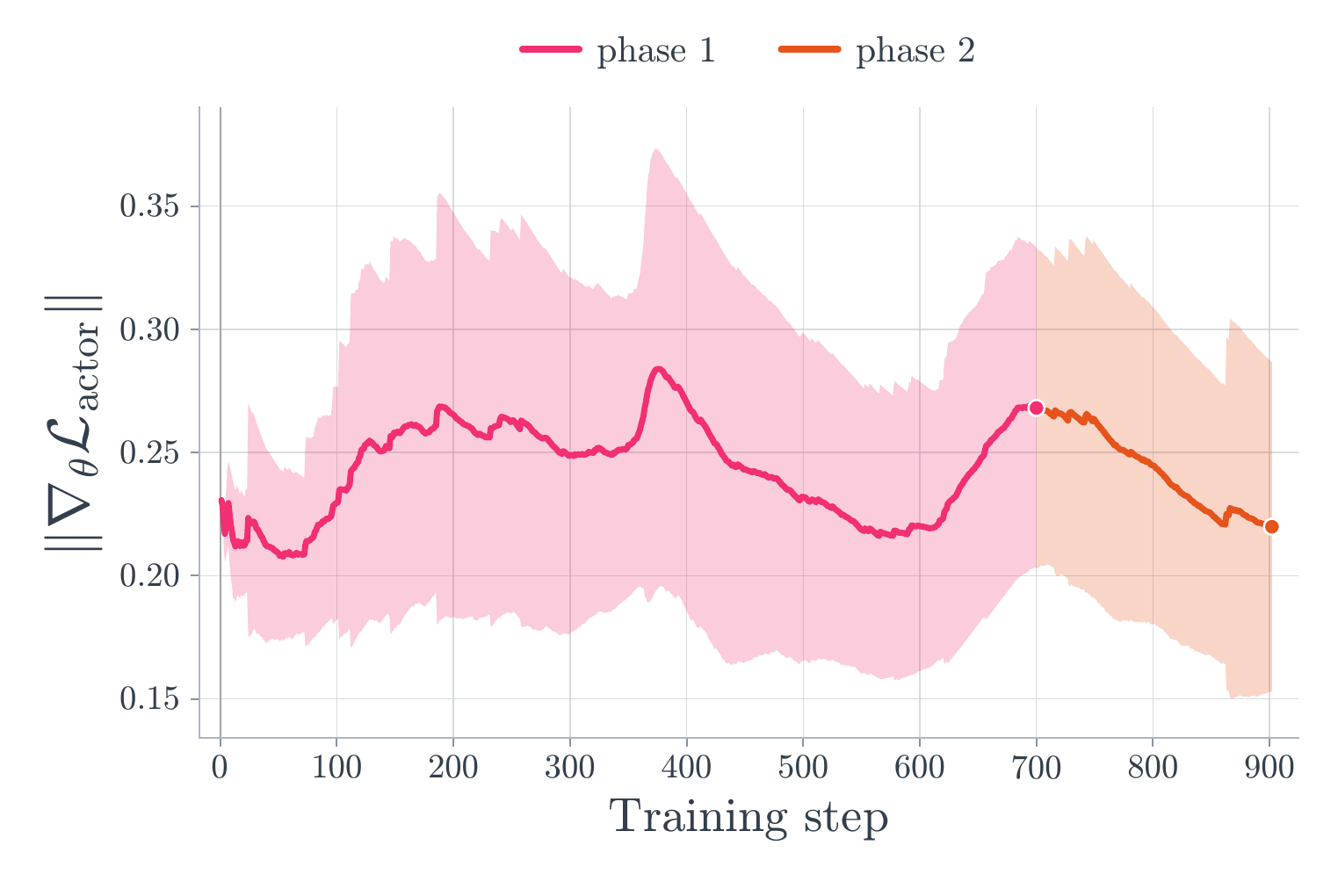}
\captionof{figure}{\textbf{Policy entropy and gradient norm.} After an initial decline, entropy rises to a maximum of 0.336 at step 762. The gradient norm peaks earlier at 0.284 (step 377), then falls from 0.268 at the transition to 0.220 at the end.}
\label{fig:diag1}
\end{reportpanel}
\vfill
\begin{reportpanel}
\pic{.485}{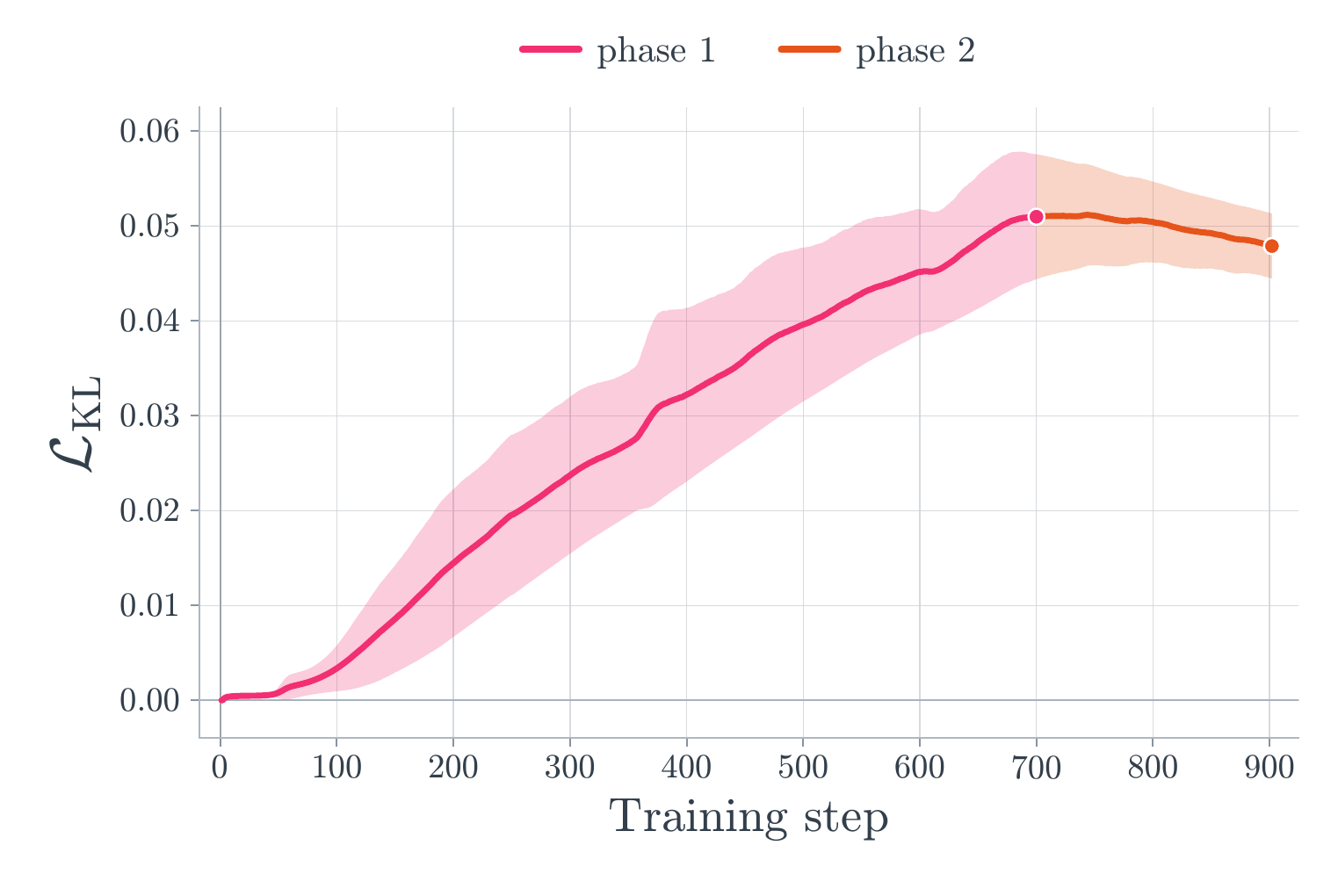}\hfill\pic{.485}{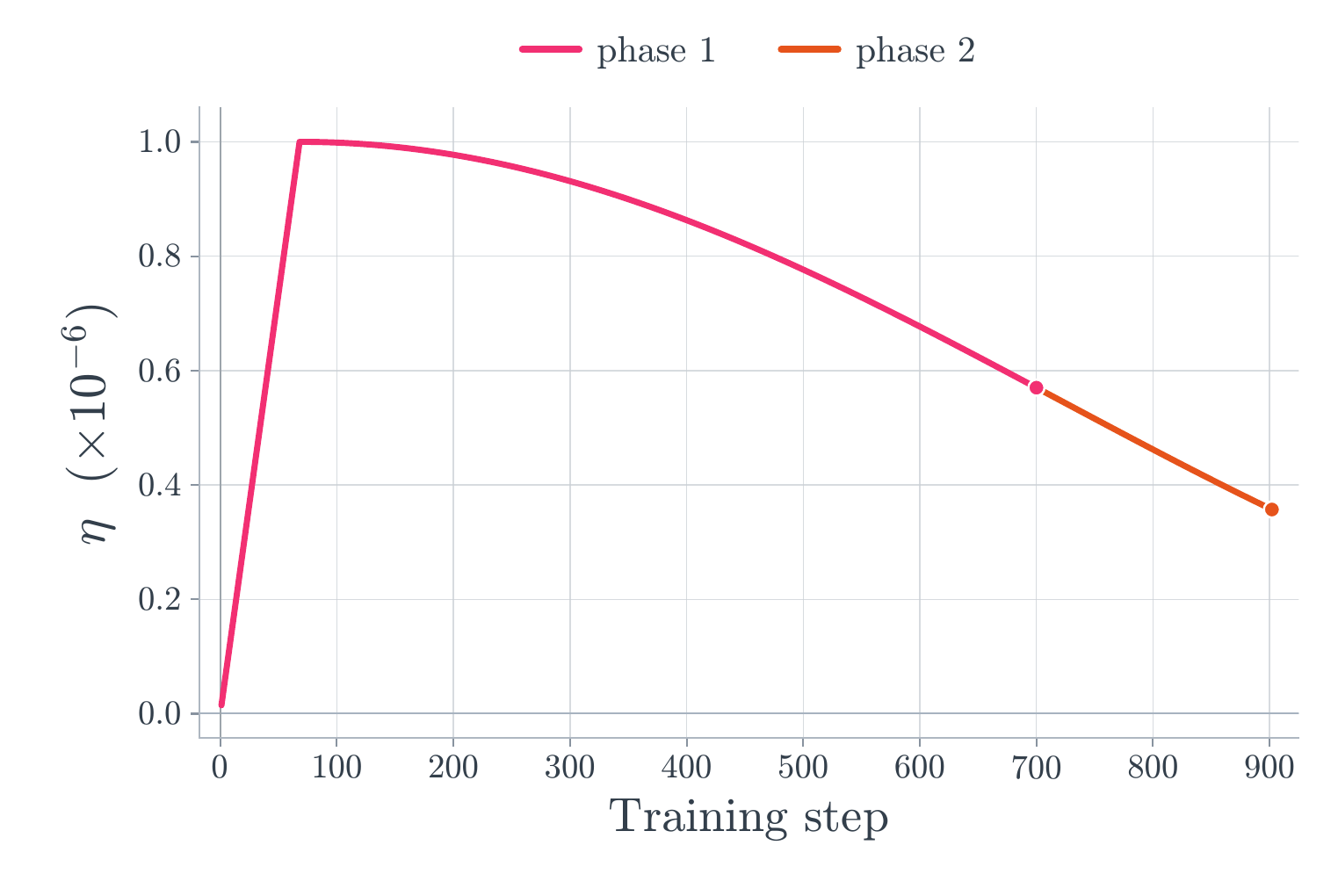}
\captionof{figure}{\textbf{Reference KL loss and learning rate.} KL rises from zero to about 0.051 before settling near 0.048, while the learning rate reaches $10^{-6}$ at step 68 and subsequently decays to $3.57\times10^{-7}$.}
\label{fig:diag2}
\end{reportpanel}
\vfill
\begin{reportpanel}
\pic{.485}{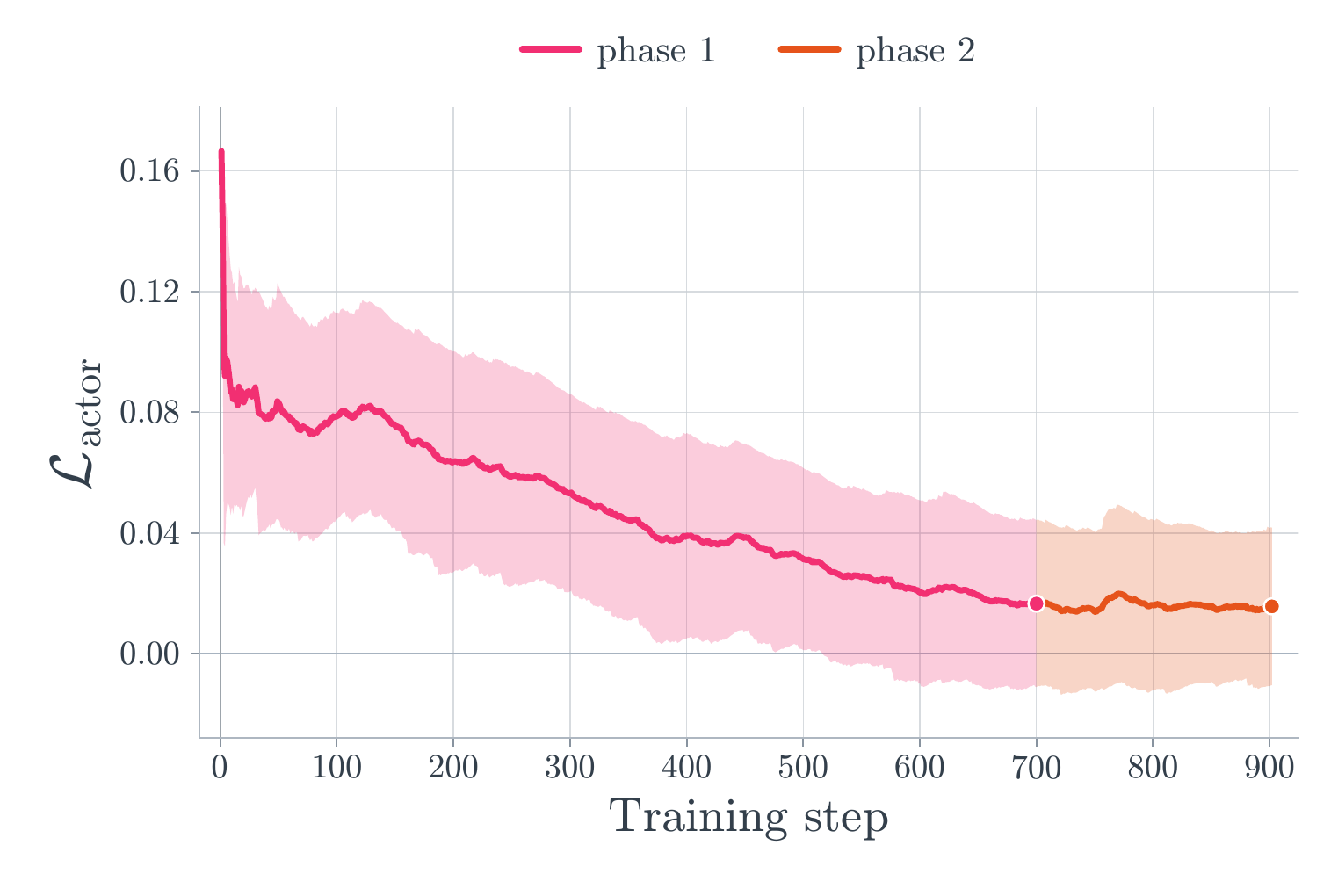}\hfill\pic{.485}{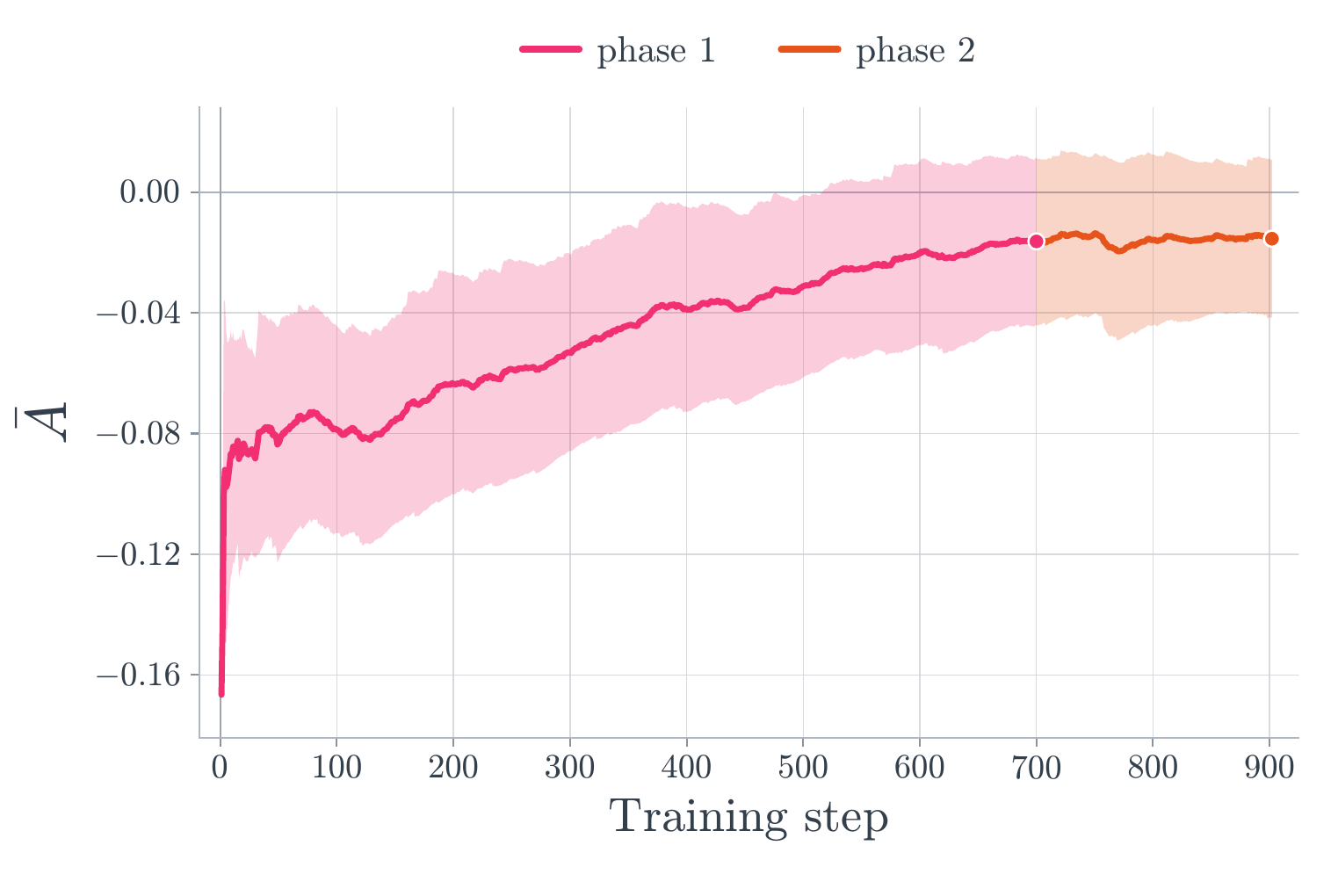}
\captionof{figure}{\textbf{Actor loss and mean advantage.} After falling from 0.167 to 0.088 in the first ten steps, the actor loss eventually stabilizes near 0.014--0.020 during alignment as the mean advantage approaches zero from below.}
\label{fig:diag3}
\end{reportpanel}
\clearpage
\subsection{Returns, context and serving}
\begin{reportpanel}
\pic{.485}{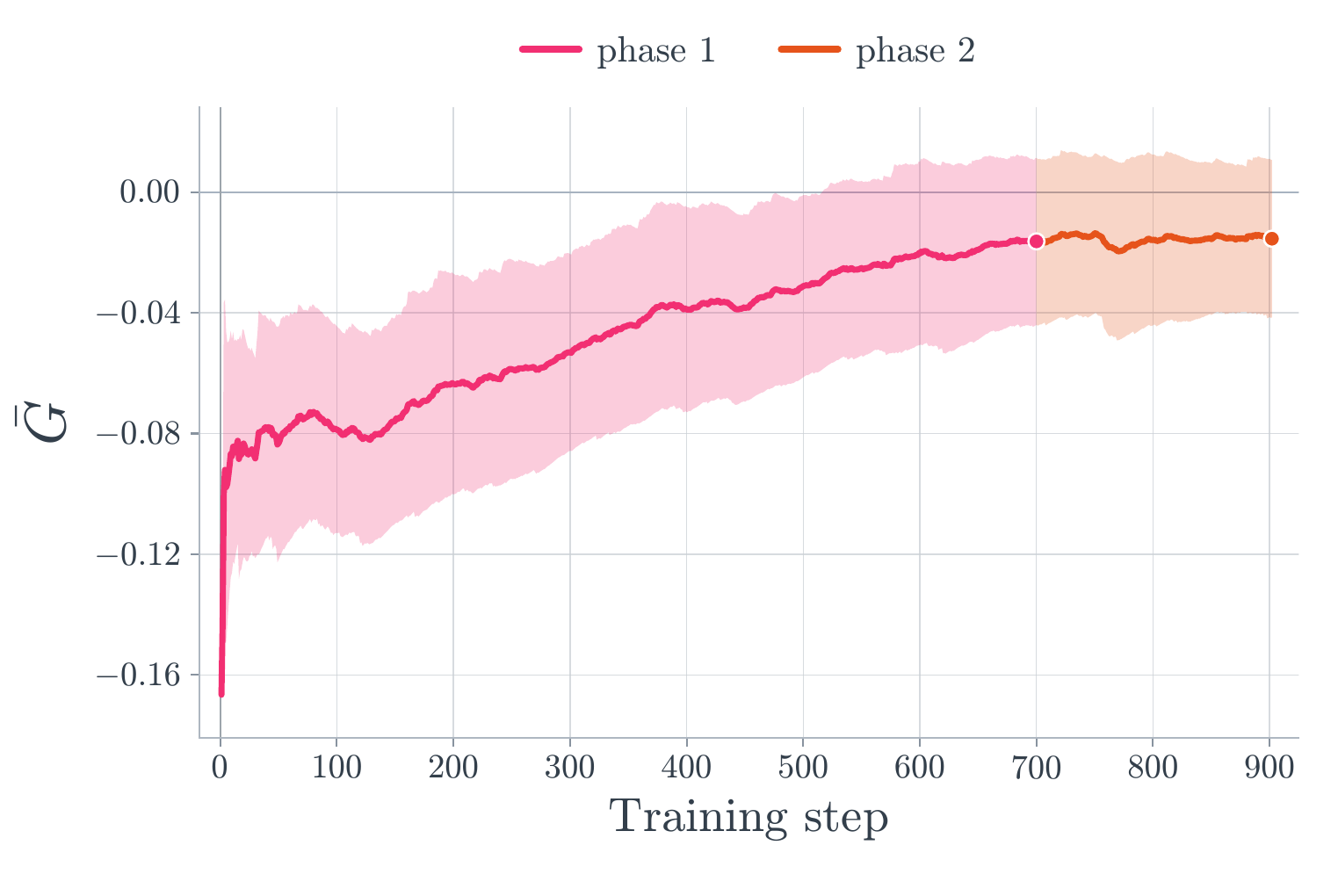}\hfill\pic{.485}{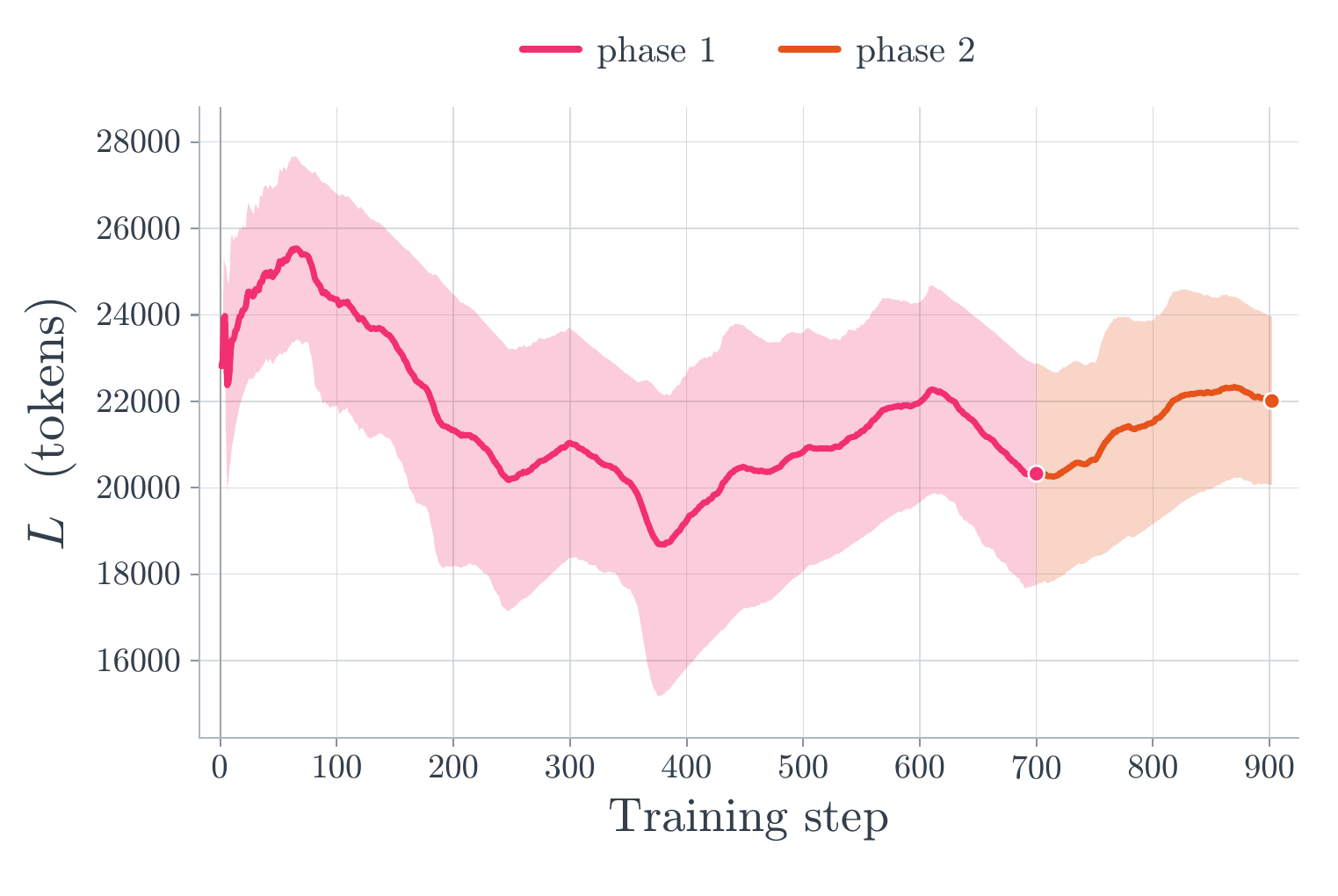}
\captionof{figure}{\textbf{Mean return and response length.} The recorded means of return and advantage agree at each of the 901 updates. Mean response length peaks near 25543 tokens at step 65, falls to about 18680 at step 381 and ends near 22008.}
\label{fig:diag4}
\end{reportpanel}
\vfill
\begin{reportpanel}
\pic{.55}{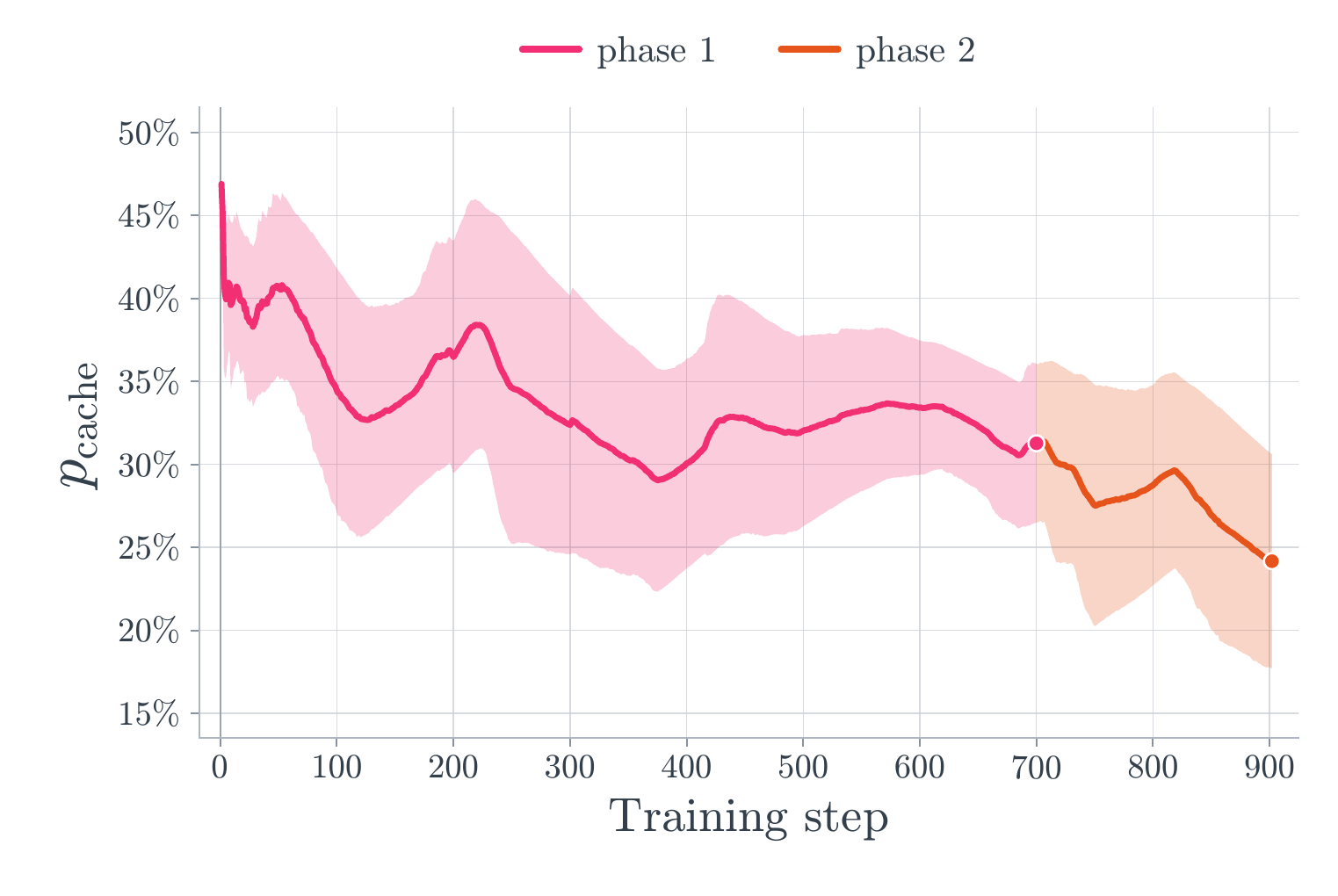}
\captionof{figure}{\textbf{NMR tool cache.} The hit rate falls from 31.3\% to 24.2\% during alignment. Because the cache serves all trajectories and evicts older entries once it reaches its capacity of 50000, the hit rate reflects requests from other conversations as well as repetitions within the current one.}
\label{fig:diag5}
\end{reportpanel}
\vfill
\begin{reportpanel}
\pic{.485}{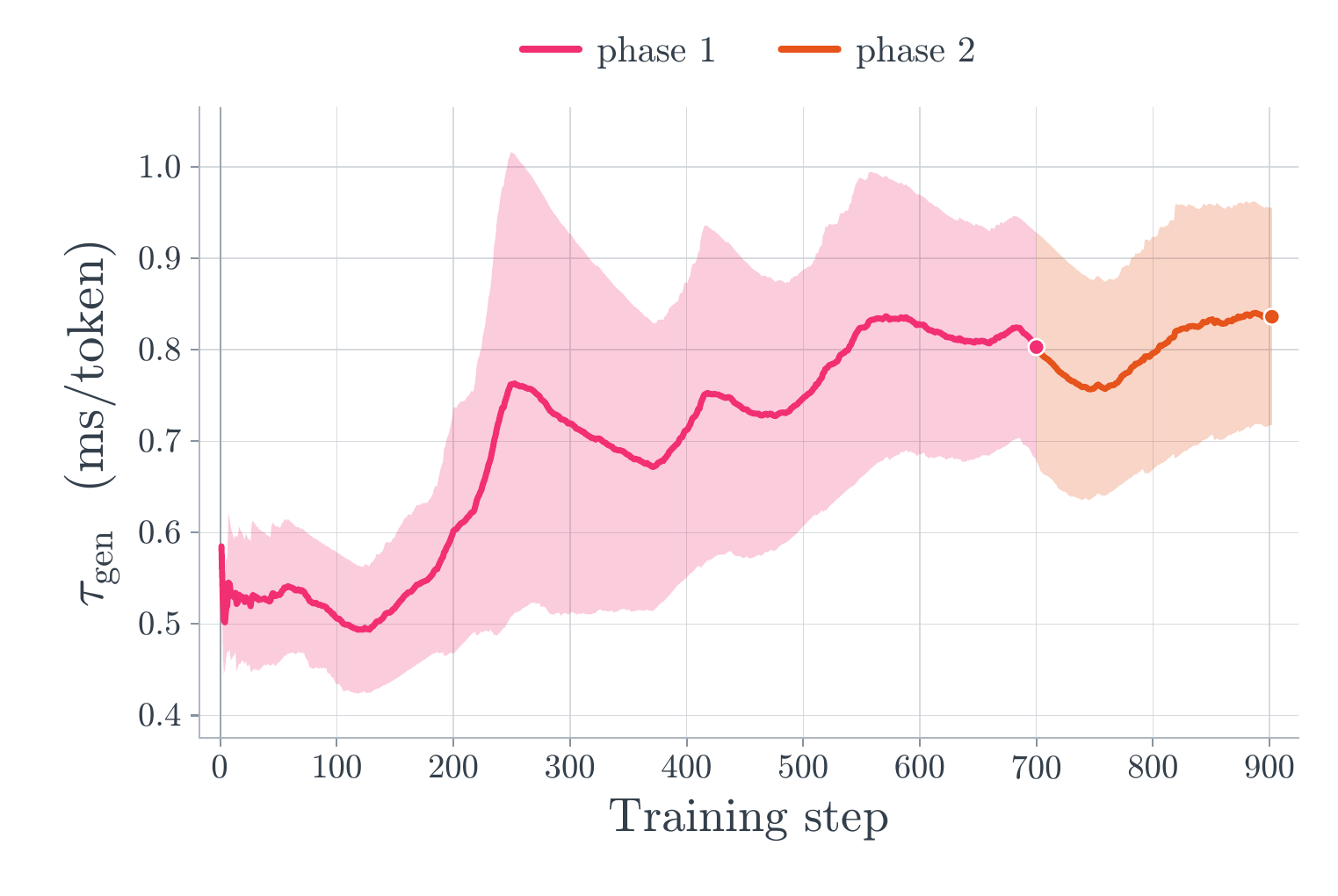}\hfill\pic{.485}{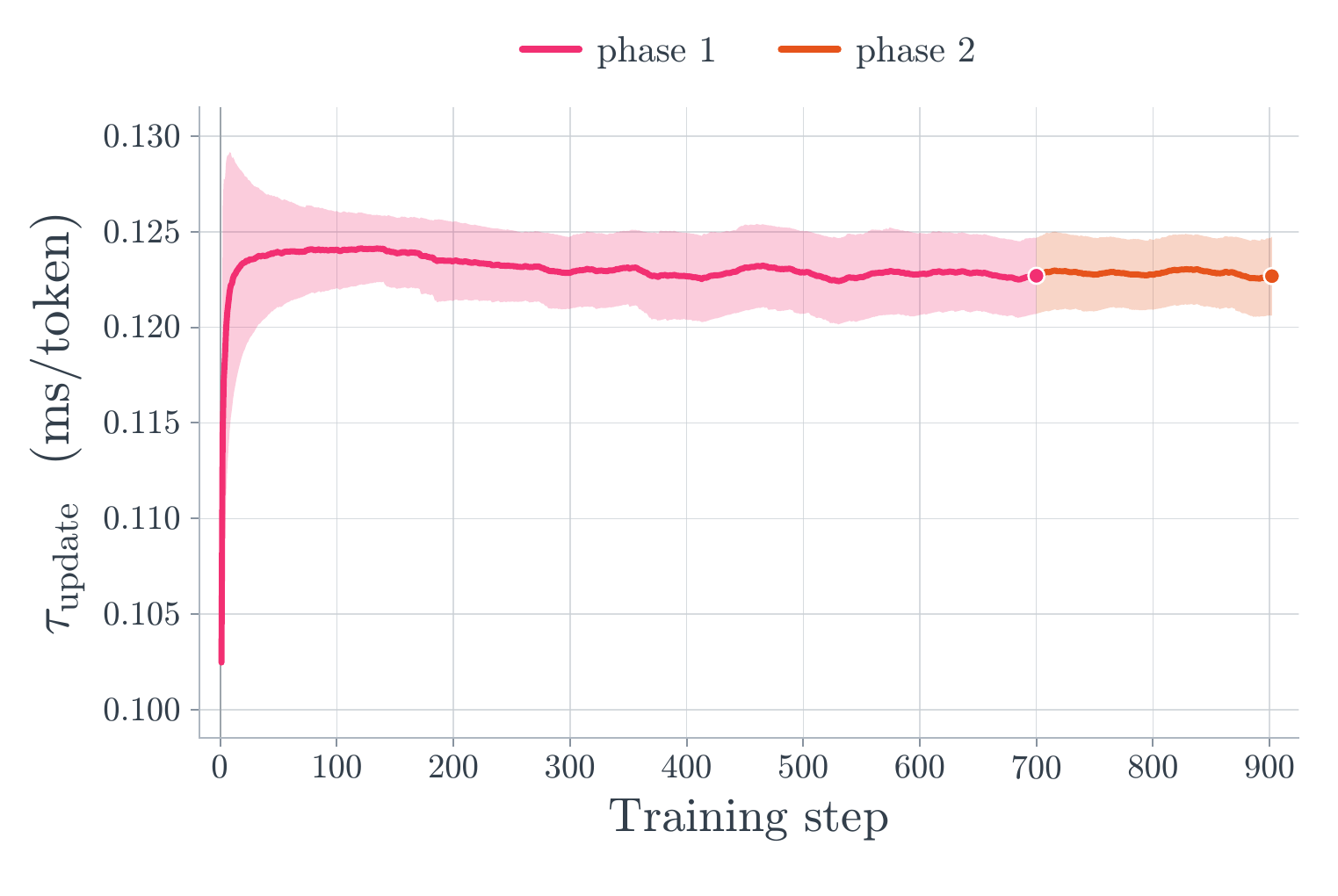}
\captionof{figure}{\textbf{Time per token.} Generation takes 0.494~ms per token at step 118 and 0.836~ms at the end. The time spent on policy updates rises from 0.102 to 0.124~ms per token in the first 25 steps before settling near 0.123~ms.}
\label{fig:diag6}
\end{reportpanel}
\clearpage
\subsection{Structure rewards and penalties}
\begin{reportpanel}
\pic{.485}{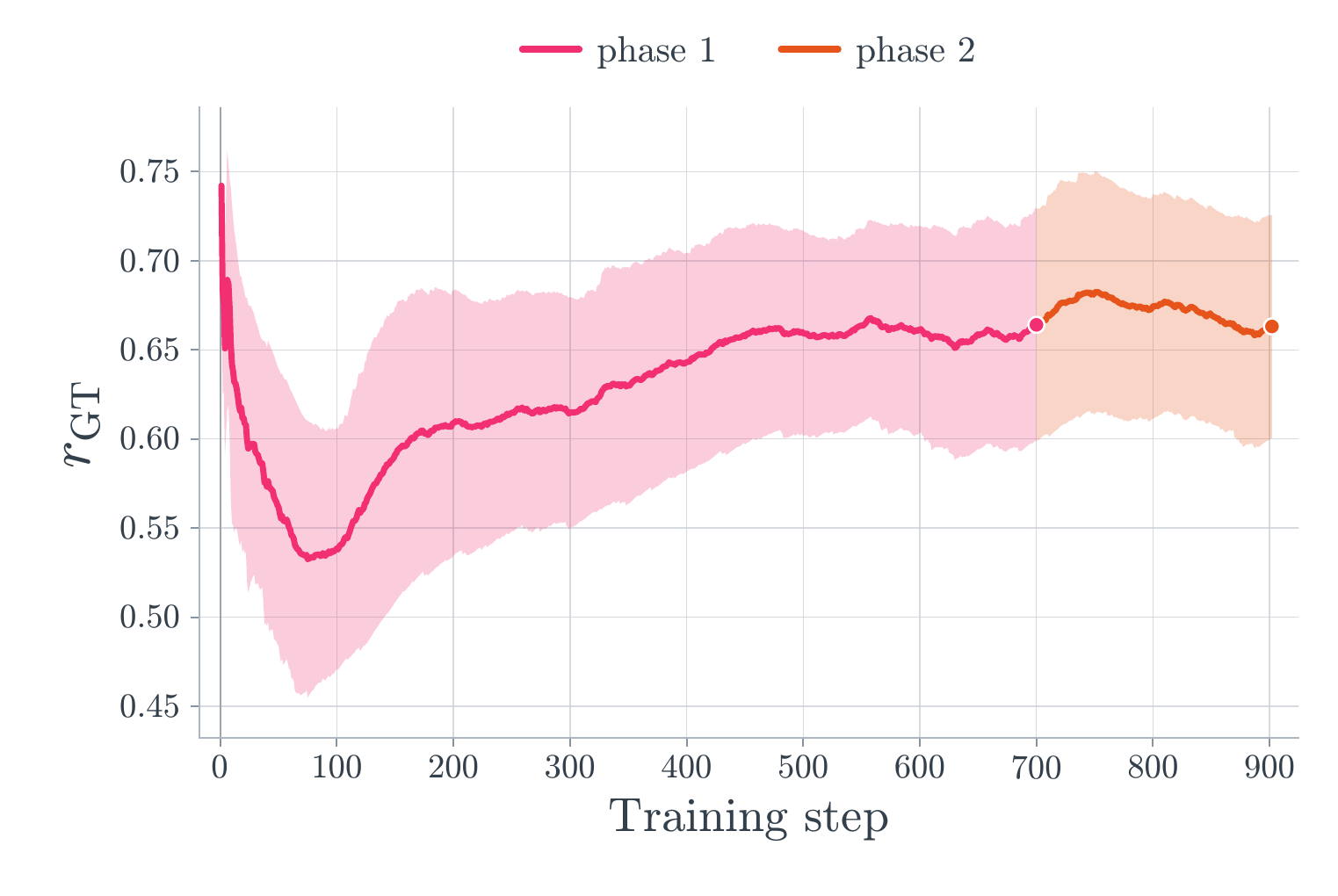}\hfill\pic{.485}{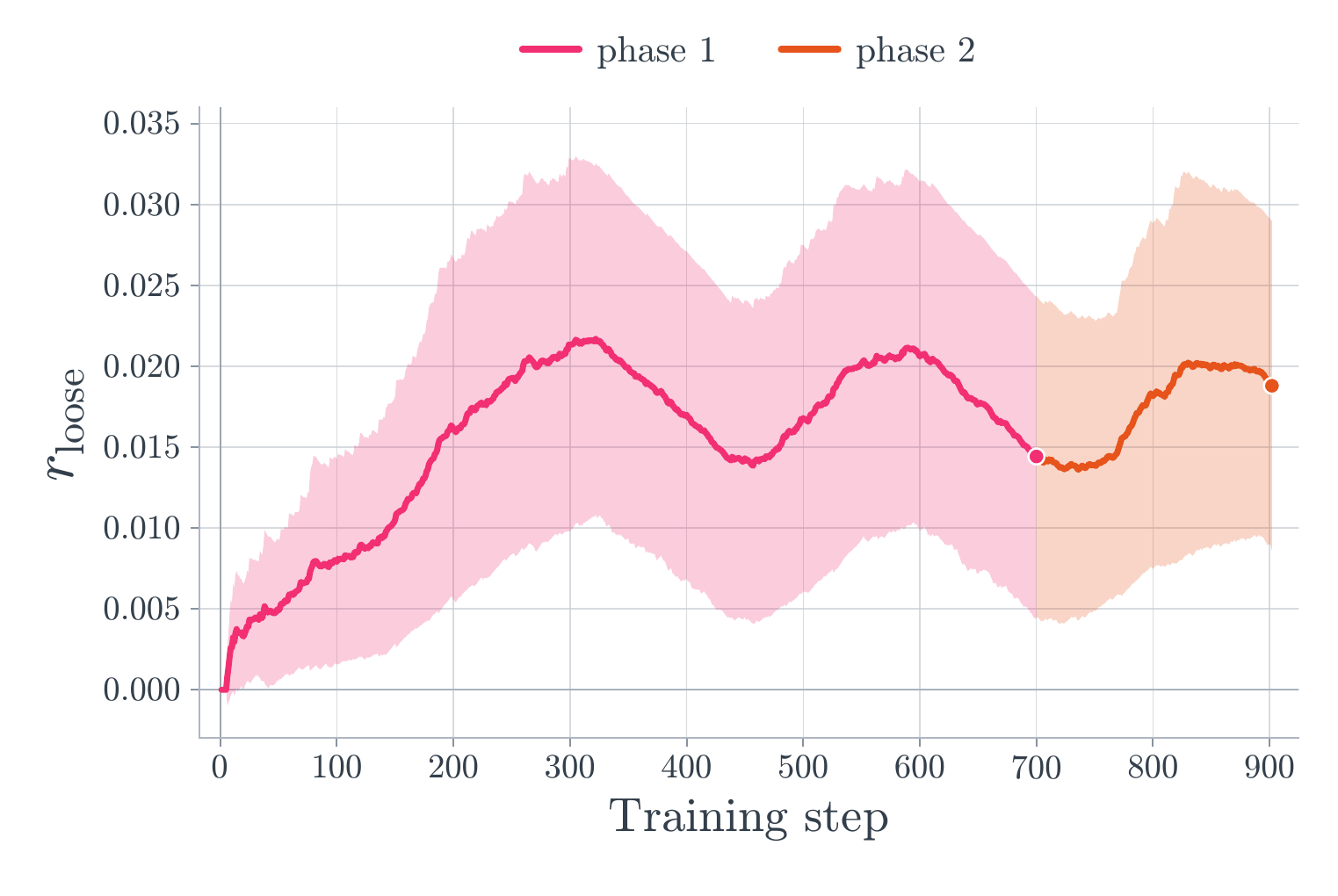}
\captionof{figure}{\textbf{Exact and tolerant matching.} The rank-discounted exact reward recovers from a low of 0.532 to about 0.66 late in mixed RL. The tolerant component peaks at 0.0217 at step 322 and rises again during alignment, from 0.0136 at step 736 to 0.0202 at step 830, before easing.}
\label{fig:diag7}
\end{reportpanel}
\vfill
\begin{reportpanel}
\pic{.55}{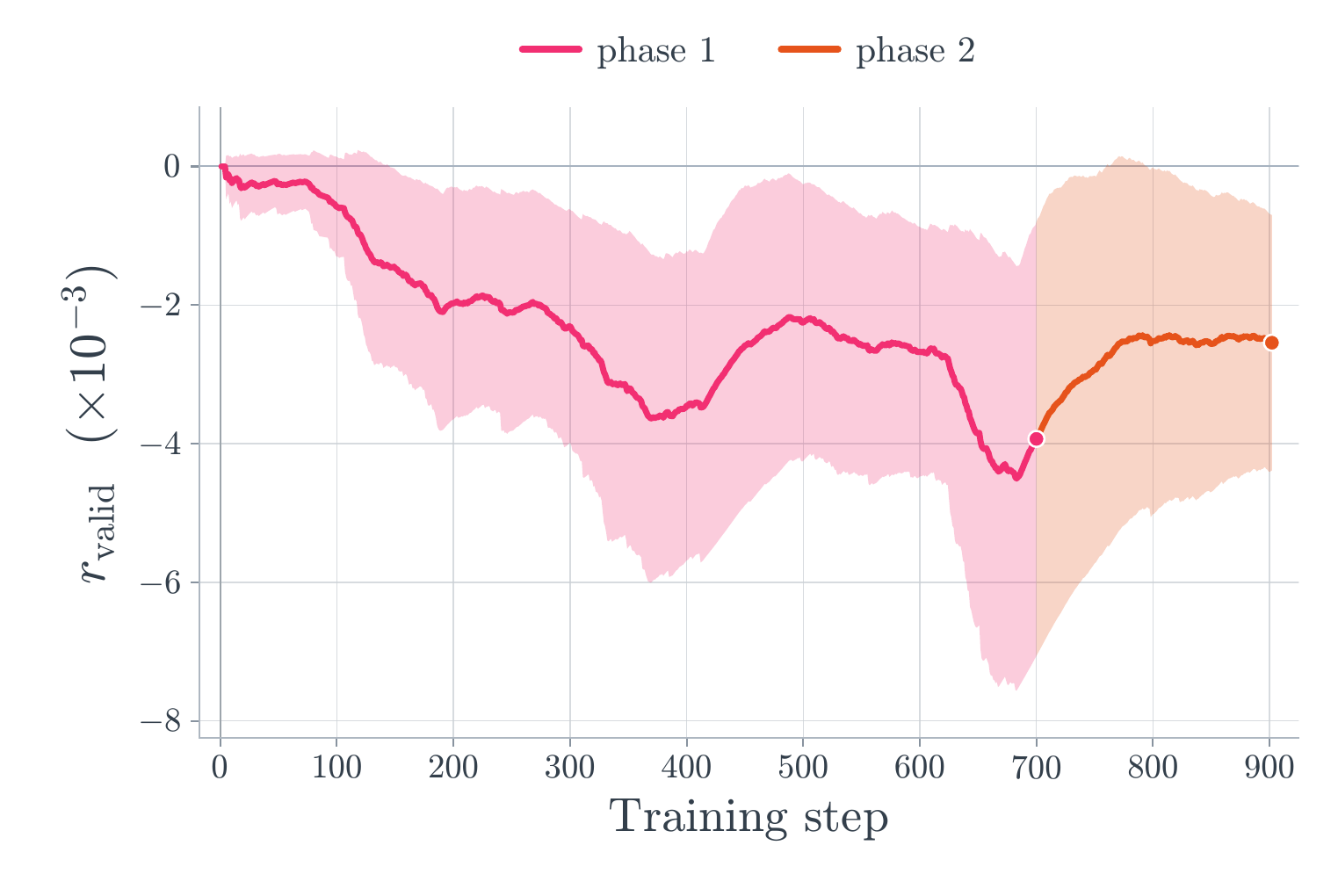}
\captionof{figure}{\textbf{Invalid SMILES.} The average penalty, which reflects how often the agent submits invalid structures and how heavily each submission is penalized, reaches $-4.50\times10^{-3}$ at step 683 before settling near $-2.5\times10^{-3}$ late in training.}
\label{fig:diag8}
\end{reportpanel}
\vfill
\begin{reportpanel}
\pic{.485}{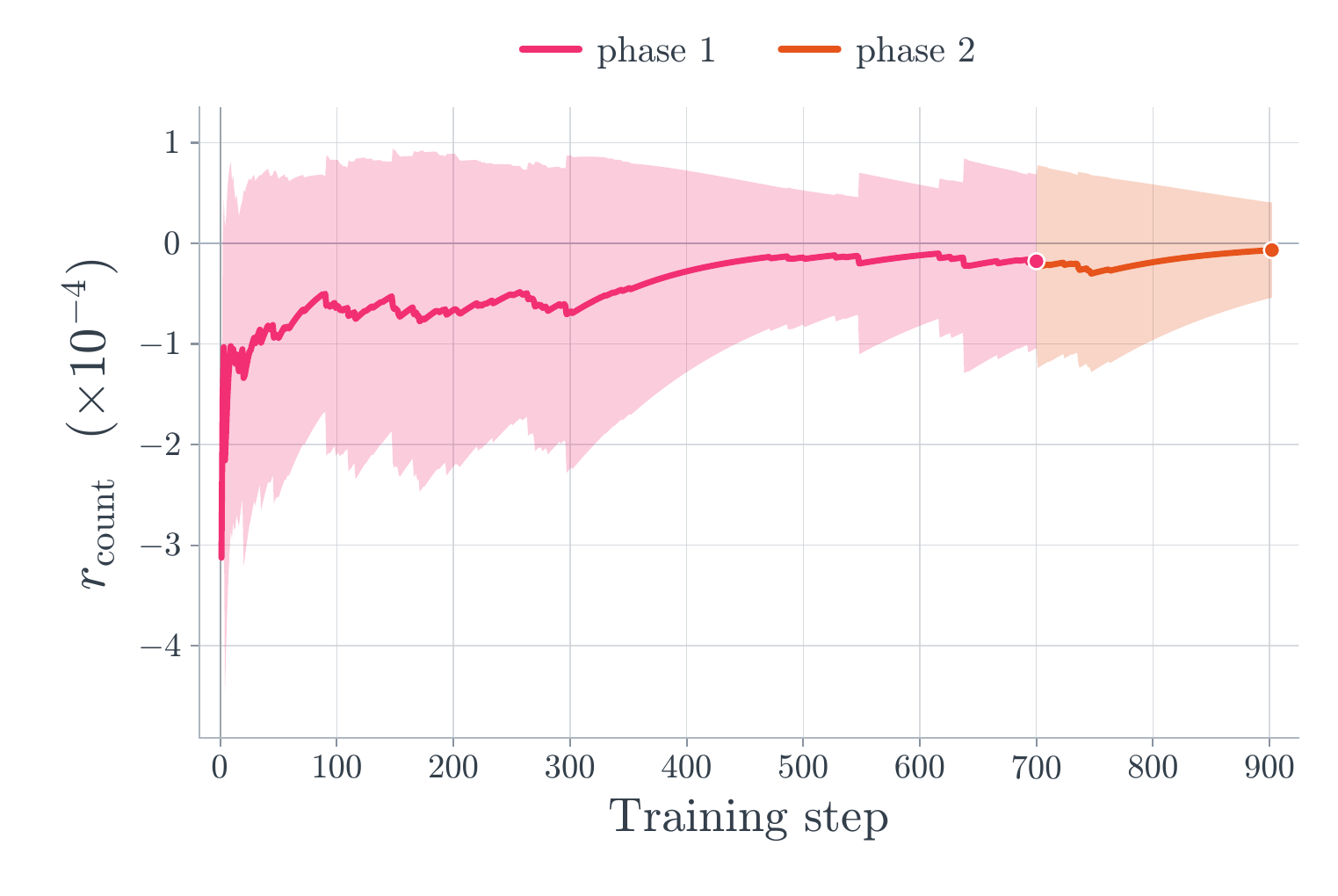}\hfill\pic{.485}{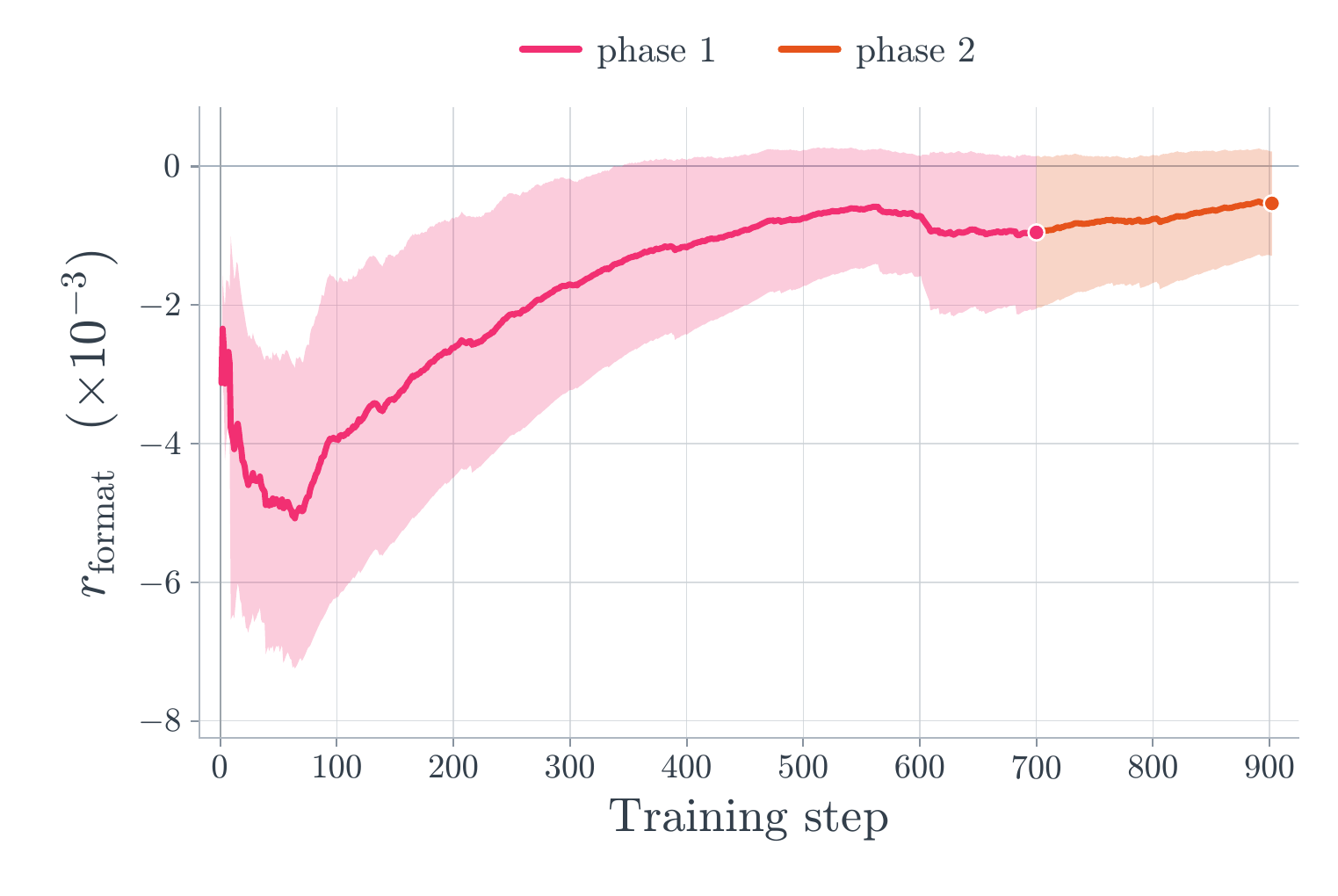}
\captionof{figure}{\textbf{Tool-count and formatting penalties.} While the magnitude of the count penalty falls from $3.13\times10^{-4}$ to $6.73\times10^{-6}$, the formatting penalty initially grows before shrinking to about a tenth of its peak magnitude.}
\label{fig:diag9}
\end{reportpanel}

\end{document}